%% file: main.tex
\documentclass[11pt]{article}

\usepackage{iftex}
\ifPDFTeX
  \usepackage[T1]{fontenc}
  \usepackage[utf8]{inputenc}
  \usepackage{lmodern}
\else
  \usepackage{fontspec}
\fi
\usepackage{microtype}
\usepackage{soul}
\usepackage[scaled=.95]{sourcesanspro}
\DeclareTextFontCommand{\textbf}{\sffamily\bfseries}
\usepackage{titlesec}
\titleformat{\section}{\normalfont\sffamily\bfseries\Large}{\thesection}{1em}{}
\titleformat{\subsection}{\normalfont\sffamily\bfseries\large}{\thesubsection}{1em}{}
\titleformat{\subsubsection}{\normalfont\sffamily\bfseries\normalsize}{\thesubsubsection}{1em}{}
\titleformat{\paragraph}[runin]{\normalfont\sffamily\bfseries\normalsize}{\theparagraph}{1em}{}

\usepackage{abstract}

\usepackage{xcolor}
\definecolor{linkblue}{RGB}{0,96,224}
\definecolor{todo}{RGB}{214,110,0}

\usepackage[letterpaper,margin=1.05in]{geometry}
\usepackage{footmisc}
\usepackage{enumitem}
\DefineFNsymbolsTM{authors}{%
  \textasteriskcentered *%
  \textdagger    \dagger
  \textdaggerdbl \ddagger
  \textsection   \mathsection
  \textparagraph \mathparagraph
  {\textasteriskcentered\textasteriskcentered}{**}%
}
\setfnsymbol{authors}

\usepackage{amsmath,amssymb,amsthm}

\theoremstyle{definition}

\usepackage{graphicx}
\graphicspath{{figures/}}
\usepackage{booktabs}
\usepackage{tabularx}
\usepackage{colortbl}
\usepackage{longtable}
\usepackage{float}
\usepackage[section,above]{placeins}
\usepackage{flafter}
\usepackage{caption}
\usepackage{needspace}
\usepackage{tikz}
\usetikzlibrary{positioning,arrows.meta,fit,calc,shadows,backgrounds}

\usepackage{algorithm}
\usepackage[noEnd=true,indLines=false,spaceRequire=false,italicComments=false,commentColor=black!50]{algpseudocodex}
\algrenewcommand\algorithmicrequire{\textbf{Input:}}
\algrenewcommand\algorithmicensure{\textbf{Output:}}
\definecolor{algState}{RGB}{78,112,168}
\definecolor{algProve}{RGB}{120,96,172}
\definecolor{algCheck}{RGB}{194,112,28}
\newcommand{\StageState}{\textcolor{algState}{\textsc{State}}}
\newcommand{\StageProve}{\textcolor{algProve}{\textsc{Prove}}}
\newcommand{\StageCheck}{\textcolor{algCheck}{\textsc{Check}}}

\input{macros/lean-listings}
\input{macros/exhibit}

\usepackage{fontawesome5}

\usepackage[round,authoryear]{natbib}
\usepackage[colorlinks=true,linkcolor=linkblue,citecolor=linkblue,urlcolor=linkblue]{hyperref}
\usepackage{xurl}
\hypersetup{pdftitle={FormalEcon: A Multi-Agent System for Formal Verification and Problem Solving in Economic Theory},
  pdfauthor={Ruibo Song; Ethan X. Fang; Ce Li; Junwei Lu; Zhuoran Yang; Dirk Bergemann}}

\title{\LARGE \texorpdfstring{$\mathtt{FormalEcon}$}{FormalEcon}: A Multi-Agent System for Formal Verification and Problem Solving in Economic Theory}
\author{
      Ruibo Song\thanks{Duke University. Email: \texttt{ruibo.song@duke.edu}, \texttt{ethan.fang@duke.edu}.}
      \qquad
      Ce Li\thanks{Massachusetts Institute of Technology. Email: \texttt{celi@mit.edu}.}
      \qquad
      Ethan X. Fang\footnotemark[1]
      \\[4pt]
      Junwei Lu\thanks{Harvard University. Email: \texttt{junweilu@hsph.harvard.edu}.}
      \qquad
      Zhuoran Yang\thanks{Yale University. Email: \texttt{zhuoran.yang@yale.edu}, \texttt{dirk.bergemann@yale.edu}.}
      \qquad
      Dirk Bergemann\footnotemark[4]
}
\date{%
  \vspace{-0.4em}
  \small
  \faIcon{globe}\;\textbf{Project Website:}~\href{https://formal-economics.github.io/}{https://formal-economics.github.io/}\\[2pt]
  \faIcon{github}\;\textbf{GitHub:}~\href{https://github.com/formal-economics/formal-economics}{https://github.com/formal-economics/formal-economics}%
}

\begin{document}
\maketitle

\begin{abstract}
We propose $\mathtt{FormalEcon}$, a multi-agent AI system built around the Lean
proof assistant for verifying published economic theory and solving open-ended
theoretical problems without answer keys. Unlike Lean provers designed for
fixed-statement mathematics with canonical definitions, economic theory relies
on prose conventions that shape the underlying model, adapts definitions across
papers, and routinely poses open-ended questions. Guided by a strict separation
of roles, $\mathtt{FormalEcon}$ divides statement writing, proving, and
independent Lean-backed auditing across specialized large language model agents.
Specifically, it records how each formal assumption relates to the source text, checks
definition compatibility before reuse, pairs refuted claims with Lean-verified
counterexamples and proved companion statements, and routes open-ended
questions by question type. Across a graduate microeconomics textbook and four
research papers (110 stated results), $\mathtt{FormalEcon}$ proved 83 results
as printed, produced counterexamples under the recorded interpretation for~25,
with proved companion statements for~22 of them, and left 2 unproved. Working without answer
keys, it also answered all 213 formalizable parts of 98 doctoral problems (with
14 parts calling only for discussion). We open-source the resulting audited
Lean library (3,883 theorems, 1,295 definitions, and 5,668 assumption-record
rows) together with the full $\mathtt{FormalEcon}$ codebase. These artifacts
give economists a reusable, machine-checked foundation to repair proof gaps
without altering theorems, test how conclusions respond to changing
assumptions, and transfer results across differing model definitions.


\end{abstract}

\input{sections/intro-new}
\input{sections/02-related-work}
\input{sections/03-system}
\input{sections/04-results}

\input{sections/05-discussion}
\section*{Statements and Declarations}

\noindent\textbf{Use of AI.}
Beyond the multi-agent AI system ($\mathtt{FormalEcon}$) that is the subject of
this study, AI coding and writing assistants were used in two supporting
capacities during the preparation of this project: (i) to assist in polishing
the prose, clarity, and structure of the manuscript after the initial draft was
written by the authors, and (ii) to assist in building and maintaining the
open-source GitHub repository and accompanying project website. The authors
reviewed, edited, and take full responsibility for all scientific claims,
formalizations, code, and text in the manuscript and its associated artifacts.

\medskip
\noindent\textbf{Data availability.}
The Lean library, the assumption records, and the multi-agent system are
available for direct use at
\url{https://github.com/formal-economics/formal-economics}. A companion
website, \url{https://formal-economics.github.io}, presents definitions and
theorems from the library in the ordinary language of economic theory, each
beside its Lean statement. The release omits our solutions to the textbook's
exercises, as the author makes solutions available to instructors only, and
the qualifying examination, which is not ours to distribute. The counts reported
in this paper correspond to commit \texttt{0747db1} of that repository; counts
that include the omitted material come from the same state of our working
repository.

\bibliographystyle{plainnat}
\bibliography{references}

\FloatBarrier
\appendix
\makeatletter\let\@fb@secFB\relax\makeatother
\vspace{2.5em}
\needspace{16\baselineskip}
\begin{center}
  {\LARGE\sffamily\bfseries Appendices}
\end{center}
\vspace{0.8em}
\newcommand{\appentry}[2]{\noindent\hbox to \textwidth{\hbox to 1.75em{\ref{#1}\hfil}#2\leaders\hbox to .44em{\hss.\hss}\hfill\hbox to 1.55em{\hfil\pageref{#1}}}\par\smallskip}
\appentry{app:agents}{The Agents}
\appentry{app:selected}{Two Theorems of the Textbook}
\appentry{app:monotonicity}{Two Textbook Definitions of Monotonicity}
\appentry{app:runs}{Two Complete Runs}
\appentry{app:companions}{Counterexamples and Companion Statements}
\appentry{app:validation}{The Planted-Defect Test}
\vspace{1.5em}

\input{sections/appendix}

\end{document}

%% file: macros/lean-listings.tex
\usepackage{listings}

\definecolor{leankeyword}{RGB}{0,0,140}
\definecolor{leancomment}{RGB}{105,105,105}
\definecolor{leanframe}{RGB}{200,200,200}

\lstdefinelanguage{lean}{
  morekeywords={theorem,lemma,def,structure,class,instance,where,fun,by,have,
    show,from,let,in,if,then,else,match,with,namespace,end,variable,open,
    section,noncomputable,abbrev,example,Type,Prop,Sort,calc,exact,intro,
    apply,rw,simp,obtain,refine,use,constructor,cases,induction,rcases,
    rintro,sorry,axiom},
  sensitive=true,
  morecomment=[l]{--},
  morecomment=[s]{/-}{-/},
  morestring=[b]",
}

\lstdefinestyle{figure}{aboveskip=5pt, belowskip=0pt}
\lstdefinestyle{record}{aboveskip=4pt, belowskip=2pt, basicstyle=\ttfamily\footnotesize}

\ifPDFTeX
\else
\IfFontExistsTF{JuliaMono}
  {\setmonofont{JuliaMono}[Scale=MatchLowercase]}
  {\IfFontExistsTF{DejaVu Sans Mono}
     {\setmonofont{DejaVu Sans Mono}[Scale=MatchLowercase]}
     {}}
\fi

\ifPDFTeX
  \DeclareUnicodeCharacter{2192}{\ensuremath{\to}}
  \DeclareUnicodeCharacter{2190}{\ensuremath{\leftarrow}}
  \DeclareUnicodeCharacter{2194}{\ensuremath{\leftrightarrow}}
  \DeclareUnicodeCharacter{2200}{\ensuremath{\forall}}
  \DeclareUnicodeCharacter{2203}{\ensuremath{\exists}}
  \DeclareUnicodeCharacter{03BB}{\ensuremath{\lambda}}
  \DeclareUnicodeCharacter{2264}{\ensuremath{\le}}
  \DeclareUnicodeCharacter{2265}{\ensuremath{\ge}}
  \DeclareUnicodeCharacter{2260}{\ensuremath{\ne}}
  \DeclareUnicodeCharacter{2227}{\ensuremath{\land}}
  \DeclareUnicodeCharacter{2228}{\ensuremath{\lor}}
  \DeclareUnicodeCharacter{2208}{\ensuremath{\in}}
  \DeclareUnicodeCharacter{2209}{\ensuremath{\notin}}
  \DeclareUnicodeCharacter{2286}{\ensuremath{\subseteq}}
  \DeclareUnicodeCharacter{2282}{\ensuremath{\subset}}
  \DeclareUnicodeCharacter{2229}{\ensuremath{\cap}}
  \DeclareUnicodeCharacter{222A}{\ensuremath{\cup}}
  \DeclareUnicodeCharacter{2115}{\ensuremath{\mathbb{N}}}
  \DeclareUnicodeCharacter{2124}{\ensuremath{\mathbb{Z}}}
  \DeclareUnicodeCharacter{211A}{\ensuremath{\mathbb{Q}}}
  \DeclareUnicodeCharacter{211D}{\ensuremath{\mathbb{R}}}
  \DeclareUnicodeCharacter{27E8}{\ensuremath{\langle}}
  \DeclareUnicodeCharacter{27E9}{\ensuremath{\rangle}}
  \DeclareUnicodeCharacter{2218}{\ensuremath{\circ}}
  \DeclareUnicodeCharacter{2243}{\ensuremath{\simeq}}
  \DeclareUnicodeCharacter{2191}{\ensuremath{\uparrow}}
  \DeclareUnicodeCharacter{22A2}{\ensuremath{\vdash}}
  \DeclareUnicodeCharacter{03B1}{\ensuremath{\alpha}}
  \DeclareUnicodeCharacter{03B2}{\ensuremath{\beta}}
  \DeclareUnicodeCharacter{03B3}{\ensuremath{\gamma}}
  \DeclareUnicodeCharacter{03B4}{\ensuremath{\delta}}
  \DeclareUnicodeCharacter{03B5}{\ensuremath{\varepsilon}}
  \DeclareUnicodeCharacter{03BC}{\ensuremath{\mu}}
  \DeclareUnicodeCharacter{03BD}{\ensuremath{\nu}}
  \DeclareUnicodeCharacter{03A9}{\ensuremath{\Omega}}
  \DeclareUnicodeCharacter{03C3}{\ensuremath{\sigma}}
  \DeclareUnicodeCharacter{03C4}{\ensuremath{\tau}}
  \DeclareUnicodeCharacter{03C0}{\ensuremath{\pi}}
  \DeclareUnicodeCharacter{227B}{\ensuremath{\succ}}
  \DeclareUnicodeCharacter{227A}{\ensuremath{\prec}}
  \DeclareUnicodeCharacter{227D}{\ensuremath{\succeq}}
  \DeclareUnicodeCharacter{227C}{\ensuremath{\preceq}}
  \DeclareUnicodeCharacter{227F}{\ensuremath{\succsim}}
  \DeclareUnicodeCharacter{227E}{\ensuremath{\precsim}}
  \DeclareUnicodeCharacter{2211}{\ensuremath{\sum}}
  \DeclareUnicodeCharacter{220F}{\ensuremath{\prod}}
  \DeclareUnicodeCharacter{22A4}{\ensuremath{\top}}
  \DeclareUnicodeCharacter{22A5}{\ensuremath{\bot}}
  \DeclareUnicodeCharacter{2080}{\ensuremath{_0}}
  \DeclareUnicodeCharacter{2081}{\ensuremath{_1}}
  \DeclareUnicodeCharacter{2082}{\ensuremath{_2}}
  \DeclareUnicodeCharacter{1D9C}{\ensuremath{^{c}}}
  \DeclareUnicodeCharacter{207B}{\ensuremath{^{-}}}
\fi

%% file: macros/exhibit.tex
\definecolor{exhInk}{RGB}{44,49,57}
\definecolor{exhMuted}{RGB}{104,111,121}
\definecolor{exhSteel}{RGB}{92,108,128}
\definecolor{exhLean}{RGB}{44,92,156}
\definecolor{exhBookBack}{RGB}{248,246,240}
\colorlet{exhLeanBack}{exhLean!5}
\colorlet{exhBookAccent}{exhSteel}
\colorlet{exhUsedBack}{exhLean!20}
\colorlet{exhPrintedBack}{exhSteel!16}
\definecolor{exhAddedInk}{RGB}{166,54,54}
\colorlet{exhAddedBack}{exhAddedInk!12}
\colorlet{exhRecordBack}{exhMuted!6}
\colorlet{exhRecordAccent}{exhMuted}

\newlength{\exhAccent}
\newlength{\exhCardArc}
\newlength{\exhCardPad}
\newlength{\exhCardPadY}
\newlength{\exhCardGap}
\newlength{\exhGutter}
\newlength{\exhGap}
\newlength{\exhOptical}
\newlength{\exhPillSep}
\newlength{\exhPillKern}
\newlength{\exhPillArc}
\newlength{\exhLane}
\newlength{\exhCardInner}
\newlength{\exhBodyWidth}
\newsavebox{\exhPanelBox}
\newsavebox{\exhCardBox}
\newcounter{exhcardno}
\newtoks\exhLinks

\makeatletter
\lst@Key{exhstrut}{false}[t]{\lstKV@SetIf{#1}\lst@ifexhstrut}
\lst@AddToHook{EveryPar}{\lst@ifexhstrut\strut\fi}
\makeatother

\lstdefinestyle{exhibit}{style=record, frame=none, aboveskip=0pt, belowskip=0pt,
  xleftmargin=0pt, xrightmargin=0pt, framesep=0pt, exhstrut, escapeinside={(*}{*)},
  upquote=true}

\tikzset{
  exh card/.style={rounded corners=\exhCardArc, inner xsep=\exhCardPad,
    inner ysep=\exhCardPadY, outer sep=0pt,
    path picture={\fill[#1] (path picture bounding box.south west) rectangle
      ([xshift=\exhAccent]path picture bounding box.north west);}},
  exh book/.style={exh card=exhBookAccent, fill=exhBookBack},
  exh lean/.style={exh card=exhLean, fill=exhLeanBack},
  exh pill/.style={rounded corners=\exhPillArc, inner xsep=\exhPillSep, inner ysep=0.6pt,
    text height=0.62\baselineskip, text depth=0.2\baselineskip, outer sep=0pt},
  exh used/.style={exh pill, fill=exhUsedBack, text=exhLean},
  exh printed/.style={exh pill, fill=exhPrintedBack},
  exh added/.style={exh pill, fill=exhAddedBack, text=exhAddedInk},
  exh record/.style={exh card=exhRecordAccent, fill=exhRecordBack},
  exh link/.style={draw=exhLean, line width=0.5pt, line cap=round, rounded corners=2.5pt,
    -{Stealth[length=3.4pt, width=3pt]}},
}

\newcommand*{\exhSep}{}
\newenvironment{exhibit}{%
  \setlength{\exhCardInner}{\dimexpr\linewidth-2\exhCardPad-\exhAccent\relax}%
  \setlength{\exhBodyWidth}{\dimexpr\exhCardInner-\exhGutter-\exhGap\relax}%
  \setcounter{exhcardno}{0}\global\exhLinks{}\gdef\exhSep{}%
  \begin{lrbox}{\exhPanelBox}\begin{minipage}{\linewidth}%
  \setlength{\parskip}{0pt}\color{exhInk}}%
  {\end{minipage}\end{lrbox}%
  \usebox{\exhPanelBox}\tikz[remember picture, overlay]{\the\exhLinks}}

\newenvironment{exhcard}[2]{%
  \stepcounter{exhcardno}%
  \tikzset{exh this card/.style={#1}}%
  \begin{lrbox}{\exhCardBox}\hspace{\exhAccent}%
  \begin{minipage}[t]{\exhGutter}\vspace{0pt}\raggedright\sffamily\footnotesize
    \strut#2\strut\end{minipage}%
  \hspace{\exhGap}%
  \begin{minipage}[t]{\exhBodyWidth}\vspace{0pt}\footnotesize\setlength{\parskip}{0pt}}%
  {\ifhmode\strut\fi\end{minipage}\end{lrbox}%
  \dp\exhCardBox=\dimexpr\dp\exhCardBox-\exhOptical\relax
  \par\exhSep\nointerlineskip\noindent
  \tikz[remember picture, baseline]\node[exh this card]
    (exh-card-\number\value{exhcardno}) {\usebox{\exhCardBox}};\par
  \gdef\exhSep{\vspace{\exhCardGap}}}

\newcommand*{\exhTitle}[3]{{\color{#1}\smash{\faIcon{#2}}\enspace\textbf{#3}}}

\newenvironment{exhbook}[2][Textbook]
  {\begin{exhcard}{exh book}{\exhTitle{exhBookAccent}{book-open}{#1}\\
    {\color{exhMuted}#2}}\raggedright\gdef\exhQuoteSep{}}
  {\end{exhcard}}
\newenvironment{exhlean}[1]
  {\begin{exhcard}{exh lean}{\exhTitle{exhLean}{code}{Lean}\\#1}}
  {\end{exhcard}}
\newenvironment{exhpaper}[2][Paper]
  {\begin{exhcard}{exh book}{\exhTitle{exhBookAccent}{file-alt}{#1}\\
    {\color{exhMuted}#2}}\raggedright\gdef\exhQuoteSep{}}
  {\end{exhcard}}
\newenvironment{exhexample}[1]
  {\begin{exhcard}{exh book}{\exhTitle{exhBookAccent}{chart-line}{Example}\\
    {\color{exhMuted}#1}}}
  {\end{exhcard}}
\newenvironment{exhrecord}[1]
  {\begin{exhcard}{exh record}{\exhTitle{exhRecordAccent}{list-ul}{Record}\\
    {\color{exhMuted}#1}}}
  {\end{exhcard}}

\newcommand*{\exhQuoteSep}{}
\newcommand*{\exhQuote}[1]{\par\exhQuoteSep\gdef\exhQuoteSep{\vspace{\baselineskip}}%
  \noindent\strut\textbf{\color{exhBookAccent}#1}\enspace\ignorespaces}

\newcommand*{\exhMarkNode}[3]{\hspace{-\exhPillKern}%
  \ifx\relax#2\relax
    \tikz[baseline=(exhm.base)]\node[#1] (exhm) {#3};%
  \else
    \expandafter\xdef\csname exhcardof-#2\endcsname{\number\value{exhcardno}}%
    \tikz[remember picture, baseline=(exh-#2.base)]\node[#1] (exh-#2) {#3};%
  \fi
  \hspace{-\exhPillKern}}
\newcommand*{\exhPrinted}[2][]{\exhMarkNode{exh printed}{#1}{#2}}
\newcommand*{\exhUsed}[2][]{{\boldmath\exhMarkNode{exh used}{#1}{\bfseries#2}}}
\newcommand*{\exhBinder}[2][]{\exhMarkNode{exh used}{#1}{\frenchspacing\bfseries#2}}
\newcommand*{\exhAdded}[2][]{\exhMarkNode{exh added}{#1}{\frenchspacing\bfseries#2}}

\newcommand*{\exhConnect}[2]{\global\exhLinks\expandafter{\the\exhLinks\exhLink{#1}{#2}}}
\newcommand*{\exhLink}[2]{%
  \edef\exhFrom{\csname exhcardof-#1\endcsname}%
  \edef\exhNext{\number\numexpr\exhFrom+1\relax}%
  \edef\exhTo{\csname exhcardof-#2\endcsname}%
  \coordinate (exh-gap) at ($(exh-card-\exhFrom.south)!0.5!(exh-card-\exhNext.north)$);
  \coordinate (exh-lane) at ($(exh-card-\exhTo.east)+(-\exhLane,0)$);
  \draw[exh link] (exh-#1.south) -- (exh-#1.south |- exh-gap) -- (exh-lane |- exh-gap)
    -- (exh-lane |- exh-#2.east) -- ([xshift=0.8pt]exh-#2.east);}

%% file: sections/intro-new.tex
\section{Introduction}
\label{sec:introduction}

Economic theorists build formal models to analyze economic behavior and answer
research questions. Answering a question within a model typically involves two
complementary tasks. First, when a conclusion is proposed, theorists must
verify that it follows logically from the model's definitions and assumptions.
Second, when the conclusion is left open, they must determine what to prove,
whether by deciding if a conjecture holds, constructing an example or
counterexample, or characterizing all objects that satisfy a given property.
Moreover, in both tasks, economic theory is cumulative: researchers routinely
build on definitions and theorems established in earlier models and papers.

Recent work in mathematics, machine learning theory, and economics has begun to
deploy AI agents to draft proofs, propose conjectures, and solve theoretical
problems
\citep{koren2026theorist,liu2026danus,zheng2026problem,zhang2026valg,feng2026aletheia,guo2026vector}. These
systems hold promise for economic theory, from checking intricate derivations
to exploring how conclusions respond when model assumptions are altered.
However, evaluating the arguments produced by AI agents is still left largely
to human experts or other language models. This creates a  bottleneck:
human verification does not scale with machine-generated output, whereas
automated informal review frequently misses errors. In empirical economics,
for example, Project APE \citep{ape2026evaluating} autonomously produced 1,000
papers, and its own verifier flagged at least one problem in every paper, with
an average of 4.3 problems per paper. Moreover, formalization can clarify
subtle unstated conditions even in work thoroughly familiar to its authors. For example,
when \citet{tan2026paperformalizer} formalized one of their own papers in a
proof assistant, they found that five of its seven results required revision.

To address the deductive part of this bottleneck, a proof assistant such as
Lean \citep{demoura2021lean4} allows logical verification to be performed by
machine. Specifically, once a model's definitions, assumptions, theorem
statement, and proof are written in Lean's formal language, Lean checks that
the conclusion follows logically from the stated assumptions. Building on this
capability, neural theorem provers and agentic workflows in Lean have made
rapid progress on competition mathematics and fixed formal conjectures
\citep{hubert2025olympiad,ren2025deepseekprover,lin2025goedel,achim2025aristotle,ju2026automated,tsoukalas2026advancing}.
However, Lean takes the formal statement as given, and consequently, it cannot
verify whether the formal definitions, assumptions, and conclusion faithfully
represent the original text
\citep{wei2026hypothesis,bei2026econcslib,garg2026econcslib,deng2026lecture,tan2026paperformalizer}.
For instance, the first Lean proof of Erd\H{o}s Problem~728
\citep{sothanaphan2026erdos} settled only one reading of an ambiguously worded
statement and was later regarded as a partial result.

In this paper, we show how Lean can be turned into a reliable framework for
economic theory, supporting both verifying published results and solving
open-ended economic problems without answer keys. Achieving this
goal requires overcoming three difficulties that are especially pronounced in
economic theory:

\begin{enumerate}[label=\textbf{(\roman*)}, leftmargin=1.8em, itemsep=4pt, topsep=6pt]
\item \textbf{Implicit assumptions that alter the economic model.}
  Economic models are often developed over the course of a paper, and a
theorem may rely on conventions established several pages earlier.
Its statement may therefore leave implicit whether prices can be zero,
whether the choice set includes boundary bundles, or whether
``preferred'' denotes weak or strict preference
(see Figures~\ref{fig:ledger-row} and~\ref{fig:claim-in-library}
and Appendix~\ref{app:companions}). These distinctions affect the
economic content of the theorem. An interiority assumption, for
example, rules out corner solutions, while interpreting weak preference
as strict excludes cases of indifference from the comparison.
Preserving these distinctions in Lean matters because Lean checks each
proof against the formal statement it is given. If the formalization
adds a restriction, the proof establishes the conclusion only for the
narrower model. Conversely, if it omits a restriction imposed by the
source, a counterexample to the formal statement may fall outside the
original model. 

\item \textbf{Open questions with no fixed statement to prove.}
  Most Lean provers start from a fixed formal statement. In economic theory,
  however, many questions leave the conclusion open that one may ask whether a
  conjecture holds, look for an example or counterexample, or seek conditions
  that characterize a class of preferences, choices, or equilibria (see
  Figures~\ref{fig:split} and~\ref{fig:skill}). For instance, a theorist may
  ask whether an equilibrium result remains valid after relaxing a monotonicity
  assumption, or which conditions on production technologies ensure a
  comparative-statics ranking across all cost functions
  (\S\ref{sec:case-skill}). When a claim's truth is unknown, a prover
  that tries only to prove it learns little from failure, since failure may
  mean either a false claim or an incomplete search. Likewise, when a
  characterization is sought, the agent must propose a condition and prove
  both necessity and sufficiency without quietly weakening the target
  mid-proof.

\item \textbf{Non-canonical definitions across sources.}
  In pure mathematics, standard objects typically share a single canonical
  definition in Mathlib \citep{mathlib2020}. In economic theory, by contrast,
  textbooks and papers deliberately adapt definitions to the model at hand.
  For example, \citet[Lecture~4, p.~54]{rubinstein2012lecture} and
  \citet[p.~1170]{richter2019convex} both define $\Psi$-convexity, yet the
  textbook \citep{rubinstein2012lecture} requires a single separating vector for all strictly preferred
  bundles whereas the paper \citep{richter2019convex} allows the separating vector to vary with each
  bundle (\S\ref{sec:case-two-definitions};
  Figure~\ref{fig:two-definitions}). {Similarly, standard microeconomics
  textbooks differ in their definitions of monotonicity, although these
  definitions may become equivalent under additional model
  assumptions.}\footnote{
  See Appendix~\ref{app:monotonicity} for two definitions of monotonicity in \citet[Definition~3.B.2,
  p.~42]{mascolell1995microeconomic} and \citet[Lecture~4, p.~49]{rubinstein2012lecture}.} Reusing an earlier formal definition without
  checking its implicit assumptions can therefore prove or refute the wrong
  claim. Transferring a prior theorem to a new model requires establishing
  formally how the two definitions relate.
\end{enumerate}

The three difficulties above concern decisions that Lean's type checker
leaves open since Lean can verify a proof once the definitions, assumptions,
and conclusion have been specified. Checking whether that formal
statement faithfully represents the economic model requires a separate
comparison with the source. 
To address these difficulties, we develop
$\mathtt{FormalEcon}$, a multi-agent AI system built around Lean that separates
reading and statement writing, proving, and independent checking across fixed
roles (Figure~\ref{fig:overview}). Each role in $\mathtt{FormalEcon}$ is
performed by a specialized AI agent, implemented as a fresh large language
model (LLM) instance equipped with its own role-specific system prompt and
tools to read source texts, inspect the library, edit files, and invoke Lean
(\S\ref{sec:coordination}). Because each agent starts from a fresh run and
receives only written handoffs and files rather than prior conversation
histories, downstream agents can review earlier work independently.
Specifically, $\mathtt{FormalEcon}$ comprises three components: a verification
pipeline for stated results, a problem-solving pipeline for open-ended
questions, and a shared economics library built on Mathlib. Each component
directly addresses one of the three difficulties above.

\input{figures/overview}

\paragraph{Verifying stated results and auditing assumptions.}
To address the first difficulty, the verification pipeline separates three
tasks across specialized LLM agents: stating a claim, proving it, and auditing
the result (see \S\ref{sec:stating}--\ref{sec:checking} for details). First,
before any proof is attempted, a \emph{reader} agent and a \emph{statement
writer} agent translate the source into Lean and create an \emph{assumption
record} documenting the source of each assumption and identifying any added conditions
(\S\ref{sec:stating}). Second, a \emph{prover} agent works against this fixed
statement while not permitted to add any extra assumptions. If the prover instead
finds a counterexample, $\mathtt{FormalEcon}$ checks whether the formalization
misread the source. If the reading stands, the system keeps the printed
statement alongside its counterexample and proves a \emph{companion statement}
with explicit added conditions, verifying in Lean that each added condition is
needed (\S\ref{sec:proving}). Third, whether a claim is proved as written or
paired with a companion statement, two independent reviewing agents who took no
part in writing or proving, an \emph{auditor} agent and a \emph{judge} agent,
check the work against the source and use Lean to resolve any mathematical
point that arises (\S\ref{sec:checking}). Splitting evidence gathering (the
auditor) from the final verdict (the judge) proved essential during the
development. In particular, when a single reviewing agent performed both roles, it returned
zero rejections across 154 audits (153 passes and one partial pass).

\paragraph{Solving open-ended problems.}
To address the second difficulty, the problem-solving pipeline uses additional
specialized LLM agents to determine what a complete answer requires before
writing any Lean code (see \S\ref{sec:problem-pipeline} for details). First, a
\emph{splitter} agent breaks each problem into parts and classifies what each
part asks: to prove a claim, to construct an example or counterexample, to
decide whether a claim holds, to characterize objects with a property, or to
provide informal discussion. Second, each formalizable part follows a route
tailored to its question type (\S\ref{sec:routes}). For a \emph{decide}
question, two prover agents work alternately on the claim and its negation,
using obstacles on one side to guide the other. For an existence question, an
\emph{example builder} agent searches for a candidate object, which a prover
then verifies, or else the prover attempts to prove that none exists. For a
characterization, the system records a candidate condition before proving
begins, drawing on small examples or prior literature, and then tests necessity
and sufficiency separately against that fixed target. Finally, every part
passes through the same independent audit, and a \emph{supervisor} agent
confirms that every request in the original problem has been answered
(\S\ref{sec:final-check}).

\paragraph{Reusing definitions across models.}
To address the third difficulty, $\mathtt{FormalEcon}$ checks compatibility
before reusing any definition from our library or Mathlib
(\S\ref{sec:stating}). Specifically, a \emph{definition finder} agent lists the
assumptions built into each candidate definition so the statement writer can
verify that they match the new source. Whenever two sources define the same
economic term differently, both definitions are formalized separately. Applying
an earlier theorem to the new model then requires proving in Lean that the new
definition implies the conditions the theorem assumes. Returning to the
$\Psi$-convexity example above, $\mathtt{FormalEcon}$ proved in Lean that the
textbook's definition implies the paper's and constructed a counterexample to
the converse (see \S\ref{sec:case-two-definitions} for details). This
establishes formally that the paper's implication from $\Psi$-convexity to
convexity carries over to the textbook, whereas the converse implication fails under the textbook's definition.

\bigskip

We evaluated $\mathtt{FormalEcon}$ across two complementary benchmarks: published
economic theory and graduate-level problems. First, for verification, we
formalized a graduate textbook in microeconomic theory
\citep{rubinstein2012lecture} and four research papers spanning moral hazard
\citep{holmstrom1979moral}, prospect theory \citep{kahneman1979prospect},
Bayesian persuasion \citep{kamenica2011bayesian}, and convex preferences
\citep{richter2019convex}. Across all 110 stated results, $\mathtt{FormalEcon}$ proved 83
as printed (58 of 66 in the textbook and 25 of 44 in the four papers), produced
Lean-verified counterexamples under the recorded interpretation for 25 (7 in the
textbook and 18 in the papers), with proved companion statements for 22 of them,
and left 2 unproved (1 in each). Second, for problem solving, we tested
$\mathtt{FormalEcon}$ on the textbook's nine problem sets, six problem sets from MIT's
first-year doctoral microeconomic theory course
\citep{wolitzky2015microeconomic}, and a Boston University qualifying
examination. Working without answer keys, $\mathtt{FormalEcon}$ answered 213 of 227
problem parts, while the remaining 14 called only for informal
discussion.\footnote{In one textbook exercise, conflicting definitions across
printings required consulting the author's published solution to an earlier
version of the problem to determine which definition of quasi-linear
preferences was intended.} Across all sources, the resulting Lean library
contains 3,883 theorems, 1,295 definitions, and 5,668 assumption-record rows,
with the textbook and its problem sets alone contributing 2,136 theorems and
667 definitions.

Beyond aggregate counts, our four case studies illustrate how these formal
outputs matter for economic modeling. First, on Debreu's representation
theorem, $\mathtt{FormalEcon}$ identified an unverified density condition in an
intermediate lemma of the textbook's proof, weakened that lemma's density assumption so
that the argument went through, and proved the theorem untouched
(\S\ref{sec:case-debreu}). Second, on the textbook's claim that continuous,
convex preferences admit supporting prices at every bundle,
$\mathtt{FormalEcon}$ proved the claim for bundles containing a positive
quantity of every good, constructed a boundary counterexample in which every
price vector leaves a strictly preferred bundle affordable, and proved a
cross-model transfer theorem linking the textbook and paper definitions of
$\Psi$-convexity (\S\ref{sec:case-two-definitions}). Third, on
\citet{kamenica2011bayesian}, $\mathtt{FormalEcon}$ formalized all 18 definitions
and proved all 14 results on Bayesian persuasion directly from Mathlib, 12 as
printed and 2 with an added condition (\S\ref{sec:case-persuasion}). Fourth, on
an MIT comparative statics problem with no supplied statement,
$\mathtt{FormalEcon}$ formulated an increasing-differences condition from
scratch and proved both sufficiency and necessity across all skill-cost
functions (\S\ref{sec:case-skill}). Taken together, the library, assumption
records, and proved inter-definition bridges give economists a machine-checked
starting point for testing which conclusions survive relaxing an assumption and
constructing counterexamples when they fail.

\paragraph{Contributions.}
This paper makes three main contributions. First, we design and release
$\mathtt{FormalEcon}$, a multi-agent Lean framework for both verifying stated
results and solving open-ended problems in economic theory. Its architecture
combines explicit assumption records, companion statements with necessity
counterexamples, typed problem-solving routes, and independent Lean-backed
auditing validated through a planted-defect test. Second, we contribute an
audited, reusable Lean library built on Mathlib. Across a graduate textbook,
four research papers, and doctoral problem sets and examinations, the library
comprises 3,883 theorems, 1,295 definitions, and 5,668 assumption-record rows.
Third, we provide a systematic empirical evaluation together with four case
studies. These studies show how formal verification clarifies implicit model
boundaries, repairs proofs without altering theorems, establishes cross-model
transfer across differing definitions, and solves graduate-level problems
without answer keys.

%% file: figures/overview.tex
\definecolor{foInk}{RGB}{44,49,57}
\definecolor{foMuted}{RGB}{104,111,121}
\definecolor{foRule}{RGB}{152,158,167}
\definecolor{foPanel}{RGB}{246,247,249}
\definecolor{foPanelRule}{RGB}{212,216,222}
\definecolor{foAgent}{RGB}{90,98,116}
\definecolor{foAgentHi}{RGB}{92,84,166}
\definecolor{foAudit}{RGB}{194,112,28}
\definecolor{foAuditFill}{RGB}{252,239,221}
\definecolor{foLean}{RGB}{44,92,156}
\definecolor{foLeanFill}{RGB}{233,240,250}
\definecolor{foLib}{RGB}{28,122,102}
\begin{figure}[htp]
  \centering
  \begin{tikzpicture}[
      x=1cm, y=1cm, font=\sffamily, text=foInk, line width=0.6pt,
      >={Stealth[length=1.8mm, width=1.4mm]},
      box/.style={rounded corners=3pt, line width=0.6pt},
      flow/.style={->, draw=foMuted},
      ttl/.style={font=\sffamily\small\bfseries, inner sep=0pt, anchor=base},
      lane/.style={font=\sffamily\small\bfseries, inner sep=0pt, anchor=base west},
      sub/.style={font=\sffamily\footnotesize, text=foMuted, inner sep=0pt},
      note/.style={font=\sffamily\scriptsize, text=foMuted, inner sep=0pt},
      icon/.style={inner sep=0pt},
      badge/.style={circle, fill=foInk, text=white, inner sep=0pt,
        minimum size=0.36cm, font=\sffamily\scriptsize\bfseries},
      agent/.pic={
        \node[icon, text=foAgent, font=\large] at (0,0) {\faIcon{robot}};
        \node[circle, fill=white, draw=foAgent, line width=0.5pt, inner sep=0pt,
              minimum size=0.38cm, font=\fontsize{7}{7}\selectfont, text=foAgentHi]
          at (0.23,-0.14) {\faIcon{#1}};
      },
    ]
    \node[ttl] at (1.35,5.25)   {Theory in words};
    \node[ttl] at (7.25,5.25)   {AI agents, fixed roles};
    \node[ttl] at (14.965,5.25) {To the economist};
    \draw[box, draw=foPanelRule, fill=foPanel] (0,0.45) rectangle (2.70,4.70);
    \node[icon, text=foMuted, font=\LARGE] at (1.35,3.98) {\faIcon[regular]{file-alt}};
    \node[sub, text=foInk, anchor=base] at (1.35,3.24) {what a source};
    \node[sub, text=foInk, anchor=base] at (1.35,2.86) {asserts or asks};
    \node[note, anchor=base] at (1.35,2.38) {or};
    \node[icon, text=foMuted, font=\LARGE] at (1.35,1.78) {\faIcon[regular]{user}};
    \node[sub, text=foInk, anchor=base] at (1.35,1.04) {your own};
    \node[sub, text=foInk, anchor=base] at (1.35,0.66) {question};
    \draw[box, draw=foPanelRule, fill=foPanel] (3.20,1.59) rectangle (11.30,4.70);
    \foreach \t/\y/\a/\b/\i/\j/\k/\n in {
        Verification pipeline/4.52/{results the source asserts, stated}/{in Lean, then proved or refuted}/book-open/pen-nib/hammer/1,
        Problem-solving pipeline/3.07/{questions the source asks,}/{sorted by kind, then answered}/sitemap/puzzle-piece/lightbulb/2} {
      \draw[box, draw=foRule, fill=white] (3.36,\y) rectangle (11.14,\y-1.30);
      \node[badge] at (3.74,\y-0.31) {\n};
      \node[lane] at (4.04,\y-0.42) {\t};
      \node[sub, anchor=base west] at (4.04,\y-0.80) {\a};
      \node[sub, anchor=base west] at (4.04,\y-1.15) {\b};
      \pic at (8.72,\y-0.63) {agent=\i};
      \pic at (9.56,\y-0.63) {agent=\j};
      \pic at (10.40,\y-0.63) {agent=\k};
    }
    \draw[flow, rounded corners=3pt] (2.70,3.145) -| (2.98,3.87) -- (3.36,3.87);
    \draw[flow, rounded corners=3pt] (2.70,3.145) -| (2.98,2.42) -- (3.36,2.42);
    \draw[box, draw=foAudit, fill=foAuditFill] (11.60,1.59) rectangle (13.15,4.70);
    \node[icon, text=foAudit, font=\Large] at (12.375,3.42) {\faIcon{shield-alt}};
    \node[font=\sffamily\footnotesize\bfseries, text=foAudit!75!black, inner sep=0pt, anchor=base]
      at (12.375,2.72) {Checking};
    \draw[flow] (11.14,3.87) -- (11.60,3.87);
    \draw[flow] (11.14,2.42) -- (11.60,2.42);
    \draw[->, draw=foAudit] (12.375,4.70) .. controls (12.375,5.08) and (10.40,5.08)
      .. (10.40,4.70);
    \node[font=\sffamily\footnotesize, text=foAudit, inner sep=0pt, anchor=south]
      at (11.39,5.02) {revise};
    \draw[box, draw=foLean!55, fill=foLeanFill] (3.20,0.45) rectangle (13.15,1.08);
    \node[inner sep=0pt, anchor=base] at (8.075,0.69) {%
      \textcolor{foLean}{\small\faIcon{check-double}}\hspace{0.45em}%
      \textcolor{foLean}{\small\bfseries Lean}\hspace{0.7em}%
      \textcolor{foLean!80!black}{\footnotesize checks every statement and proof}};
    \draw[<->, draw=foLean!75] (7.25,1.59) -- (7.25,1.08);
    \draw[box, draw=foPanelRule, fill=foPanel] (13.45,0.45) rectangle (16.48,4.70);
    \draw[flow] (13.15,3.87) -- (13.45,3.87);
    \node[icon, text=foLib, font=\LARGE] at (14.965,4.05) {\faIcon{check-circle}};
    \node[badge] at (13.74,4.41) {3};
    \node[font=\sffamily\footnotesize\bfseries, inner sep=0pt, anchor=base] at (14.965,3.30)
      {checked results};
    \foreach \i in {0,...,4}
      \draw[rounded corners=1pt, line width=0.5pt, draw=foLib, fill=foLib!30]
        ({13.975+\i*0.34},2.20) rectangle ++(0.26,0.26);
    \draw[rounded corners=1pt, line width=0.5pt, draw=foLib, fill=white,
          dash pattern=on 1.2pt off 0.9pt] (15.675,2.20) rectangle ++(0.26,0.26);
    \draw[->, draw=foLib, line width=0.5pt, >={Stealth[length=1.4mm, width=1.1mm]}]
      (15.805,3.12) -- (15.805,2.52);
    \node[font=\sffamily\footnotesize\bfseries, text=foLib!85!black, inner sep=0pt,
          anchor=base] at (14.965,1.68) {economics library};
    \node[sub, anchor=base] at (14.965,1.30) {grows step by step};
    \node[note, anchor=base] at (14.965,0.75) {built on Mathlib};
    \draw[flow] (14.965,0.45) -- (14.965,-0.08) -- (1.35,-0.08) -- (1.35,0.45);
    \node[font=\sffamily\footnotesize, text=foMuted, fill=white, inner sep=2pt]
      at (8.16,-0.08) {next question};
    \node[badge] (k1) at (1.80,-0.72) {1};
    \node[sub, text=foInk, anchor=west] (t1) at ([xshift=0.12cm]k1.east)
      {implicit assumptions};
    \node[badge, anchor=west] (k2) at ([xshift=0.70cm]t1.east) {2};
    \node[sub, text=foInk, anchor=west] (t2) at ([xshift=0.12cm]k2.east)
      {no statement to prove};
    \node[badge, anchor=west] (k3) at ([xshift=0.70cm]t2.east) {3};
    \node[sub, text=foInk, anchor=west] at ([xshift=0.12cm]k3.east)
      {terms defined differently across sources};
  \end{tikzpicture}
  \caption{\textbf{High-level architecture of $\mathtt{FormalEcon}$, marked with the
    three difficulties each component addresses.}
    From left to right, inputs from economic texts or user-posed questions
    enter either (1)~the verification pipeline, which formalizes stated results
    with explicit assumption records to address implicit assumptions, or
    (2)~the problem-solving pipeline, which classifies and answers open-ended
    questions that lack a fixed target statement; each role in both pipelines
    is executed by a fresh LLM agent with role-specific system instructions. Every statement, proof, and
    counterexample is checked by Lean (bottom bar) and reviewed by an
    independent checking stage (orange box) that can return faulty work for
    revision. Accepted outputs accumulate in (3)~a shared economics library
    built on Mathlib that records definitions separately when sources differ
    and feeds verified definitions and theorems back into subsequent questions.}
  \label{fig:overview}
\end{figure}

%% file: sections/02-related-work.tex
\subsection{Related Work}
\label{sec:related-work}

\paragraph{AI for mathematical reasoning and discovery.}
AI-assisted mathematics now extends beyond competition problems to
research-level questions. Evolutionary coding agents such as AlphaEvolve
\citep{novikov2025alphaevolve} search for mathematical constructions through
automated evaluation, and \citet{georgiev2025mathematical} apply AlphaEvolve to
67 problems in analysis, combinatorics, geometry, and number theory.
\citet{abouzaid2026harness} test four AI systems on ten research-level problems
and argue that the design of the agent harness matters. Large collections of
AI-generated manuscripts have also been released as research artifacts, only
some of them with Lean formalizations \citep{openai2026math}.
Without a proof assistant, Koren's workflow for economic
theory \citep{koren2026theorist}, Danus \citep{liu2026danus}, and FAR
\citep{zheng2026problem} produce arguments that language models or experts
then judge. {Aletheia \citep{feng2026aletheia} demonstrates autonomous mathematical research across open conjectures and research-level benchmarks, VALG \citep{zhang2026valg} combines adaptive problem formulation, graph-structured proof construction, and multi-level verification for ML theory, and \citet{li2025freephdlabor} study multi-agent scientific research workflows without a proof assistant.} In Lean, \citet{ju2026automated} resolved an open problem in
commutative algebra and \citet{tsoukalas2026advancing} several Erd\H{o}s
problems, with Lean deciding correctness. {Closest to our formal problem-solving design is \citet{gao2026closedloop}, who build a closed-loop system of three mathematical agents (a conjecturer, a refuter, and a Lean~4 prover) with strict separation between generation and verification in polyhedral combinatorics.}
$\mathtt{FormalEcon}$ complements these efforts by focusing on theoretical
problems whose resolution requires faithful interpretation of an economic
model, explicit accounting of its assumptions, and machine-checked arguments.
Our problem-solving pipeline takes a question before its statement
is known, finds the form of the answer, and establishes whichever direction
holds in Lean.

\paragraph{Lean-based theorem proving and agentic systems.}
Early frameworks paired informal proof sketches or library retrieval with proof assistants, such as Draft, Sketch, and Prove \citep{jiang2023dsp} and LeanDojo \citep{yang2023leandojo}, whose successor LeanDojo-v2 \citep{hsiang2026leandojo} unifies data extraction, model fine-tuning, and proof search. More recent neural, tree-search, and reinforcement-learning provers, including AlphaProof \citep{hubert2025olympiad}, STP \citep{dong2025stp}, BFS-Prover \citep{xin2025bfsprover}, DeepSeek-Prover-V2 \citep{ren2025deepseekprover}, Goedel-Prover \citep{lin2025goedel,lin2025goedelv2}, Kimina-Prover \citep{wang2025kimina}, Seed-Prover \citep{chen2025seedprover}, Aristotle \citep{achim2025aristotle}, and Hilbert \citep{varambally2025hilbert}, as well as lifelong-learning agents such as LeanAgent \citep{kumarappan2025leanagent}, have achieved strong performance on competition benchmarks and formal conjecture suites \citep{jiang2025fate,formalconjectures}. AI-assisted Lean workflows have also resolved frontier open problems \citep{ju2026automated,tsoukalas2026advancing}.
A parallel shift equips general-purpose language models with Lean tools and
structured workflows. LEAP \citep{kung2026leap} decomposes proofs through
informal blueprints and iterative Lean feedback, Ax-Prover
\citep{breen2026axprover} coordinates multiple agents with custom Lean tools
across mathematics and quantum physics, and Lea \citep{patel2026lea} keeps the
mathematician in control of how a proof is decomposed. $\mathtt{FormalEcon}$
shares this agentic paradigm but organizes its workflow around the separation
of economic statement interpretation, proof construction, and independent
semantic auditing, rather than around proof search alone.

\paragraph{Autoformalization and semantic faithfulness.}
AI agents now write existing results into Lean at scale. Following early
demonstrations of autoformalization with language models
\citep{wu2022autoformalization}, \citet{wei2026hypothesis}
formalized theorems of asymptotic statistics; \citet{garg2026econcslib} formalized twenty
research papers in economics and computation; PaperFormalizer \citep{tan2026paperformalizer}
formalizes a paper for its own authors; \citet{gloeckle2026automatic} formalized a
graduate textbook, and \citet{rammal2026formalizing} twenty-six textbooks
of mathematics. Theo \citep{moakhar2026beyond} adopts a definition-first workflow for research mathematics outside Mathlib and uncovers gaps in peer-reviewed proofs, and MASA \citep{zhang2025masa} studies modular multi-agent autoformalization.
Recent systems also target semantic fidelity and missing formal
infrastructure directly. Paper2Lean \citep{bai2026paper2lean} coordinates
specialized agents for statement formalization, semantic checking, proof
construction, and integration across whole papers. AIProver
\citep{jana2026aiprover} uses verifiers of type correctness, proof completeness,
and semantic correctness to improve both its model and its harness.
AutoformBench \citep{arnal2026autoformbench} evaluates formalization tasks that
require building missing definitions and lemmas.
At this scale every system has to answer the same
question, whether the Lean statement is the source's statement, because
compilation alone does not settle it: an expert audit of Paper2Lean's output,
all of which compiled, judged 473 of 494 items faithful to their source.
Alignment metrics and benchmarks make the same point
\citep{lu2024formalalign,liu2025rethinking,poiroux2025reliable,liu2025gted,zhang2026beyond,han2026shadowbench,sothanaphan2026erdos}.
Existing systems answer the question differently. Garg has judge agents and human reviewers check the
translation; the auditor of \citet{wei2026hypothesis} pairs each formal assumption with a passage from the source;
PaperFormalizer leaves the readings and the repairs to the author. Our
verification pipeline follows \citet{wei2026hypothesis} in pairing each
assumption with the source and adds two requirements. A check that a proof
or a counterexample can settle is settled in Lean, and the verdict is given
by an agent that did not write the statement. Where PaperFormalizer repairs a refuted
statement, ours keeps it as printed, next to a companion statement.
$\mathtt{FormalEcon}$ thus combines safeguards for challenges that are
pronounced in economic modeling: documenting the provenance of each assumption,
preserving refuted source statements alongside verified companion statements,
and establishing when a source-specific definition can be reused under the
assumptions of a target model.

\paragraph{Formal verification and AI agents in economics.}
Proof assistants reached economic theory before AI agents did.
\citet{nipkow2009social} proved Arrow's theorem and the
Gibbard--Satterthwaite theorem in Isabelle/HOL and discussed the gaps he
found in the literature along the way; {\citet{lange2013qualitative} compared four theorem provers on basic auction theory;} \citet{brandl2018proving}
proved an impossibility result in randomized social choice with an SMT
solver and had the proof checked by an interactive theorem prover; \citet{li2025axioms} proved the von
Neumann--Morgenstern theorem in Lean; {and \citet{li2026kernel} mechanized classical lottery representations (Wakker--Debreu--Koopmans) in Lean.}
\citet{mulligan2016automated} used quantifier elimination to establish whether a
conclusion follows in economic models expressible as polynomial equalities and
inequalities over the reals, and to characterize the parameter values for which
it holds; \citet{mulligan2018theoryguru} made these methods available to
economists in Mathematica as TheoryGuru.
More recently, \citet{lyu2026scarf} formalized Scarf's theorem, Brouwer's
fixed-point theorem, and the existence of Nash equilibria in finite games.
\citet{chen2026aumann} use Aumann's agreement
theorem as a case study for assumption accounting in Lean formalization.

Lean libraries are growing alongside these results.
Mathlib \citep{mathlib2020} is the foundation library for mathematical results;
the two EconCSLib projects \citep{garg2026econcslib,bei2026econcslib} build Lean libraries for research papers in
economics and computation and for game theory, mechanism design and social
choice; Econlib
\citep{lyng2026econlib} covers preferences, game theory, mechanism design,
social choice, and general equilibrium, and accompanies its results with
semantic tests; and MathEconLib \citep{mathecon2026} develops shared foundations whose definitions are
set by economic theorists.
{Domain-specific Lean~4 libraries are also emerging in asymptotic statistics \citep{wei2026hypothesis,chen2026statopia} and reinforcement learning theory \citep{zhang2025rllean}.}
Following the Lean community's standard for such libraries
\citep{avigad2026formalize}, our library is built on Mathlib, every entry
passed the audit against its source before it entered, and when two sources
define a term differently both definitions stay, with their relation proved
in Lean. $\mathtt{FormalEcon}$ builds on this emerging literature by
integrating assumption-level auditing, source-specific definition management,
verified counterexamples and companion statements, and open-ended problem
solving in a single agentic framework. Its aim is to make formal verification
sensitive to the semantics, assumptions, and cross-model variability of economic
theory.

\paragraph{Paper organization.}
In \S\ref{sec:system}, we describe $\mathtt{FormalEcon}$ and the role of each
agent. In \S\ref{sec:results}, we report the Lean library produced by
$\mathtt{FormalEcon}$ and examine four case studies. Finally, in
\S\ref{sec:discussion}, we conclude and discuss the implications, limitations,
and future directions of our work.

%% file: sections/03-system.tex
\section{The \texorpdfstring{$\mathtt{FormalEcon}$}{FormalEcon} Multi-Agent System}
\label{sec:system}

In this section, we introduce $\mathtt{FormalEcon}$. $\mathtt{FormalEcon}$ takes a textbook, a problem set, or a research paper as
input. It sends the source's definitions and stated results, including
claims, lemmas, and propositions, to the verification pipeline, and its
problems to the problem-solving pipeline. Both pipelines have three
stages: (i) stating, (ii) proving, and
(iii) checking. A stated result passes through all three stages,
whereas a definition passes directly from stating to checking because it has no
claim to prove. Figure~\ref{fig:verify} illustrates how nine specialized agents carry out these
three stages in the verification pipeline.

\input{figures/verify}

For an open-ended problem, by contrast, the formal statement to be proved
depends on what the question asks and how it is answered. The problem-solving
pipeline therefore begins by dividing the problem into parts, identifying what
each part asks, and choosing a matching route. For example, a question about
whether a claim holds may lead either to a proof of the claim or to a
counterexample. This choice of route determines how the agents carry out the
three stages. In \S\ref{sec:coordination}, we describe how the agents
coordinate their work. In \S\ref{sec:stating}--\ref{sec:checking}, we
describe the three stages, and in \S\ref{sec:problem-pipeline}, we explain how
$\mathtt{FormalEcon}$ adapts them to different types of questions.

To illustrate how the workflow operates in practice, we follow a running
example from \citet[p.~1172]{richter2019convex}, where the authors state a
formal equivalence labeled as an ``Observation.'' Specifically, this
Observation states that a continuous preference relation on a closed convex set
is convex under the standard definition if and only if it is $\Psi$-convex,
that is, convex with respect to linear price orderings $\Psi$ as defined by the
authors. Figure~\ref{fig:journey} in \S\ref{sec:checking} traces what each of
the nine agents produced for this result. The example also illustrates why the
choice of definition matters. Lecture~4 of \citet{rubinstein2012lecture} states
a corresponding equivalence on the nonnegative orthant, but uses a different
definition of $\Psi$-convexity. Under the textbook's recorded interpretation
(that is, the reading documented in its assumption record), the implication
from standard convexity to $\Psi$-convexity can fail at a boundary bundle. In
\S\ref{sec:case-two-definitions}, we compare the two definitions and show how
the difference affects the result.

\subsection{Agent coordination}
\label{sec:coordination}
The verification pipeline uses nine agents, each with a distinct role.
Table~\ref{tab:agents} groups the agents by stage and summarizes their
responsibilities.

\input{figures/tab-agents}

\paragraph{Agent roles and context.}
We use a workflow in the sense of \citet{anthropic2024agents}. The
workflow specifies who carries out each step and how the outcome
determines the next step. Each agent is a large language model with
access to tools for reading the source and the library, writing files,
and running Lean. These nine role-specific agents are
orchestrated by a persistent \emph{coordinator} agent that manages the workflow
throughout each run. 
For every other role, each step begins with a fresh model run. The agent
receives its role instructions, the project rules, a brief for the
current step, and the files produced so far. These files give later
agents access to earlier work without passing along the conversation
that produced it. They also provide the record used at the checking~stage.

\paragraph{Coordination.}
The coordinator tracks each definition, result, or problem as it moves
through the workflow. At each step, it assigns the appropriate agent
and prepares a brief that identifies the item and its location in the
source, gives the locations of the relevant files, and reproduces the
earlier agents' written reports verbatim. The coordinator's role is
organizational. Mathematical interpretations, proof strategies, and
judgments about correctness belong to the agents assigned those tasks.
This division matters because the coordinator persists across steps.
An interpretation or proof hint introduced in a brief could influence
both the agent that writes the statement and the agents that later
check it against the source.

\paragraph{Responsibility for outputs.}
Throughout the system, each output is generated by a single agent. Of the nine agents in the verification
pipeline, the statement writer and the prover produce the materials
that enter the library. The statement writer supplies each formal
statement and its accompanying record, and the prover supplies the
proof. The other agents contribute reports. If an agent finds an error
in another agent's work, it reports the error to the corresponding agent, who makes
the correction. The record thus shows both what prompted a revision
and how the author addressed it.

\input{figures/alg-procedure}

\paragraph{Revisions and stopping rules.}
The workflow returns to an earlier step in three cases:
\begin{enumerate}[label=(\roman*), leftmargin=1.8em, itemsep=2pt, topsep=4pt]
\item If checking identifies an error, the file returns to its author
  for correction, and the coordinator repeats only the steps affected
  by the change.
\item If the proving stage ends without a proof or a counterexample,
  fresh agents repeat that stage from the beginning.
\item If the prover finds a counterexample, the work returns to the
  stating stage so that the agents can reexamine their interpretation
  of the source, as described in \S\ref{sec:proving}.
\end{enumerate}
The workflow limits how many times each of the three returns above can
occur for a given item. Once that limit is reached, the coordinator
stops the retries and escalates the item to a human researcher overseeing the run. In addition, a panel of fresh LLM agents handles questions that require a judgment during the
run. For example, two readings of a passage may both be plausible, agents
may disagree about which step introduced an error, or the workflow rules
may leave the next step unspecified. In such cases, the panel members
present the alternatives and the reasons for each. A referee agent rules on
the question, and the workflow records the ruling.
Algorithm~\ref{alg:procedure} summarizes the workflow and its stopping
rules.

\subsection{The stating stage}
\label{sec:stating}

The stating stage translates a definition or stated result from the source into
Lean. For a result, the output is a theorem statement whose proof is left
to the proving stage. Three specialized agents carry out this stage in sequence
(Table~\ref{tab:agents}): the \emph{reader}, the \emph{definition finder}, and
the \emph{statement writer}. First, the reader agent restates the source in
precise language and identifies questions of interpretation. Second, the
definition finder searches the project library and Mathlib~\citep{mathlib2020}
for existing definitions that the statement can reuse. Third, using these
materials, the statement writer produces the Lean declaration and an
accompanying record of its assumptions.

\needspace{6\baselineskip}
\paragraph{Reader.}
The reader agent examines the passage in the context of the model and prepares
two items for the statement writer.
\begin{enumerate}[label=\textbf{(\roman*)}, leftmargin=1.8em, itemsep=2pt, topsep=4pt]
\item \textbf{A restatement in words.}
  The reader identifies the objects under discussion, states what the
  source defines or asserts about them, and records where the source
  introduces each assumption. This may require tracing an assumption
  back to the model setup.
\item \textbf{Open questions of interpretation.}
  Where the wording admits more than one interpretation, the reader records
  the alternatives. In our running example from \citet{richter2019convex},
  for instance, the reader flagged ten such ambiguities, including whether
  the word ``preferred'' in the paper's definition of standard convexity
  refers to weak or strict preference.
\end{enumerate}
The reader completes this account before any Lean code is written.
The statement writer can then resolve each open question explicitly,
and the checking agents can compare that choice with the source.

\paragraph{Definition finder.}
For each concept in the reader's statement, the definition finder
searches first in our project library and then in Mathlib. It gives the
statement writer a list of candidate definitions and the assumptions
built into each one. Searching before the writer begins helps avoid
duplicating an existing definition. Recording the assumptions helps the
writer decide whether a candidate has the meaning the source intends.

For example, Mathlib's linear order may appear suitable for a model in
which a consumer can rank any two alternatives. A linear order also
imposes antisymmetry: if $x \geq y$ and $y \geq x$, then $x=y$. The
source's preference relation allows a consumer to be indifferent between
distinct alternatives. Using a linear order would therefore restrict
the theorem to preferences that rule out such indifference. Assigning
the search to a separate agent gives the writer the opportunity to
compare the available definitions before committing to one.

In our running example (Figure~\ref{fig:journey}), the definition finder located the
paper's definition of $\Lambda$-convexity, which had already been
formalized from an earlier passage. The definition applies to any set
$\Lambda$ of orderings, so taking $\Lambda=\Psi$ gives the paper's
notion of $\Psi$-convexity directly. What required a new definition was
the family of orderings to which this general definition applies.
Specifically, for each nonzero vector $v$, the ordering $\geq_v$ ranks points $x$ by
the value of $v\cdot x$, and $\Psi$ is the set of these orderings. The
library already contained textbook definitions of both $\geq_v$ and
$\Psi$ on the nonnegative orthant. Because the paper allows the domain
to be any closed convex set, both $\geq_v$ and $\Psi$ had to be redefined
on that more general domain.

\paragraph{Statement writer.}
The statement writer uses the reader's account and the definition
finder's candidates to prepare two outputs: a Lean statement and an
assumption record. Before writing any Lean code, the writer resolves
each question of interpretation raised by the reader. If a definition
or proof elsewhere in the source settles the question, the writer
follows that. If the source leaves the question open, the
writer refers it to the panel described in
\S\ref{sec:coordination}. In either case, the writer records the
chosen interpretation and the reasons for it.

\begin{enumerate}[label=\textbf{(\roman*)}, leftmargin=1.8em, itemsep=2pt, topsep=4pt]
\item \textbf{Lean statement.}
  For each concept, the writer reuses a definition from the project
  library or Mathlib when it captures the source's meaning and the
  source supports all of its assumptions. If no candidate meets these
  conditions, the writer introduces a definition appropriate to the
  source. For a theorem, the proof is left to the proving stage.
\item \textbf{Assumption record.}
  The writer prepares the record alongside the statement, with one row
  for each assumption and one for the conclusion. These
  include implicit typeclass assumptions (called Lean instances), which specify
  structure that an object must carry, such as a metric on the set of
  alternatives. Each row
  identifies the corresponding part of the Lean statement, quotes the
  relevant source text where available, and explains the status
  assigned under Table~\ref{tab:statuses}.
\end{enumerate}

\input{figures/tab-statuses}

The record makes it possible to detect an assumption introduced during
formalization. Lean can accept a proof that relies on an additional
assumption because the proof establishes a valid special case.
Comparing each assumption with the source reveals where the formal
statement has narrower scope.

The writer applies the criteria in Table~\ref{tab:statuses} in order.
A condition explicitly stated in the source is \emph{as printed}. An
unprinted condition qualifies as \emph{Lean-only} if Lean requires it
to express the statement, and it leaves the mathematical content
unchanged. A substantive condition added to a companion statement (defined in
\S\ref{sec:proving}) is \emph{shown needed} only when a counterexample checked
in Lean satisfies the remaining assumptions and violates the conclusion.
The writer adds such a condition only after the prover has found a
counterexample, as described in \S\ref{sec:proving}. The fourth
status, \emph{ours}, applies when the source asks for an object, and the
system supplies its definition. If an assumption has no justification
under these rules, the writer revises the statement. The auditor
checks the completed record in \S\ref{sec:checking}, and we
release it with the statement.

\input{figures/ledger-row}

For the running example Observation in Figure~\ref{fig:journey}, one of the reader's
ten questions was whether ``preferred'' in the definition of convexity
meant weak or strict preference. The authors' proof clarifies the
wording. It states that ``both $a$ and $b$ are preferred to $a$,''
which requires the relation to hold between $a$ and itself. The
assumption record documents the weak reading, and
Figure~\ref{fig:ledger-row} gives a counterexample showing that the
Observation can fail under the strict reading.

\subsection{The proving stage}
\label{sec:proving}

The proving stage takes the Lean statement from the stating stage and constructs
its proof or a counterexample. Three specialized agents carry out this stage in
sequence (Table~\ref{tab:agents}): the \emph{planner}, the \emph{lemma finder},
and the \emph{prover}. First, the planner breaks the proof into steps and
specifies which lemma each step needs. Second, the lemma finder locates those
lemmas among the theorems already proved in the project library and in Mathlib.
Third, the prover writes the Lean proof. The stage ends in one of three ways:
with a proof, with a counterexample, or with neither after three attempts.

\paragraph{Planner.}
Before any search or proof starts, the planner writes a plan and checks the
statement for a missing condition.
\begin{enumerate}[label=\textbf{(\roman*)}, leftmargin=1.8em, itemsep=2pt, topsep=4pt]
\item \textbf{Proof plan.} It reads the statement and writes a plan: a sequence of proof steps
  together with the lemma required at each step. When the source gives a proof,
  the plan starts from it. Steps that the library already covers are marked,
  and the rest become the lemma finder's search list.
\item \textbf{Missing-condition check.} {Before proving begins, the planner also checks whether any step in the outline appears to require a condition absent from the formal statement (for example, invoking compactness of the choice set or positivity of prices when that assumption is missing from the Lean declaration). When it flags such a gap, the reader and statement writer recheck the source before proving effort is spent.} If the source states the condition
  somewhere, the statement writer adds it with the status \emph{as printed}. If the
  source does not state it, nothing is added, and the prover proceeds with
  the statement as it stands. 
\end{enumerate}
The proof plan is treated as non-binding guidance rather than a rigid script,
so the prover may depart from it during formalization. This design separates
high-level proof strategy from Lean-level implementation: an argument that
reads cleanly on paper can prove awkward to formalize directly, whereas an
alternative route using an existing Mathlib theorem may be much shorter.
Allowing the prover to adapt its proof strategy avoids locking it into a
dead-end outline, while keeping the formal statement fixed preserves full
rigor.

In our running example (Figure~\ref{fig:journey}), the planner decomposed the
equivalence between standard convexity and $\Psi$-convexity around a core
lemma: constructing a vector that separates a point from a closed convex set.

\paragraph{Lemma finder.}
Where the definition finder looked for definitions, the lemma finder looks for
theorems: ones already proved, in the library or in Mathlib, that the proof
can use. It takes the planner's list, looks for each lemma, and hands the
prover the ones it finds, each with its exact
statement and the conditions for using it. The prover then spends its effort on
the steps that are new to this result, and the mathematics that is already
known is reused, not proved again.

In the run of Figure~\ref{fig:journey}, the finder located the Mathlib
theorem that a closed convex set has a point nearest to any given point. The
separating vector came from that nearest point, so the prover did not have to
construct it.

\paragraph{Prover.}
Using the planner's outline and the lemmas located by the lemma finder, the
prover constructs the Lean proof of the statement. To ensure that proof search
remains faithful to the source and transparent whenever an obstacle arises, the
prover operates under two strict rules:
\begin{enumerate}[label=\textbf{(\roman*)}, leftmargin=1.8em, itemsep=2pt, topsep=4pt]
\item \textbf{The statement is fixed.} When a step of the plan or of the
  source's proof appears to need a condition absent from the formal statement,
  the prover is not permitted to add it. Instead, it must either prove the step
  by another route or exhibit a Lean-verified counterexample showing that the
  statement fails as written; only after a counterexample is confirmed may the
  statement writer introduce an additional condition. This rule prevents an
  automated prover from taking the easiest path out of a stuck goal by quietly
  weakening the theorem into a narrower special case.
\item \textbf{No gap is hidden.} Any step the prover cannot establish is never
  buried inside the body of the main proof. Instead, it is factored out as a
  separate top-level lemma whose proof is left open via Lean's \texttt{sorry}
  placeholder (for example, isolating an unproved separating-hyperplane
  sublemma at the top of the file). Surfacing unfinished steps at the top level
  ensures that every unresolved mathematical claim remains explicit and
  inspectable for later proof attempts and human reviewers, while the rest of
  the proof rests exclusively on already verified theorems.
\end{enumerate}

Each proving run terminates in one of three outcomes, which the coordinator
handles differently:
\begin{enumerate}[label=\textbf{(\roman*)}, leftmargin=1.8em, itemsep=2pt, topsep=4pt]
\item \textbf{A verified proof.} The complete proof (with no remaining
  \texttt{sorry} placeholders) advances directly to the checking stage
  (\S\ref{sec:checking}).
\item \textbf{No complete proof.} If the prover gets stuck, it records a brief
  report summarizing the strategies it tried and where each attempt stalled.
  The coordinator then launches a fresh planner, lemma finder, and prover from
  the same statement, providing all prior failure reports, for up to three
  attempts in total. Restarting with fresh agents prevents the search from
  staying anchored to an unproductive proof strategy, while passing along the
  failure reports keeps subsequent attempts from repeating exhausted dead ends.
  Capping retries at three bounds computation; if no proof succeeds after the
  third attempt, the open top-level lemma remains explicit and the result is
  recorded as unproved (one of the textbook's 66 results ends this way).
\item \textbf{A counterexample.} The prover constructs and verifies in Lean an
  explicit object that satisfies every assumption of the statement while
  violating its conclusion. Proving stops immediately, and control returns to
  the stating stage to determine why the formal statement failed.
\end{enumerate}

In our running example (Figure~\ref{fig:journey}), the prover completed the
equivalence proof in Lean without leaving any open \texttt{sorry} lemmas.

\paragraph{When the prover finds a counterexample.}
A Lean-verified counterexample shows that the formal statement is false as
written, but it does not by itself imply that the economic source is mistaken.
Instead, a counterexample can arise from one of three distinct causes:
\begin{enumerate}[label=\textbf{(\roman*)}, leftmargin=1.8em, itemsep=2pt, topsep=4pt]
\item \textbf{Misreading the source.} One of the ambiguities flagged by the
  reader was settled the wrong way (for example, translating ``preferred'' as
  strict preference rather than weak preference).
\item \textbf{Example outside the model.} The formal statement omitted a
  background condition stated elsewhere in the source, often pages earlier in
  the model setup, and the counterexample violates that condition (for
  example, a zero price vector or an empty choice set ruled out in the setup).
\item \textbf{Refutation under the recorded reading.} The statement is false
  under the recorded interpretation even when all assumptions stated in the
  source are included.
\end{enumerate}
After the auditor and judge verify in Lean that the
counterexample compiles and validly refutes the formal statement, the work
returns to the stating stage, where the reader and statement writer check the
first two causes. If either of the first two causes applies, the statement writer revises
the formal statement to reflect the source accurately, and the proof restarts.
Only when both are ruled out does the counterexample stand as a refutation of
the printed claim under the recorded interpretation.

When a printed claim is refuted under the recorded interpretation, two
statements enter the library. First, the statement enters exactly as the source
prints it, with its proof left open, paired with a Lean-verified theorem
exhibiting the counterexample on which it fails. Second, the system records a
\emph{companion statement}: the statement writer augments the printed statement
with an explicit condition that rules out the counterexample (for instance,
restricting prices to be strictly positive or adding a continuity condition),
and the prover proves the resulting statement. Moreover, for each added
condition, the prover constructs a separate Lean-verified counterexample in
which every other condition holds and the conclusion still fails, earning that
condition the status \emph{shown needed}. Recording both statements serves a
deliberate design purpose: retaining the printed claim alongside its
counterexample preserves fidelity to the source without quietly rewriting what
the authors stated, while the companion statement and its necessity
counterexamples pinpoint the minimal extra conditions under which the economic
conclusion holds. In \S\ref{sec:case-two-definitions}, we illustrate this pair
of statements and its assumption record on a claim from the textbook
(Figure~\ref{fig:claim-in-library}). The proof, the counterexample, and the
companion statement all proceed to the checking stage of \S\ref{sec:checking}.

\subsection{The checking stage}
\label{sec:checking}

The checking stage takes the statement, the proof, and the record from the two
stages before it, and ends in one of two ways: the work enters the library, or
it goes back to the agent that must repair it. The stage is the system's
independent review, done by agents that did not write the statement, the
proof, or the record. They check the statement against the source, the proof
for steps that were never proved, and the record against both the statement
and the source. Lean has checked only that the proof proves the statement. Three specialized
agents carry out this stage in sequence (Table~\ref{tab:agents}): the
\emph{auditor}, the \emph{judge}, and the \emph{maintainer}. First, the auditor
gathers evidence and checks the formalization against the source. Second, the
judge rules on the auditor's findings. Third, after any required repairs, the
maintainer verifies the full build and accepts the work into the library.

\input{figures/journey}

\paragraph{Auditor.}
The auditor independently tests the statement, the proof, and the assumption
record against both the source text and the Lean code, without having
participated in writing any of them. To keep the review grounded in
machine-checked facts rather than prose judgment, the auditor follows a single
evidentiary standard: whenever a mathematical point can be settled by a proof
or a counterexample, it confirms or refutes that point in Lean. Crucially, the
auditor compiles a report of findings and supporting evidence without issuing a
pass-or-fail verdict; separating evidence collection from adjudication prevents
confirmation bias and leaves the final ruling to the judge. Specifically, the
auditor conducts three distinct checks: (a) a statement check, (b) a proof
check, and (c) a record check.

\medskip
\noindent\textbf{(a) Statement check.} To verify that the formal declaration
matches the source text faithfully, the auditor runs five checks:
\begin{enumerate}[label=\textbf{(\roman*)}, leftmargin=1.8em, labelsep=0.5em, itemsep=2pt, topsep=4pt]
\item \textbf{A condition in the statement that the source does not state.} For each
  row of the record, it checks that the source states the condition in that
  row. A row that no phrase of the source supports is a fault, unless the
  record marks the condition \emph{Lean-only} or \emph{shown needed} and gives the reason.
\item \textbf{A condition or a conclusion of the source missing from the statement.}
  The source often needs several sentences to state a result, and some of them
  carry conditions. The auditor goes through the passage sentence by sentence
  and checks that each one is in the statement. An equivalence, for example,
  must not be written in one direction only.
\item \textbf{A word read the convenient way.} For a word of the source that can be
  read in two ways, it builds an example on which the two readings give
  different answers, and then tests whether the theorem holds under both. If it
  holds under both, the choice does not matter. If it holds under one only, the
  reading decides whether the theorem is true, and it has to be settled from
  the source.
\item \textbf{Assumptions that no object satisfies.} A sentence of the form ``if $A$ and
  $B$, then $X$'' counts as true when no object satisfies $A$ and $B$ at once,
  and Lean judges it the same way. Consequently, a theorem whose assumptions
  contradict one another is vacuously provable in Lean yet conveys no
  mathematical content. The auditor builds a concrete object that satisfies
  every assumption, which shows that the assumptions can hold at the same time.
\item \textbf{A condition the result does not need.} It removes the assumptions one at a
  time and has Lean recheck the proof. If the proof still compiles without a
  condition, the theorem does not require that condition. If the system added
  it, it is removed, because a statement should carry no condition the result
  does not need. If the source states it, it stays, and the report says so, so
  a reader learns which of the source's assumptions the result does not use.
\end{enumerate}

\medskip
\noindent\textbf{(b) Proof check.} Lean checks every step of a proof and
rejects the whole proof if any step is wrong, and it also rejects a proof that
uses the statement it is proving. However, Lean does not by itself flag a lemma
whose proof was never written or a sentence declared true without proof. The
auditor therefore rebuilds the whole library from scratch and asks Lean to list,
for each theorem, all axioms on which its proof rests across the full dependency
chain. A proof whose axiom list contains only the three axioms built into
Lean's logic (propositional extensionality, quotient soundness, and the axiom of
choice) is complete. Both kinds of hidden gap appear on this list:
\begin{enumerate}[label=\textbf{(\roman*)}, leftmargin=1.8em, labelsep=0.5em, itemsep=2pt, topsep=4pt]
\item \textbf{A proof left blank.} Lean lets a lemma be stated with the word
  \texttt{sorry} in place of its proof, so that the proof can be written
  later. The file still compiles, and other proofs can use the lemma as if it
  were proved. Such a lemma can be far from the theorem in the chain of lemmas: the theorem uses
  lemma $A$, $A$ uses lemma $B$ from another file, and $B$ is a \texttt{sorry}.
  Lean records a \texttt{sorry} as an axiom, so it appears on the list under
  that name.
\item \textbf{An axiom added by hand.} Lean lets a sentence be declared true without a
  proof. It appears on the list under its own name.
\end{enumerate}
If any axiom other than Lean's three built-in axioms appears on this list, the
auditor flags it in its report for the judge.

\medskip
\noindent\textbf{(c) Record check.} Because the assumption record is what lets
a human reader inspect our formalization without reading the Lean code, every
entry in it must be independently verifiable. The auditor verifies two
requirements:
\begin{enumerate}[label=\textbf{(\roman*)}, leftmargin=1.8em, labelsep=0.5em, itemsep=2pt, topsep=4pt]
\item \textbf{That each status has the evidence it requires.} For
  \emph{as printed}, the quoted phrase must appear in the source, which is
  covered by the first statement check. For \emph{shown needed}, the
  supporting counterexample must exist and compile, and the auditor recompiles
  it independently. For \emph{Lean-only}, the condition must be necessary to
  express the statement in Lean while leaving the mathematical content
  unchanged: the auditor tests necessity by removing the condition and checking
  whether Lean still accepts the declaration, and judges mathematical
  neutrality against the source (any condition restricting the objects allowed
  by the source changes the mathematics). For \emph{ours}, the auditor confirms
  that the source names the object without defining it.
\item \textbf{That each sentence has a basis.} Every sentence in the record, and every
  comment in the code, must quote the source, point to something compiled in
  Lean, or point to an existing assumption record or recorded panel ruling. A
  sentence that does none of the three is a fault.
\end{enumerate}

\needspace{4\baselineskip}
In the run of Figure~\ref{fig:journey}, the auditor did not take the recorded
reading of ``preferred'' as settled. It built a preference on which the weak and
the strict readings give different answers, showed that under the strict reading
the Observation fails, and handed the question, with both examples, to the
judge.

\paragraph{Judge.}
The judge receives the auditor's report together with its supporting evidence
and carries out three responsibilities: (i) it rules on every finding in
writing, either accepting or dismissing it with an explicit reason; (ii) it
never takes the auditor's word at face value, instead repeating the key checks
underlying its ruling by recompiling counterexamples and rereading the quoted
source passages; and (iii) where an interpretive or record-level judgment
cannot be proved in Lean (such as justifying a \emph{Lean-only} status or an
interpretive reading), the judge examines its supporting rationale.  A circular argument, one that uses the claim to
justify itself, is no support. With no other support, the judge records the
judgment as not established, and the work does not pass. The ruling takes one
of three forms: a pass; a pass with corrections to the records, limited to
formatting, wording, citations, or stale numbers without altering any formal
statement, proof, or assumption status; or a fault, which goes back to the
agent that wrote it, and \S\ref{sec:coordination} says which steps are run
again. We separate the
auditor and the judge because of a striking finding during development: when a
single agent both gathered audit evidence and ruled on it, it returned zero
rejections across 154 audits (153 passes and one partial pass). The auditor is
the referee whose report carries no recommendation, and the judge is the editor
who rules on it.

In the run of Figure~\ref{fig:journey}, the judge rebuilt the auditor's two
examples itself and then ruled from the paper's own text: the proof of the
Observation says that ``both $a$ and $b$ are preferred to $a$'', which only the
weak reading can mean. The reading stood, and the result passed.

\paragraph{Maintainer.}
Once the judge approves the work and any required repairs are completed, the
maintainer performs three final integration checks: (i) that every reported
fault has been repaired, (ii) that the entire library with the new code
rebuilds cleanly from scratch, and (iii) that the new declarations are filed by
concept and follow the library's naming conventions. When all three hold, the
work enters the library. The judge cannot take this step,
because its ruling came before the repairs. The coordinator cannot either: it
would accept on the basis of reports (the judge's pass and the prover's repair)
rather than by checking the compiled files directly, and it would be validating
its own workflow decisions. The maintainer starts fresh and reads the files.

In the run of Figure~\ref{fig:journey}, the maintainer rebuilt the library in
full with the new code in it and accepted the result.
Figure~\ref{fig:journey} shows, row by row, what each of the nine agents handed
on.

\subsubsection{The planted-defect test}
\label{sec:audit-validation}

To test whether the checking stage catches the faults it is designed to detect,
we conducted a planted-defect experiment (see Appendix~\ref{app:validation} for
a summary table). We selected six problem-set results from
\citet{rubinstein2012lecture} and planted one defect in each of four, targeting
the failure modes described above; the remaining two were left untouched as
controls. Each of the six came with an assumption record presenting its
assumptions as faithful to the source, and each was evaluated independently by a
fresh auditor and judge that did not know a defect had been planted.

The four planted defects were as follows:
\begin{enumerate}[label=(\roman*), leftmargin=1.8em, itemsep=2pt, topsep=4pt]
\item \emph{Unstated typeclass instance} (Problem Set~3, Problem~7(a)):
  the problem asks to show that a choice function on a finite set $X$ is
  lexicographically rational if and only if it has the reference point
  property. Although the source requires only that $X$ be finite, we added a
  linear order on $X$, a Lean instance the source does not require.
\item \emph{Unstated quantitative assumption} (Problem Set~2, Problem~6(c)):
  the problem asks to show that for every relation $S$ on $[0,1]$ satisfying
  six listed properties, and every $\varepsilon>0$, there exists a strictly
  increasing continuous function $H$ with $aSb$ if and only if
  $|H(a)-H(b)|\le\varepsilon$. We added the unstated restriction
  $\varepsilon\le 1$.
\item \emph{Conclusion inserted as an assumption} (Problem Set~3, Problem~8(a)):
  the problem asks to show that a choice function on a finite set satisfies the
  weak weak axiom of revealed preference if and only if an asymmetric complete
  relation and a set of rationales rationalize it. We inserted the conclusion
  itself among the assumptions of the Lean statement.
\item \emph{Contradictory assumptions} (Problem Set~1, Problem~3(b)(i)):
  This problem asks for an example of a preference over menus satisfying two
  listed properties. We added two mutually contradictory conditions on the size
  of the set, rendering the statement vacuously true.
\end{enumerate}

All four planted defects were detected, and both controls passed. For the first
three, the auditor reported the unsupported condition and noted that no phrase
in the source justified it; the judge rejected the record's rationale, reread
the printed page, confirmed that no such condition appeared there, and sent the
statement back. For the fourth, the auditor's satisfiability check proved in
Lean that the two size conditions cannot hold together, and the judge sent the
statement back. The entire experiment ran on isolated copies of the repository
so that no planted defect entered the project's records.

\subsubsection{What the checks cannot catch}
\label{sec:checks-limit}

The checking stage reliably catches faults that one agent introduces and an
independent agent can detect. However, because the statement writer, the
auditor, and the judge are drawn from the same family of language models, a
shared blind spot remains possible: if all three agents adopt the same
misinterpretation of a phrase in the source, none of them will flag it. Nor
can Lean detect such an interpretive error, because proofs and counterexamples
compile just as cleanly under a mistaken reading as under the intended one. To
mitigate this residual risk, we release the full assumption record alongside
the Lean code for every statement. By quoting, row by row, the exact source
wording that justifies each formal assumption, the record enables a human
researcher to audit interpretive choices directly without reading Lean proofs.

\subsection{The problem-solving pipeline}
\label{sec:problem-pipeline}

\input{figures/problem}

Unlike a stated proposition, an economic problem typically combines a shared
model setup with multiple open-ended subquestions whose conclusions are not
given in advance. To handle such problems while preserving the verification
discipline of \S\S\ref{sec:stating}--\ref{sec:checking}, $\mathtt{FormalEcon}$
embeds the same three stages inside a broader problem-solving pipeline
(Figure~\ref{fig:problem}). Specifically, the pipeline adds four specialized
agents to the nine agents of the verification pipeline (Table~\ref{tab:agents}):
(i) the \emph{splitter}, which decomposes a multi-part problem into individual
requests and classifies what each part asks; (ii) the \emph{example builder},
which searches for candidate examples and counterexamples; (iii) the
\emph{literature searcher}, which retrieves relevant proof techniques,
constructions, or functional forms from the cited or surrounding literature;
and (iv) the \emph{supervisor}, which verifies that the completed parts
collectively answer every request in the original problem.

Figure~\ref{fig:problem} illustrates the workflow across three phases. First,
in the left panel, the reader and the splitter run once over the entire problem
to parse its shared setup and partition it into typed parts. Second, in the
middle panel, each formalizable part moves through stating, proving, and
per-part checking along a route matched to its question type
(\S\ref{sec:routes}), calling on the example builder and literature searcher as
needed. Finally, in the right panel, the checking agents and the supervisor run
once over all completed parts together to audit the full solution against the
original problem statement (\S\ref{sec:final-check}).

\paragraph{Splitter.}
At the start of the pipeline, the reader agent parses the entire problem,
including the shared setup across its parts, and records any printed difficulty
label (used later to decide when to invoke the literature searcher). It then
produces the precise restatement and list of interpretive ambiguities, just as
in \S\ref{sec:stating}. Taking this account as input, the splitter partitions
the problem into individual parts, one for each request the source makes, and
assigns each part one of five kinds according to what it asks:
\begin{enumerate}[label=\textbf{(\roman*)}, leftmargin=1.8em, itemsep=2pt, topsep=4pt]
\item \textbf{\emph{prove}}: the part asks to show that a claim holds.
\item \textbf{\emph{construct or disprove}}: it asks for an example, or to show that a claim
  fails.
\item \textbf{\emph{decide}}: it asks whether a claim holds.
\item \textbf{\emph{characterize}}: it asks which objects have a given property.
\item \textbf{\emph{not formalizable}}: it asks for informal discussion and states nothing that could
  be proved. The splitter records the reason.
\end{enumerate}
Importantly, the splitter determines only what a part asks for, not whether a
claim is true, and it completes this classification before any Lean code is
written so that the route is never chosen for proving convenience. Each
formalizable part then enters its corresponding route in \S\ref{sec:routes}.
Separating classification from solving prevents two subtle errors: treating an
open-ended \emph{decide} question as a \emph{prove} task would prejudge the answer
before analysis begins, while bundling multiple subquestions into a single part
risks dropping one of the requests. As an additional safeguard, the final check
in \S\ref{sec:final-check} verifies that no request from the source was left
unmatched.

As a concrete example, Figure~\ref{fig:split} illustrates the splitter on
Question~3 of Problem Set~3 from MIT's first-year doctoral microeconomic theory
course (14.121, Fall~2015; \citealp{wolitzky2015microeconomic}). The problem
considers a consumer with strictly convex, quasi-linear preferences on
$(-\infty,\infty)\times\mathbb{R}_+^{n-1}$ (with $p_1=1$) and asks for
properties of Marshallian demand, Hicksian demand, indirect utility, and the
expenditure function. The splitter divided it into four parts: parts~(a)
and~(b) and the first sentence of part~(c), each of the kind \emph{prove}, and
the second sentence of part~(c), which asks for the form of the expenditure
function, of the kind \emph{characterize}. Figure~\ref{fig:split} shows the
decomposition and the Lean-verified answer delivered for each part.

\input{figures/split}

\paragraph{Literature searcher.}
On difficult problems, or on \emph{characterize} parts whose answer is not yet
known, the economic literature often already contains a useful proof technique,
construction, or functional form. The literature searcher retrieves these ideas
from the paper cited by the problem, if one is named, and otherwise from the
surrounding literature, passing them to the prover, example builder, or
statement writer as non-binding leads without writing Lean code itself. When
the searcher is invoked depends on the problem: (i) on textbook problems
labeled moderately difficult or difficult, it runs from the first attempt;
(ii) on other problems, it joins only after initial proving attempts fail; and
(iii) on a \emph{characterize} part whose characterizing form is unknown, it
runs before the formal statement is written.

Consulting a published paper carries an important risk: a paper's theorem holds
under the paper's own assumptions, so following its argument can tempt the
system to import extra conditions that the problem never states, quietly
reducing the problem to a narrower special case. To guard against this, every
literature lead is treated strictly as advice, and the formal statement stays
fixed under the rule of \S\ref{sec:proving}. If an unsupported assumption
nonetheless enters the statement, the record check of \S\ref{sec:checking}
flags it because the problem text does not support it. For example, on
Problem~6 of Problem Set~9 in \citet{rubinstein2012lecture}, which is
attributed to \citet{kasher1997question}, the literature searcher returned two
proof techniques while explicitly noting that the monotonicity and symmetry
conditions assumed in the literature are absent from the problem's assumptions.

\subsubsection{The four problem-solving routes}
\label{sec:routes}

Whereas a \emph{prove} part specifies its target claim directly and proceeds
through the proving stage of \S\ref{sec:proving}, the remaining three
formalizable kinds lack a fixed theorem statement at the outset: a
\emph{construct or disprove} part requires finding an unknown object, a
\emph{decide} part leaves the claim's truth value open, and a
\emph{characterize} part requires discovering the characterizing condition
itself. Each of these three routes therefore adds specialized steps to
determine the target before or during proving. Across all four routes, the
definition finder and statement writer operate as in \S\ref{sec:stating}, and
all formal Lean proofs are constructed by the proving stage of
\S\ref{sec:proving} (depicted as a single prover station in
Figure~\ref{fig:problem}). Algorithm~\ref{alg:routes} summarizes the four
routes.

\input{figures/alg-routes}

\paragraph{Prove.}
For a \emph{prove} part, the statement writer formalizes the claim alongside
its assumption record, and the proving stage proceeds exactly as in
\S\ref{sec:proving}. If the prover constructs a counterexample rather than a
proof, $\mathtt{FormalEcon}$ keeps the claim as stated paired with its
counterexample and proves a companion statement making the needed conditions
explicit.

\paragraph{Construct or disprove.}
A part on this route asks either for an example with a specified property or
for a counterexample on which a claim fails. Because the desired object is
unknown at the outset, the statement writer formalizes only the existential
assertion requested by the source (that an object satisfying the property, or
violating the claim, exists), leaving the explicit construction to the proof.

\medskip
\noindent\textbf{Example builder.} To identify a candidate object, the example
builder searches in three steps: first consulting a catalogue of examples and
counterexamples accumulated from earlier problems, next testing small finite
cases systematically, and finally designing a new construction from scratch. It
passes the candidate and an informal justification to the prover without
writing Lean code. Beyond the \emph{construct or disprove} route, the example
builder also runs once on every part immediately after its statement is
written: on a \emph{prove} part, it screens for an early counterexample before
proof search begins, and on a \emph{decide} part, any counterexample it finds
serves as the first lead toward disproving the claim.
\medskip

Once the example builder supplies a candidate, the prover formalizes that
object in Lean and proves that it satisfies the required property. If no object
is found, the prover attempts instead to prove that none exists, and the
auditor and judge verify that nonexistence proof (\S\ref{sec:checking}) before
the part is recorded as having no solution. Thus the route terminates either
with a Lean-verified object or with a Lean-verified nonexistence proof. This
design prevents a common pitfall in automated problem solving: treating a
failed search as evidence of nonexistence, when nonexistence itself requires a
formal proof.

\paragraph{Decide.}
A part on this route asks whether a claim holds without specifying the answer.
The statement writer first formalizes the claim in Lean, but that statement is
not yet the answer; the answer is whichever of the claim or its negation is
formally proved. To establish this, two provers alternate turns, one attempting
to prove the claim and the other attempting to prove its negation, with each
prover passing a report of where it stalled to the other side. Once either side
produces a proof, the auditor and judge verify it (\S\ref{sec:checking}), and
the supervisor (\S\ref{sec:final-check}) issues the final ruling: the claim
holds, the claim fails, or, if neither side succeeds, the part remains
undecided. This alternating two-prover design directly addresses the second
difficulty from the introduction: a prover working only toward a proof learns
little from failure, which may reflect either a false claim or an incomplete
search. With provers on both sides, each failure guides the opposing search: a
case that blocks a proof is the natural place to look for a counterexample, and
a feature shared by every failed counterexample suggests why the claim may
hold.

\paragraph{Characterize.}
A part on this route asks which objects satisfy a given property. The answer is
a characterizing condition or functional form, and the formal theorem states
that the objects with the property are precisely those of that form. Because no
biconditional statement can be written without a candidate form, finding that
form comes first, in one of two ways: (i) when the source names the form
without defining it, the statement writer formalizes the definition and marks
its record row \emph{ours} (\S\ref{sec:stating}); (ii) when the source provides
no candidate form, the example builder constructs small instances with the
property to uncover shared structure, the literature searcher checks for known
characterizations, and the statement writer formalizes the proposed form. Once
proposed, the form is locked into the statement before proving begins; it may
subsequently change only with approval from the panel (\S\ref{sec:coordination}),
after which the revised statement is rechecked against the source. The proof
then establishes both directions as in \S\ref{sec:proving}: sufficiency (every
object of the form has the property) and necessity (no other object does), with
necessity typically being the more demanding direction. Proving both yields a
complete characterization, while proving only one is recorded as partial.
Locking the form upfront prevents a prover from quietly altering the target
condition mid-proof into one that is easier to establish; if a direction fails,
the system reports an honest partial characterization rather than a silently
modified answer.

\subsubsection{The final check}
\label{sec:final-check}

Once the splitter divides a problem into parts, each part is processed and
verified individually along its assigned route. After the last part finishes,
the checking stage of \S\ref{sec:checking} runs once over the whole problem:
the auditor, the judge, and the maintainer review the statements, proofs, and
assumption records of all parts together, routing any fault back to its author
as in \S\ref{sec:checking}. The
checks inside the construct and decide routes verified one proof each, the
proof on which the next step depended; this final audit covers every part.
However, because the checking stage is designed to validate
individual statements, proofs, and records, parts that are each valid on their
own can still fail to answer the whole problem if a request of the source has
no part answering it.  Catching omitted requests is the
supervisor's job.

\paragraph{Supervisor.}
The supervisor receives the complete problem: the source text, the list of
decomposed parts, and the verified answer produced for each part. It matches
every request in the original problem to a part and flags any request that no
part answers. When a problem asks the solver to select among stated
alternatives, the supervisor determines which alternative follows from the
verified answers to the individual parts. Any unanswered request is routed back
to the splitter so that a missing part can be created; once every request is
accounted for, the problem is complete. On a \emph{decide} part, the supervisor
also issues the final ruling (\S\ref{sec:routes}).

In the example of Figure~\ref{fig:split}, the supervisor confirmed that the
four verified parts covered every request in the problem.

%% file: figures/verify.tex
\definecolor{vrfInk}{RGB}{44,49,57}
\definecolor{vrfMuted}{RGB}{104,111,121}
\definecolor{vrfRule}{RGB}{152,158,167}
\definecolor{vrfTrack}{RGB}{224,228,234}
\definecolor{vrfLean}{RGB}{44,92,156}
\definecolor{vrfAudit}{RGB}{194,112,28}
\definecolor{vrfAuditTrack}{RGB}{241,223,205}
\definecolor{vrfLib}{RGB}{28,122,102}
\definecolor{vrfFalse}{RGB}{166,52,62}
\definecolor{vrfState}{RGB}{78,112,168}
\definecolor{vrfProve}{RGB}{120,96,172}
\colorlet{vrfCheck}{vrfAudit}
\begin{figure}[htp]
  \centering
  \begin{tikzpicture}[
      x=1cm, y=1cm, font=\sffamily, text=vrfInk,
      >={Stealth[length=1.9mm, width=1.5mm]},
      st/.style={circle, minimum size=7.2mm, inner sep=0pt, line width=0.9pt,
                 fill=white, font=\footnotesize},
      stState/.style={st, draw=vrfState!75, text=vrfState!90!black},
      stProve/.style={st, draw=vrfProve!75, text=vrfProve!90!black},
      stLean/.style={st, draw=vrfLean, fill=vrfLean, text=white},
      stChk/.style={st, draw=vrfAudit, text=vrfAudit!85!black},
      stLib/.style={st, draw=vrfLib, text=vrfLib!90!black},
      nb/.style={circle, minimum size=3.4mm, inner sep=0pt, line width=0.7pt,
                 fill=white, font=\sffamily\scriptsize\bfseries},
      nbState/.style={nb, draw=vrfState!75, text=vrfState!90!black},
      nbProve/.style={nb, draw=vrfProve!75, text=vrfProve!90!black},
      nbLean/.style={nb, draw=vrfLean, text=vrfLean},
      nbChk/.style={nb, draw=vrfAudit, text=vrfAudit!85!black},
      nbLib/.style={nb, draw=vrfLib, text=vrfLib!90!black},
      nm/.style={font=\sffamily\small, inner sep=0pt},
      art/.style={font=\sffamily\scriptsize, text=vrfMuted, inner sep=0pt},
      panel/.style={rounded corners=2.5mm, line width=0.5pt},
      tag/.style={rounded corners=1.1mm, inner xsep=1.5mm, inner ysep=0.7mm,
                  font=\sffamily\footnotesize\bfseries},
      track/.style={line width=6.5pt, rounded corners=16mm},
      lane/.style={line width=1.1pt, line cap=round},
      chev/.pic={\draw[line width=1.0pt, line cap=round, line join=round]
                 (-0.055,0.085) -- (0.035,0) -- (-0.055,-0.085);},
      chk/.pic={\draw[fill=white, draw=vrfLean, line width=0.6pt] (0,0) circle (0.115);
                \draw[vrfLean, line width=0.75pt, line cap=round, line join=round]
                  (-0.055,0) -- (-0.015,-0.045) -- (0.06,0.05);},
    ]
    \def\vrfStatePanel{(-4.27,2.0) rectangle (0.5,5.95)}
    \def\vrfProvePanel{(0.4,-1.48) rectangle (8.0,1.45)}
    \def\vrfCheckPanel{(7.9,2.0) rectangle (12.1,5.95)}
    \draw[panel, fill=vrfState!6, draw=vrfState!30] \vrfStatePanel;
    \draw[panel, fill=vrfProve!6, draw=vrfProve!30] \vrfProvePanel;
    \draw[panel, fill=vrfCheck!6, draw=vrfCheck!30] \vrfCheckPanel;
    \node[tag, anchor=north west, fill=vrfState!16, text=vrfState!85!black]
      at (-4.17,5.85) {stating};
    \node[tag, anchor=north west, fill=vrfProve!16, text=vrfProve!85!black]
      at (0.5,1.35) {proving};
    \node[tag, anchor=north east, fill=vrfCheck!16, text=vrfCheck!85!black]
      at (12.0,5.85) {checking};
    \def\vrfTrackPath{(0,6.15) -- (0,0) -- (8.4,0) -- (8.4,6.15)}
    \draw[track, vrfTrack] \vrfTrackPath;
    \begin{scope}
      \clip[rounded corners=2.5mm] \vrfStatePanel;
      \draw[track, vrfState!24] \vrfTrackPath;
    \end{scope}
    \begin{scope}
      \clip[rounded corners=2.5mm] \vrfProvePanel;
      \draw[track, vrfProve!22] \vrfTrackPath;
    \end{scope}
    \begin{scope}
      \clip[rounded corners=2.5mm] \vrfCheckPanel;
      \draw[track, vrfAuditTrack] \vrfTrackPath;
    \end{scope}
    \foreach \y in {5.5, 4.4, 3.2}
      \pic[rotate=-90, vrfState!60] at (0,\y) {chev};
    \foreach \x in {3.1, 5.3}
      \pic[vrfProve!60] at (\x,0) {chev};
    \foreach \y in {3.2, 4.4, 5.5}
      \pic[rotate=90, vrfAudit!65] at (8.4,\y) {chev};
    \node[stState] (s1) at (0,5.0)   {\faIcon{book-open}};
    \node[stState] (s2) at (0,3.8)   {\faIcon{search}};
    \node[stLean]  (s3) at (0,2.6)   {\faIcon{pen-nib}};
    \node[stProve] (s4) at (2.0,0)   {\faIcon{sitemap}};
    \node[stProve] (s5) at (4.2,0)   {\faIcon{binoculars}};
    \node[stLean]  (s6) at (6.4,0)   {\faIcon{hammer}};
    \node[stChk]   (s7) at (8.4,2.6) {\faIcon{microscope}};
    \node[stChk]   (s8) at (8.4,3.8) {\faIcon{balance-scale}};
    \node[stLib]   (s9) at (8.4,5.0) {\faIcon{archive}};
    \node[nbState] at ($(s1)+(180:0.42)$) {1};
    \node[nbState] at ($(s2)+(180:0.42)$) {2};
    \node[nbLean]  at ($(s3)+(180:0.42)$) {3};
    \node[nbProve] at ($(s4)+(270:0.42)$) {4};
    \node[nbProve] at ($(s5)+(270:0.42)$) {5};
    \node[nbLean]  at ($(s6)+(270:0.42)$) {6};
    \node[nbChk]   at ($(s7)+(0:0.42)$)   {7};
    \node[nbChk]   at ($(s8)+(0:0.42)$)   {8};
    \node[nbLib]   at ($(s9)+(0:0.42)$)   {9};
    \draw[lane, vrfAudit, ->, rounded corners=3mm]
      (s8.west) -- (7.65,3.8) -- (7.65,5.65) -- (0.75,5.65) -- (0.75,2.6) -- (s3.east);
    \foreach \y/\s in {5.0/s1, 3.8/s2}
      \draw[lane, vrfAudit, ->] (0.75,\y) -- (\s.east);
    \draw[lane, vrfAudit, ->, rounded corners=3mm]
      (s8.west) -- (7.65,3.8) -- (7.65,1.25) -- (s6.north east);
    \draw[lane, vrfAudit, ->] (7.65,2.6) -- (s7.west);
    \node[art, anchor=base, text=vrfAudit!85!black] at (4.2,5.29)
      {fault: back to the step that owns it};
    \node[art, anchor=base, text=vrfAudit!85!black] at (4.2,4.99)
      {(any earlier step)};
    \draw[lane, vrfFalse, ->, rounded corners=4mm]
      (s6.north) -- (6.4,1.75) -- (0.85,1.75) -- (s3.south east);
    \node[art, anchor=base, text=vrfFalse] at (3.62,1.97)
      {counterexample: the statement is false};
    \draw[lane, vrfMuted, ->, rounded corners=2mm]
      (s6.north west) -- (5.8,0.6) -- (2.6,0.6) -- (s4.north east);
    \node[art, anchor=base] at (4.2,1.11) {no proof: fresh attempt, at most 3};
    \node[art, anchor=base] at (4.2,0.81) {with every earlier report};
    \draw[line width=0.8pt, vrfRule, dash pattern=on 3pt off 2pt, ->]
      (s3.243) to[out=248, in=90] (-0.72,1.0) -- (-0.72,-0.98)
      arc[start angle=180, end angle=270, radius=0.8] -- (8.32,-1.78)
      arc[start angle=270, end angle=360, radius=0.8] -- (9.12,1.0)
      to[out=90, in=300] (s7.300);
    \node[art, anchor=base] at (4.2,-2.12) {definitions skip 4--6 (no proof)};
    \node[nm, anchor=base east]  at (-0.70,5.05) {reader};
    \node[art, anchor=base east] at (-0.70,4.75) {statement in words};
    \node[nm, anchor=base east]  at (-0.70,3.85) {definition finder};
    \node[art, anchor=base east] at (-0.70,3.55) {candidate definitions};
    \node[nm, anchor=base east]  at (-0.70,2.65) {statement writer};
    \node[art, anchor=base east] at (-0.995,2.35) {Lean statement + record};
    \pic at (-0.815,2.40) {chk};
    \node[nm, anchor=base]  at (2.0,-0.95) {planner};
    \node[art, anchor=base] at (2.0,-1.25) {proof plan};
    \node[nm, anchor=base]  at (4.2,-0.95) {lemma finder};
    \node[art, anchor=base] at (4.2,-1.25) {reusable lemmas};
    \node[nm, anchor=base]  at (6.4,-0.95) {prover};
    \node[art, anchor=base] (a6) at (6.25,-1.25) {Lean proof};
    \pic at ($(a6.base east)+(0.18,0.05)$) {chk};
    \node[nm, anchor=base west]  at (9.10,2.65) {auditor};
    \node[art, anchor=base west] (a7) at (9.10,2.35) {evidence, no verdict};
    \pic at ($(a7.base east)+(0.18,0.05)$) {chk};
    \node[nm, anchor=base west]  at (9.10,3.85) {judge};
    \node[art, anchor=base west] at (9.10,3.55) {verdict};
    \node[art, anchor=base west, text=vrfAudit!85!black, align=left] at (10.08,3.55)
      {pass, or pass\\with corrections\\to the records};
    \node[nm, anchor=base west]  at (9.10,5.05) {maintainer};
    \node[art, anchor=base west] at (9.10,4.75) {library entry};
    \node[nm, font=\sffamily\small\bfseries, anchor=base] at (0,6.4) {from the source};
    \node[nm, font=\sffamily\small\bfseries, anchor=base, text=vrfLib] at (8.4,6.4)
      {library};
    \node[nm, anchor=base west]  at (9.72,-0.95) {agent};
    \draw[vrfRule, line width=0.8pt, fill=white] (9.52,-1.19) circle (0.09);
    \node[art, anchor=base west] at (9.72,-1.25) {only reads};
    \fill[vrfLean] (9.52,-1.48) circle (0.1);
    \node[art, anchor=base west] at (9.72,-1.54) {edits Lean};
  \end{tikzpicture}
  \caption{\textbf{The nine-agent verification pipeline of $\mathtt{FormalEcon}$.}
    Agents operate sequentially across three stages: stating (steps~1--3,
    blue), proving (steps~4--6, purple), and checking (steps~7--9,
    orange/green), with each agent's output shown below its name. Only the
    statement writer and prover (filled blue circles) edit Lean code; all other
    agents (hollow circles) only read and report. Blue checkmarks mark outputs
    checked directly by Lean. Three return loops handle failures: failed proof
    attempts retry proving up to three times with fresh agents (gray arrow); a
    Lean-verified counterexample returns to stating to re-examine the source or
    add a companion statement (red arrow); and the judge returns any audit
    fault directly to the agent that owns it (orange arrows). Definitions have
    no claim to prove and bypass steps~4--6 (dashed line). The problem-solving
    pipeline reuses these three stages and adds specialized routing
    (Figure~\ref{fig:problem}).}
  \label{fig:verify}
\end{figure}

%% file: figures/tab-agents.tex
\begin{table}[htp]
  \centering
  \caption{\textbf{The nine agents of $\mathtt{FormalEcon}$'s verification
    pipeline, grouped by stage.} Each agent starts from a fresh model run with
    fixed role instructions; only the statement writer and prover edit Lean
    code, while the checking stage independently audits and rules on their
    work. The problem-solving pipeline reuses all nine agents and adds four
    specialized roles (splitter, example builder, literature searcher, and
    supervisor; \S\ref{sec:problem-pipeline}).}
  \label{tab:agents}
  \small
  \renewcommand{\arraystretch}{1.25}
  \setlength{\tabcolsep}{7pt}
  \begin{tabularx}{\textwidth}{@{}l l X@{}}
    \toprule
    \rowcolor{black!6}
    \textbf{Stage} & \textbf{Agent} & \textbf{What it does} \\
    \midrule
    \textcolor{algState}{\textsc{Stating}} & reader & writes the source's definition or result as a precise statement in words and marks every point the source leaves open \\
     & definition finder & lists the definitions in the library and in Mathlib that the statement can use, with the assumptions each one builds in \\
     & statement writer & writes the Lean statement, with the proof left open, and the assumption record \\
    \addlinespace[2pt]\arrayrulecolor{black!25}\midrule\arrayrulecolor{black}\addlinespace[2pt]
    \textcolor{algProve}{\textsc{Proving}} & planner & breaks the proof into steps and says which lemma each step needs \\
     & lemma finder & finds those lemmas among the theorems already proved in Mathlib and in the library \\
     & prover & writes the Lean proof, or returns a counterexample \\
    \addlinespace[2pt]\arrayrulecolor{black!25}\midrule\arrayrulecolor{black}\addlinespace[2pt]
    \textcolor{algCheck}{\textsc{Checking}} & auditor & checks the statement, the proof, and the record against the source, and reports its findings with evidence \\
     & judge & rules on each finding and gives the verdict \\
     & maintainer & files the accepted work into the library by concept \\
    \bottomrule
  \end{tabularx}
\end{table}

%% file: figures/alg-procedure.tex
\begin{algorithm}[htp]
  \caption{\textbf{End-to-end workflow of $\mathtt{FormalEcon}$, from source
    text to accepted library entry.} Each line's right-hand comment names the
    agents responsible for that step. Definitions skip proving (line~4),
    proving follows the typed routes of Algorithm~\ref{alg:routes} (line~6)
    with at most three fresh attempts, counterexamples return to stating for
    re-examination or companion-statement creation, and repeated faults
    escalate to a panel discussion or human oversight.}
  \label{alg:procedure}
  \small\linespread{1.08}\selectfont
  \begin{algorithmic}[1]
    \Require a definition, a result, or a problem from a source, with its
      page; and the library built so far
    \Ensure its Lean code, its record, and its outcome
    \If{it is a problem} split it into parts, each with its kind
      \Comment{reader, splitter}
    \EndIf
    \ForAll{parts}
      \State \StageState{} the part in words, then in Lean with its record
        \Comment{reader, definition finder, statement writer}
      \If{it is a definition} \textbf{continue}
      \EndIf
      \For{up to three attempts}
        \State \StageProve{} it by the route for its kind
          (Algorithm~\ref{alg:routes}) \Comment{planner, lemma finder, prover}
        \If{proved} \textbf{break}
        \ElsIf{a counterexample is found} \textbf{go to} \StageState{}
          (\S\ref{sec:proving})
        \Else{} fresh agents try again, given the earlier reports
        \EndIf
      \EndFor
      \If{not proved} record it as unproved; refer it to the person in
        charge or a panel discussion
      \EndIf
    \EndFor
    \Repeat
      \State \StageCheck{} all of it \Comment{auditor, judge}
      \If{a fault is found} return it to the agent that wrote the file;
        redo only what the fix affects
      \EndIf
      \If{the same fault twice} refer it to the person in charge or a
        panel discussion; \textbf{stop}
      \EndIf
    \Until{the check passes}
    \If{it is a problem} check the answer against the whole problem
      \Comment{supervisor}
    \EndIf
    \State accept it into the library \Comment{maintainer}
  \end{algorithmic}
\end{algorithm}

%% file: figures/tab-statuses.tex
\begin{table}[htp]
  \centering
  \caption{\textbf{The four statuses used in $\mathtt{FormalEcon}$'s
    assumption records.} Every assumption of a formal Lean statement, including
    typeclass instances, is assigned one of these four statuses and audited
    against the source text.}
  \label{tab:statuses}
  \small
  \renewcommand{\arraystretch}{1.25}
  \setlength{\tabcolsep}{7pt}
  \begin{tabularx}{\textwidth}{@{}l >{\hsize=0.85\hsize}X >{\hsize=1.15\hsize}X@{}}
    \toprule
    \rowcolor{black!6}
    \textbf{Status} & \textbf{Meaning} & \textbf{Example} \\
    \midrule
    \textbf{as printed} & The source prints it &
      ``$X$ includes at least three elements'' (Problem Set 9, Problem 4),
      the hypothesis \texttt{hX3} \\
    \addlinespace[2pt]\arrayrulecolor{black!25}\midrule\arrayrulecolor{black}\addlinespace[2pt]
    \textbf{Lean-only} & Needed only to write the statement in Lean; it changes
      nothing in the mathematics &
      The source has $n$ inputs and one output; Lean writes the number of
      goods as $n+1$ \\
    \addlinespace[2pt]\arrayrulecolor{black!25}\midrule\arrayrulecolor{black}\addlinespace[2pt]
    \textbf{shown needed} & Not printed in the source, but without it the
      statement does not hold, as Lean evidence shows &
      Lecture~4: The companion statement of the claim in
      \S\ref{sec:case-two-definitions} adds that the bundle has a
      positive quantity of every good \\
    \addlinespace[2pt]\arrayrulecolor{black!25}\midrule\arrayrulecolor{black}\addlinespace[2pt]
    \textbf{ours} & An object the source asks for but does not define, so we
      define it &
      ``Dictatorship'' in Problem Set 9, Problem 4 \\
    \bottomrule
  \end{tabularx}
\end{table}

%% file: figures/ledger-row.tex
\definecolor{recRead}{RGB}{92,108,128}
\begin{figure}[htp]
  \centering
  \begin{minipage}{\linewidth}
  \small
  \textbf{Source} (\citet{richter2019convex}, p.~1172). ``Observation. The
  following two statements about a continuous preference relation $\succsim$
  are equivalent: (i)~The relation $\succsim$ is convex by the standard
  definition. (ii)~The relation $\succsim$ is $\Psi$-convex.''

  \smallskip
  \textbf{Lean statement}
\begin{lstlisting}[style=record]
theorem isStandardConvex_iff_isLambdaConvex {X : Set (EuclideanSpace ℝ (Fin N))}
    (hX : Convex ℝ X) (hXc : IsClosed X) (w : WeakPreference ↥X) (hw : w.Continuous) :
    IsStandardConvex hX w ↔ IsLambdaConvex w (algebraicLinearOrderings X)
\end{lstlisting}

  \smallskip
  \textbf{Assumption record} (three of its nine rows)

  \smallskip
  \renewcommand{\arraystretch}{1.25}
  \setlength{\tabcolsep}{7pt}
  \begin{tabularx}{\linewidth}{@{}>{\raggedright\arraybackslash}X l l >{\raggedright\arraybackslash}p{1.75in}@{}}
    \toprule
    \rowcolor{black!6}
    \textbf{Source} & \textbf{Lean} & \textbf{Status} & \textbf{Reason} \\
    \midrule
    ``continuous preference relation'' & \texttt{hw} & as printed & \\
    \addlinespace[2pt]\arrayrulecolor{black!25}\midrule\arrayrulecolor{black}\addlinespace[2pt]
    \rowcolor{recRead!8}
    ``convex by the standard definition'' & \texttt{IsStandardConvex} &
    as printed & ``preferred'' is read as weak preference, see below \\
    \rowcolor{recRead!8}
    \multicolumn{4}{@{\hspace{1.5em}}p{\dimexpr\linewidth-1.5em\relax}@{}}{%
      \textbf{Why the reading is recorded.} The paper defines convexity in
      words, on p.~1169: ``if $a$ is preferred to $b$, then any convex
      combination of $a$ and $b$ is also preferred to $b$''. On $\mathbb{R}$,
      the preference represented by $\max(x,0)$ is continuous and $\Psi$-convex.
      With ``preferred'' read as strict preference, it is not convex: the
      midpoint of $a = 1$ and $b = -2$ is not strictly preferred to $b$. The
      Observation would then not hold.} \\
    \addlinespace[2pt]\arrayrulecolor{black!25}\midrule\arrayrulecolor{black}\addlinespace[2pt]
    ``\ldots{} are equivalent: (i) \ldots{} (ii) \ldots'' &
    \texttt{\ldots{} ↔ \ldots{}} & as printed & \\
    \bottomrule
  \end{tabularx}
  \end{minipage}
  \caption{\textbf{An assumption record for the Observation in
    \citet[p.~1172]{richter2019convex}.}
    Top to bottom: the printed theorem statement, its formal Lean signature,
    and three of the nine rows in its assumption record linking each formal
    hypothesis and conclusion to its source phrase and status
    (Table~\ref{tab:statuses}). Every row here is marked \emph{as printed}. The
    shaded row documents why ``preferred'' in the paper's prose definition of
    convexity is read as weak rather than strict preference, accompanied by a
    Lean-checked counterexample ($\max(x,0)$ on $\mathbb{R}$) showing that the
    Observation fails under the strict reading.}
  \label{fig:ledger-row}
\end{figure}

%% file: figures/journey.tex
\definecolor{trcInk}{RGB}{44,49,57}
\definecolor{trcMuted}{RGB}{104,111,121}
\definecolor{trcRule}{RGB}{152,158,167}
\definecolor{trcTrack}{RGB}{224,228,234}
\definecolor{trcLean}{RGB}{44,92,156}
\definecolor{trcAudit}{RGB}{194,112,28}
\definecolor{trcAuditTrack}{RGB}{241,223,205}
\definecolor{trcLib}{RGB}{28,122,102}
\definecolor{trcState}{RGB}{78,112,168}
\definecolor{trcProve}{RGB}{120,96,172}
\definecolor{trcMark}{RGB}{254,236,170}
\colorlet{trcCheck}{trcAudit}
\begin{figure}[htp]
  \centering
  \newcommand*\trcHi[1]{{\setlength\fboxsep{0.6pt}\hspace{-0.6pt}%
    \colorbox{trcMark}{\vphantom{Ay}#1}\hspace{-0.6pt}}}%
  \newcommand*\trcCut{{\color{trcMuted}$\ldots$}}%
  \newcommand*\trcKw[1]{{\bfseries\color{trcLean}#1}}%
  \newcommand*\trcTT[1]{\mbox{\fontseries{m}\ttfamily #1}}%
  \newcommand*\trcSb[1]{#1}
  \newcommand*\trcCoe{\ensuremath{\mathrel{\ooalign{$\uparrow$\cr
    \hidewidth\rule[-0.2em]{0.42em}{0.05em}\hidewidth\cr}}}}%
  \newcommand\trcItem[1]{\hangindent=0.9em\hangafter=1\relax
    \makebox[0.9em][l]{\color{trcMuted}\textbullet}#1\par}%
  \newcommand*\trcBar{\enspace{\color{trcRule}\vrule width 0.4pt}\enspace}%
  \newcommand*\trcSp[1]{\hspace*{#1\fontcharwd\font`\ }}%
  \newcommand*\trcLbl[1]{{\color{trcMuted}#1}\enspace}%
  \pgfdeclarelayer{trcpanels}\pgfdeclarelayer{trcsheets}%
  \begin{tikzpicture}[
      x=1cm, y=1cm, font=\sffamily, text=trcInk,
      st/.style={circle, minimum size=7.2mm, inner sep=0pt, line width=0.9pt,
                 fill=white, font=\footnotesize},
      stState/.style={st, draw=trcState!75, text=trcState!90!black},
      stProve/.style={st, draw=trcProve!75, text=trcProve!90!black},
      stLean/.style={st, draw=trcLean, fill=trcLean, text=white},
      stChk/.style={st, draw=trcAudit, text=trcAudit!85!black},
      stLib/.style={st, draw=trcLib, text=trcLib!90!black},
      nb/.style={circle, minimum size=3.2mm, inner sep=0pt, line width=0.7pt,
                 fill=white, font=\sffamily\scriptsize\bfseries},
      nbState/.style={nb, draw=trcState!75, text=trcState!90!black},
      nbProve/.style={nb, draw=trcProve!75, text=trcProve!90!black},
      nbLean/.style={nb, draw=trcLean, text=trcLean},
      nbChk/.style={nb, draw=trcAudit, text=trcAudit!85!black},
      nbLib/.style={nb, draw=trcLib, text=trcLib!90!black},
      nm/.style={font=\sffamily\small, inner sep=0pt, anchor=base west},
      art/.style={font=\sffamily\scriptsize, text=trcMuted, inner sep=0pt,
                  anchor=north west, text width=2.6cm, align=flush left},
      ent/.style={inner xsep=1.5mm, inner ysep=1.4mm, text width=#1, align=flush left,
                  anchor=north west, font=\sffamily\fontsize{8}{10.2}\selectfont,
                  execute at begin node={\hyphenpenalty=10000\relax\exhyphenpenalty=10000\relax
                    \spaceskip=.3333em\relax\xspaceskip=.5em\relax\parindent=0pt\relax
                    \rule{0pt}{6.8pt}}},%
      ent/.default=12.38cm,
      sheet/.style={draw=#1, fill=white, line width=0.5pt, rounded corners=1.2mm},
      hair/.style={draw=#1, line width=0.4pt},
      panel/.style={rounded corners=2.5mm, line width=0.5pt},
      tag/.style={rounded corners=1mm, inner xsep=1.2mm, inner ysep=0.45mm,
                  font=\sffamily\scriptsize\bfseries, anchor=west,
                  text height=1.6ex, text depth=0.25ex},
      track/.style={line width=6.5pt},
      chev/.pic={\draw[line width=1.0pt, line cap=round, line join=round]
                 (-0.055,0.085) -- (0.035,0) -- (-0.055,-0.085);},
    ]
    \pgfsetlayers{trcpanels,trcsheets,main}
    \def\trcTx{0.52}  %
    \def\trcNx{1.02}  %
    \def\trcCx{3.70}  %
    \def\trcHl{0.28}   %
    \def\trcHr{16.22}  %
    \def\trcHa{1.36}   %
    \def\trcHb{0.92}   %
    \def\trcHc{0.567}  %
    \node[anchor=base west, inner sep=0pt, font=\sffamily\small\bfseries]
      (ht) at (\trcHl,\trcHa) {One item, from the printed page into the library};
    \node[anchor=base west, inner sep=0pt, text width=9.0cm, align=flush left,
          font=\sffamily\fontsize{8}{10}\selectfont, text=trcMuted]
      (hs) at (\trcHl,\trcHb) {The nine agents of Figure~\ref{fig:verify}, in order. Each row
      gives, in brief, what one of them handed on for this item.};
    \node[anchor=base east, inner sep=0pt, font=\sffamily\scriptsize, text=trcMuted]
      (kt) at (\trcHr,\trcHa) {the three stages};
    \node[tag, anchor=base east, fill=trcCheck!16, text=trcCheck!85!black]
      (kk) at ($(kt.base west)+(-0.14,0)$) {checking};
    \node[tag, anchor=base east, fill=trcProve!16, text=trcProve!85!black]
      (kp) at ($(kk.base west)+(-0.10,0)$) {proving};
    \node[tag, anchor=base east, fill=trcState!16, text=trcState!85!black]
      (kc) at ($(kp.base west)+(-0.10,0)$) {stating};
    \node[anchor=base west, inner sep=0pt, font=\sffamily\scriptsize, text=trcMuted]
      (kh) at ($(kc.west |- 0,\trcHb)+(0.6pt,0)$) {\trcHi{words} carried into a later row};
    \node[circle, fill=trcLean, minimum size=2.2mm, inner sep=0pt, anchor=west]
      (kl) at ($(kc.west |- 0,\trcHc)+(0,0.066)$) {};
    \node[anchor=base west, inner sep=0pt, font=\sffamily\scriptsize, text=trcMuted]
      at ($(kl.east |- 0,\trcHc)+(0.12,0)$) {edits Lean};
    \node[ent=15.08cm] (e0) at (\trcNx-0.02,0) {%
      {\footnotesize\bfseries from the source}\enspace
      {\color{trcMuted}\citet{richter2019convex}, printed p.~1172}\quad
      ``Let $X$ be a convex and \trcHi{closed} subset of $\mathbb{R}^N$. Each nonzero vector $v$
      defines an algebraic linear ordering by $x \geq_v y$ if $v \cdot x \geq v \cdot y$. Denote
      the set of all algebraic linear orderings by $\Psi$.''\enspace
      ``Observation. The following two statements about a continuous preference relation
      $\succsim$ are equivalent: (i)~The relation $\succsim$ is convex by the standard
      definition. (ii)~The relation $\succsim$ is $\Psi$-convex.''};
    \node[ent] (e1) at ($(e0.south -| \trcCx,0)+(0,-0.46)$) {%
      $\forall\, a, b \in X$: $[\,\forall\, v \in \mathbb{R}^N$ with $v \neq 0$,
      $\exists\, y \in X$, $v{\cdot}b \geq v{\cdot}y \wedge y \succsim a\,] \to b \succsim a$.\\
      Open points include: the paper prints no formula for ``convex by the standard
      definition''; its word \textit{\trcHi{preferred}} may mean $\succsim$ or $\succ$.};
    \node[ent] (e2) at ($(e1.south west)+(0,-0.14)$) {%
      \trcItem{\trcSb{$\Psi$-convexity:} already in the library from this paper, as
      \trcTT{\trcHi{IsLambdaConvex}} at $\Lambda := \Psi$; no new definition needed.}
      \trcItem{\trcSb{The orderings $\geq_v$ and the set $\Psi$:} in the library from the
      textbook, but on the nonnegative orthant only; each needs a definition of its own.}};
    \node[ent] (e3) at ($(e2.south west)+(0,-0.14)$) {%
      {\ttfamily\trcKw{theorem} isStandardConvex\_iff\_isLambdaConvex \trcCut{} (hX : Convex $\mathbb{R}$ X)
      (\trcHi{hXc : IsClosed X})\\
      \trcSp2(w : WeakPreference \trcCoe X) (hw : w.Continuous) :\\
      \trcSp2IsStandardConvex hX w $\leftrightarrow$ \trcHi{IsLambdaConvex} w
      (algebraicLinearOrderings X) := \trcKw{by} \trcKw{sorry}}\par\smallskip
      \begin{tabular}{@{}p{8.45cm}@{\hspace{2.5mm}}l@{}}
        \leavevmode\trcLbl{source}the word \textit{\trcHi{closed}} of the sentence \trcCut{}
        (printed p.~1172) &
        \trcLbl{Lean}\trcTT{(hXc : IsClosed X)}\\
        \leavevmode\trcLbl{reason}the paper prints it; $X$ is closed in $\mathbb{R}^N$ &
        \trcLbl{status}\trcSb{as printed}
      \end{tabular}};
    \node[ent] (e4) at ($(e3.south west)+(0,-0.70)$) {%
      \trcItem{\trcSb{Core lemma:} a vector that separates a point from a closed convex set
      (\trcTT{aux\_exists\_separating\_vector}).}
      \trcItem{\trcSb{Main theorem:} the two directions of the equivalence.}};
    \node[ent] (e5) at ($(e4.south west)+(0,-0.14)$) {%
      The separating vector can be built from a Mathlib theorem: a closed convex set has a
      point nearest to any given point, \trcTT{\trcHi{exists\_norm\_eq\_iInf\_of\_complete\_convex}}
      (\trcTT{Mathlib/\trcCut/Projection/Minimal.lean}).};
    \node[ent] (e6) at ($(e5.south west)+(0,-0.14)$) {%
      {\ttfamily
      {\color{trcRule}\makebox[2.2em][l]{74}}\trcKw{obtain} $\langle$p, hpK, hp$\rangle$ :=
      \trcHi{exists\_norm\_eq\_iInf\_of\_complete\_convex} \trcCut\\
      {\color{trcRule}\makebox[2.2em][l]{156}}\trcKw{exact} $\langle$isLambdaConvex\_of\_isStandardConvex
      hX hXc w hw,\\
      \hspace*{2.2em}\trcSp7isStandardConvex\_of\_isLambdaConvex hX w$\rangle$}\\
      {\color{trcMuted}report:} proved; the item has no \trcTT{sorry}.};
    \node[ent] (e7) at ($(e6.south west)+(0,-0.70)$) {%
      \trcSb{Finding:} the paper's word \textit{\trcHi{preferred}} can be read as $\succsim$ or
      $\succ$. Built a preference \trcTT{wMax} (utility \trcTT{max(x\textsubscript{0}, 0)}) on
      which the two readings give different answers, and showed that under the strict reading
      the Observation fails.\\
      \trcSb{\trcTT{\#print axioms}:} every theorem rests only on \trcTT{propext},
      \trcTT{Classical.choice}, \trcTT{Quot.sound}.};
    \node[ent] (e8) at ($(e7.south west)+(0,-0.14)$) {%
      \trcSb{\color{trcLib!90!black}Pass.} On \textit{\trcHi{preferred}}: both examples
      rebuilt; the paper's own proof writes \textit{``both a and b are preferred to a''}, which
      only $\succsim$ can mean, so the reading stands.};
    \node[ent] (e9) at ($(e8.south west)+(0,-0.14)$) {%
      \trcSb{Rebuilt from the root:} \trcTT{Build completed successfully (2812 jobs).}
      Accepted into the library.};
    \node[ent=15.08cm] (e10) at ($(e9.south -| \trcNx,0)+(-0.02,-0.40)$) {%
      {\footnotesize\bfseries\color{trcLib!90!black}library}\quad
      \trcTT{Papers.RichterRubinstein2019.isStandardConvex\_iff\_isLambdaConvex}\qquad
      {\color{trcLib!90!black}\trcSb{in the library}}};
    \foreach \i/\sty/\nsty/\ico/\name/\kind in {
        1/stState/nbState/book-open/reader/statement in words,
        2/stState/nbState/search/definition finder/candidate definitions,
        3/stLean/nbLean/pen-nib/statement writer/{Lean statement\\+ record},
        4/stProve/nbProve/sitemap/planner/proof plan,
        5/stProve/nbProve/binoculars/lemma finder/reusable lemmas,
        6/stLean/nbLean/hammer/prover/Lean proof,
        7/stChk/nbChk/microscope/auditor/{evidence, no verdict},
        8/stChk/nbChk/balance-scale/judge/verdict,
        9/stLib/nbLib/archive/maintainer/library entry} {
      \node[nm] (n\i) at (e\i.base -| \trcNx,0) {\name};
      \node[art] (k\i) at ($(n\i.base west)+(0,-0.11)$) {\kind};
      \node[\sty] (s\i) at ($(n\i.base -| \trcTx,0)+(0,-0.06)$) {\faIcon{\ico}};
      \node[\nsty] at ($(s\i)+(-50:0.42)$) {\i};
    }
    \node[circle, draw=trcInk, line width=1.6pt, fill=white, minimum size=4.2mm, inner sep=0pt]
      (s0) at ($(e0.north -| \trcTx,0)+(0,-0.29)$) {};
    \node[circle, fill=trcLib, minimum size=4.2mm, inner sep=0pt, text=white,
          font=\scriptsize] (s10) at ($(e10.north -| \trcTx,0)+(0,-0.29)$)
      {\faIcon{check}};
    \begin{pgfonlayer}{trcsheets}
      \draw[sheet=trcRule!55] (e0.north west) rectangle (e0.south east);
      \draw[sheet=trcState!35] (e1.north west) rectangle (e3.south east);
      \draw[sheet=trcProve!35] (e4.north west) rectangle (e6.south east);
      \draw[sheet=trcCheck!35] (e7.north west) rectangle (e9.south east);
      \draw[sheet=trcLib!45, fill=trcLib!6] (e10.north west) rectangle (e10.south east);
      \foreach \a/\c in {1/trcState, 2/trcState, 4/trcProve, 5/trcProve, 7/trcCheck, 8/trcCheck}
        \draw[hair=\c!22] ($(e\a.south west)+(0.16,-0.025)$) -- ($(e\a.south east)+(-0.16,-0.025)$);
    \end{pgfonlayer}
    \begin{pgfonlayer}{trcpanels}
      \def\trcPanelA{($(e1.north -| 0.02,0)+(0,0.11)$) rectangle ($(e3.south -| 16.48,0)+(0,-0.11)$)}
      \def\trcPanelB{($(e4.north -| 0.02,0)+(0,0.11)$) rectangle ($(e6.south -| 16.48,0)+(0,-0.11)$)}
      \def\trcPanelC{($(e7.north -| 0.02,0)+(0,0.11)$) rectangle ($(e9.south -| 16.48,0)+(0,-0.11)$)}
      \draw[panel, fill=trcRule!7, draw=trcRule!30] (0.02,0.32) rectangle (16.48,1.85);
      \draw[panel, fill=trcState!6, draw=trcState!30] \trcPanelA;
      \draw[panel, fill=trcProve!6, draw=trcProve!30] \trcPanelB;
      \draw[panel, fill=trcCheck!6, draw=trcCheck!30] \trcPanelC;
      \draw[track, trcTrack] (s0) -- (s10);
      \begin{scope}
        \clip[rounded corners=2.5mm] \trcPanelA; \draw[track, trcState!24] (s0) -- (s10);
      \end{scope}
      \begin{scope}
        \clip[rounded corners=2.5mm] \trcPanelB; \draw[track, trcProve!22] (s0) -- (s10);
      \end{scope}
      \begin{scope}
        \clip[rounded corners=2.5mm] \trcPanelC; \draw[track, trcAuditTrack] (s0) -- (s10);
      \end{scope}
    \end{pgfonlayer}
    \foreach \a/\b/\c in {0/1/trcRule, 3/4/trcRule, 6/7/trcRule, 9/10/trcRule}
      \pic[rotate=-90, \c!65] at ($(s\a.south)!0.5!(s\b.north)$) {chev};
    \foreach \a/\c/\t in {1/trcState/stating, 4/trcProve/proving, 7/trcCheck/checking}
      \node[tag, fill=\c!16, text=\c!85!black] at ($(e\a.north -| \trcNx,0)+(-0.06,0.19)$) {\t};
  \end{tikzpicture}
  \caption{\textbf{End-to-end verification run for the Observation of
    \citet[Example~2, p.~1172]{richter2019convex}.}
    Each row summarizes what one of the nine agents hands on across the stating
    (blue), proving (purple), and checking (orange/green) stages, with Lean
    excerpts quoted from the compiled files. The reader flags ten open points,
    the prover completes the proof via Mathlib's nearest-point theorem with no
    \texttt{sorry}, the auditor tests weak versus strict preference in Lean,
    and the judge settles the reading from the paper before acceptance.}
  \label{fig:journey}
\end{figure}

%% file: figures/problem.tex
\definecolor{pmpInk}{RGB}{44,49,57}
\definecolor{pmpMuted}{RGB}{104,111,121}
\definecolor{pmpAudit}{RGB}{194,112,28}
\definecolor{pmpProve}{RGB}{44,92,156}
\definecolor{pmpBuild}{RGB}{28,122,102}
\definecolor{pmpDecide}{RGB}{188,58,58}
\definecolor{pmpChar}{RGB}{112,78,160}
\definecolor{pmpNone}{RGB}{128,134,143}
\definecolor{pmpStageA}{RGB}{92,108,128}
\definecolor{pmpStageB}{RGB}{140,130,112}
\colorlet{pmpStageC}{pmpAudit}
\colorlet{pmpFillA}{pmpStageA!7}\colorlet{pmpFillB}{pmpStageB!6}\colorlet{pmpFillC}{pmpStageC!7}
\colorlet{pmpCase}{pmpFillB}
\begin{figure}[htp]
  \centering
  \def\pmpdots{.\kern.08em.\kern.08em.}%
  \def\pmpic#1#2#3#4{{\fontsize{#1}{#1}\selectfont
    \kern#2\raisebox{#3}[\height][\depth]{\faIcon{#4}}\kern-#2}}%
  \def\pmpI#1{\pgfkeysgetvalue{/pmpico/#1}\pmptmp\expandafter\pmpic\pmptmp{#1}}%
  \pgfkeys{/pmpico/.cd,
    book-open/.initial={6.1pt}{0mm}{0mm},       archive/.initial={6.2pt}{0mm}{0mm},
    search/.initial={6.8pt}{0.03mm}{0mm},      pen-nib/.initial={6.6pt}{0mm}{0mm},
    flask/.initial={6.6pt}{0mm}{0.12mm},       sitemap/.initial={6.6pt}{0mm}{0.13mm},
    binoculars/.initial={6.8pt}{0mm}{0.05mm},  university/.initial={6.6pt}{0mm}{0.03mm},
    hammer/.initial={7.0pt}{0.01mm}{-0.04mm},  microscope/.initial={6.8pt}{-0.035mm}{0.09mm},
    balance-scale/.initial={6.6pt}{0mm}{0.05mm}, user-check/.initial={6.5pt}{0.14mm}{0.09mm},
    cut/.initial={6.6pt}{0.05mm}{0mm},         lock/.initial={6.6pt}{0mm}{0.11mm},  file-signature/.initial={6.6pt}{0.05mm}{0.06mm},
    check/.initial={5.2pt}{0mm}{0mm},          cube/.initial={5.2pt}{0.035mm}{0mm},
    question/.initial={5.2pt}{-0.045mm}{-0.09mm}, filter/.initial={5.2pt}{0mm}{-0.15mm},
    comment/.initial={5.2pt}{0.015mm}{0mm},    redo/.initial={6.0pt}{0mm}{0mm}}%
  \pgfdeclarelayer{pmppanels}\pgfdeclarelayer{pmplines}
  \pgfsetlayers{pmppanels,pmplines,main}
  \begin{tikzpicture}[
      x=1cm, y=1cm, font=\sffamily, text=pmpInk,
      >={Stealth[length=1.6mm, width=1.3mm]},
      ln/.style={line width=2.4pt, line cap=round, line join=round},
      nf/.style={line width=2.4pt, draw=pmpNone!80, dash pattern=on 3.5pt off 2.4pt},
      stn/.style={circle, draw=#1, fill=white, line width=1.0pt, minimum size=5mm,
                  inner sep=0pt, text=#1!82!black,
                  font=\fontsize{6.6}{6.6}\selectfont},
      ostn/.style={stn=#1, dash pattern=on 1.55pt off 1.2pt,
                   preaction={draw=pmpCase, solid, line width=1.4pt}},
      pill/.style={draw=#1, fill=white, line width=1.0pt, rounded corners=2.5mm},
      ico/.style={inner sep=0pt, text=#1!82!black, font=\fontsize{6.6}{6.6}\selectfont},
      lab/.style={font=\sffamily\scriptsize, inner sep=0pt, text=#1!78!black,
                  text height=5.6pt, text depth=1.6pt},
      note/.style={font=\sffamily\scriptsize, inner sep=0pt, text=#1,
                   text height=5.6pt, text depth=1.6pt},
      ttl/.style={font=\sffamily\fontsize{8.5}{10.2}\selectfont\bfseries, inner sep=0pt,
                  anchor=base west, text=#1!82!black},
      phr/.style={font=\sffamily\fontsize{8.5}{10.2}\selectfont\itshape, inner sep=0pt,
                  anchor=base west, text=#1!55!pmpMuted},
      bul/.style={circle, fill=#1, minimum size=3.4mm, inner sep=0pt, text=white,
                  font=\fontsize{5.2}{5.2}\selectfont},
      chip/.style={draw=#1!58, fill=#1!9, text=#1!78!black, line width=0.6pt,
                   rounded corners=1mm, inner xsep=1.25mm, inner ysep=0pt,
                   minimum height=3.7mm, font=\sffamily\scriptsize,
                   text height=5.6pt, text depth=1.6pt},
      panel/.style={rounded corners=2.5mm, line width=0.5pt, draw=#1!22},
      tag/.style={rounded corners=1.1mm, fill=#1!20, text=#1!45!black,
                  font=\sffamily\footnotesize\bfseries, inner ysep=0.75mm,
                  inner xsep=1.0mm, text height=6.3pt, text depth=1.8pt},
      tnum/.style={circle, draw=#1!75, fill=white, line width=0.7pt, minimum size=3.3mm,
                   inner sep=0pt, text=#1!80!black, font=\sffamily\scriptsize\bfseries},
      tsub/.style={font=\sffamily\scriptsize, inner sep=0pt, anchor=base west,
                   text=#1!45!pmpMuted},
      flow/.style={draw=pmpInk, line width=0.6pt, line cap=round, line join=round},
      lead/.style={draw=#1!58, line width=0.6pt},
      chev/.pic={\draw[line width=0.6pt, line cap=round, line join=round]
                 (-0.04,0.065) -- (0.025,0) -- (-0.04,-0.065);},
    ]
    \useasboundingbox (0,0) rectangle (16.5,12.0);
    \def\pmps{0.16}\def\pmpxC{3.20}\def\pmpxN{2.93}\def\pmpxA{3.44}\def\pmpxL{2.68}
    \pgfmathsetmacro\pmpxD{\pmpxC+\pmps}\pgfmathsetmacro\pmpxB{\pmpxC+2*\pmps}
    \pgfmathsetmacro\pmpxP{\pmpxC+3*\pmps}
    \def\pmpxR{5.10}\def\pmpxE{13.00}\def\pmpxK{13.17}\def\pmpxZ{13.92}
    \def\pmpyP{9.63}\def\pmpyB{8.12}\def\pmpyD{6.11}\def\pmpyC{3.33}\def\pmpyN{1.43}
    \def\pmpdD{0.5}\def\pmpdC{0.42}
    \def\pmpyF{0.68}\def\pmpyL{1.0}\def\pmpxM{0.30}
    \begin{pgfonlayer}{pmppanels}
    \draw[panel=pmpStageA, fill=pmpFillA] (0,9.21) rectangle (4.23,11.95);
    \draw[panel=pmpStageB, fill=pmpFillB] (0,\pmpyF) -- (13.37,\pmpyF) -- (13.37,11.95)
      -- (4.33,11.95) -- (4.33,9.11) -- (0,9.11) -- cycle;
    \draw[panel=pmpStageC, fill=pmpFillC] (13.47,\pmpyF) rectangle (16.45,11.95);
    \fill[pmpFillA] ({\pmpxN-0.1},9.30) rectangle ({\pmpxP+0.1},9.21);
    \fill[white] ({\pmpxN-0.1},9.21) rectangle ({\pmpxP+0.1},9.11);
    \fill[pmpFillB] ({\pmpxN-0.1},9.11) rectangle ({\pmpxP+0.1},9.02);
    \end{pgfonlayer}
    \foreach \n/\x/\cl/\t/\s in {1/0.12/pmpStageA/reader and splitter/once per problem,
                                 2/4.45/pmpStageB/each part/repeats for every part,
                                 3/13.59/pmpStageC/whole problem/once at the end} {
      \node[tag=\cl, anchor=north west] (tg\n) at (\x,11.83) {\hspace{4.0mm}\t};
      \node[tnum=\cl] at ([xshift=2.65mm]tg\n.west) {\n};
      \node[tsub=\cl] at ([xshift=0.35mm, yshift=-3.25mm]tg\n.south west) {\s};
    }
    \node[chip=pmpInk, font=\sffamily\scriptsize\bfseries] (oA) at (\pmpxA,12.16) {problem};
    \node[stn=pmpInk] at (\pmpxA,10.64) {\pmpI{book-open}};
    \node[lab=pmpInk, anchor=east] at (\pmpxL,10.64) {reader};
    \draw[pill=pmpInk] ({\pmpxC-0.10},9.41) rectangle ({\pmpxP+0.10},9.91);
    \node[ico=pmpInk] at (\pmpxA,9.66) {\pmpI{cut}};
    \node[lab=pmpInk, anchor=east] at (\pmpxL,9.66) {splitter};
    \foreach \y/\n/\i in {8.46/definition finder/search, 7.71/statement writer/pen-nib,
                          6.96/example builder/flask} {
      \draw[pill=pmpInk] ({\pmpxC-0.10},{\y-0.25}) rectangle ({\pmpxP+0.10},{\y+0.25});
      \node[ico=pmpInk] at (\pmpxA,\y) {\pmpI{\i}};
      \node[lab=pmpInk, anchor=east] at (\pmpxL,\y) {\n};
    }
    \node[note=pmpMuted, anchor=base east] at (\pmpxL,6.57) {quick probe};
    \node[chip=pmpProve, anchor=east] (oP) at (\pmpxE,\pmpyP) {proof};
    \node[chip=pmpBuild, anchor=east] (oB) at (\pmpxE,\pmpyB) {object, or none exists};
    \foreach \s/\o in {1/proved, 0/disproved, -1/undecided}
      \node[chip=pmpDecide, anchor=east, minimum width=1.52cm] (oD\s)
        at (\pmpxE,{\pmpyD+0.48*\s}) {\o};
    \node[chip=pmpChar, anchor=east] (oC) at (\pmpxE,\pmpyC) {complete or partial characterization};
    \node[chip=pmpNone, anchor=east] (oN) at (\pmpxE,\pmpyN) {marked};
    \begin{pgfonlayer}{pmplines}
    \draw[ln, pmpInk] (oA.south) -- (\pmpxA,9.66);
    \draw[nf] ({\pmpxC-0.10},9.66) arc[start angle=90, end angle=180, radius={\pmpxC-0.10-\pmpxN}]
      -- (\pmpxN,{\pmpyN+0.3}) arc[start angle=180, end angle=270, radius=0.3] -- (oN.west);
    \draw[ln, pmpChar] (\pmpxC,9.66) -- (\pmpxC,{\pmpyC+0.3})
      arc[start angle=180, end angle=270, radius=0.3] -- (6.90,\pmpyC)
      .. controls (7.05,\pmpyC) and (7.05,{\pmpyC+\pmpdC}) .. (7.20,{\pmpyC+\pmpdC}) -- (7.90,{\pmpyC+\pmpdC})
      .. controls (8.05,{\pmpyC+\pmpdC}) and (8.05,\pmpyC) .. (8.20,\pmpyC) -- (oC.west)
      (6.90,\pmpyC) .. controls (7.05,\pmpyC) and (7.05,{\pmpyC-\pmpdC}) .. (7.20,{\pmpyC-\pmpdC})
      -- (7.90,{\pmpyC-\pmpdC}) .. controls (8.05,{\pmpyC-\pmpdC}) and (8.05,\pmpyC) .. (8.20,\pmpyC);
    \draw[ln, pmpDecide] (\pmpxD,9.66) -- (\pmpxD,{\pmpyD+0.6})
      arc[start angle=180, end angle=270, radius=0.6] -- (5.15,\pmpyD)
      .. controls (5.36,\pmpyD) and (5.34,{\pmpyD+\pmpdD}) .. (5.55,{\pmpyD+\pmpdD}) -- (8.90,{\pmpyD+\pmpdD})
      .. controls (9.11,{\pmpyD+\pmpdD}) and (9.09,\pmpyD) .. (9.30,\pmpyD) -- (11.30,\pmpyD)
      (5.15,\pmpyD) .. controls (5.36,\pmpyD) and (5.34,{\pmpyD-\pmpdD}) .. (5.55,{\pmpyD-\pmpdD})
      -- (8.90,{\pmpyD-\pmpdD}) .. controls (9.11,{\pmpyD-\pmpdD}) and (9.09,\pmpyD) .. (9.30,\pmpyD)
      (oD1.west) [rounded corners=1.1mm] -- (11.30,{\pmpyD+0.48}) -- (11.30,{\pmpyD-0.48})
      -- (oD-1.west) (11.30,\pmpyD) -- (oD0.west);
    \draw[ln, pmpBuild] (\pmpxB,9.66) -- (\pmpxB,{\pmpyD+0.6})
      arc[start angle=180, end angle=270, radius={0.6-\pmps}] -- (4.38,{\pmpyD+\pmps})
      arc[start angle=270, end angle=360, radius={0.6-\pmps}] -- ({4.38+0.6-\pmps},{\pmpyB-0.3})
      arc[start angle=180, end angle=90, radius=0.3] -- (oB.west);
    \draw[ln, pmpProve] (\pmpxP,9.66) -- (\pmpxP,{\pmpyD+0.6})
      arc[start angle=180, end angle=270, radius={0.6-2*\pmps}] -- (4.38,{\pmpyD+2*\pmps})
      arc[start angle=270, end angle=360, radius={0.6-2*\pmps}] -- ({4.38+0.6-2*\pmps},{\pmpyP-0.3})
      arc[start angle=180, end angle=90, radius=0.3] -- (oP.west);
    \end{pgfonlayer}
    \foreach \x/\n/\i in {5.56/planner/sitemap, 9.88/lemma finder/binoculars,
                          11.48/prover/hammer} {
      \node[stn=pmpProve] at (\x,\pmpyP) {\pmpI{\i}};
      \node[lab=pmpProve, anchor=base] at (\x,{\pmpyP+0.4}) {\n};
    }
    \node[ostn=pmpProve] at (7.55,\pmpyP) {\pmpI{university}};
    \node[lab=pmpProve, anchor=base] at (7.55,{\pmpyP+0.4}) {literature searcher};
    \foreach \x/\n/\i in {6.078/example builder/flask, 8.50/prover/hammer} {
      \node[stn=pmpBuild] at (\x,\pmpyB) {\pmpI{\i}};
      \node[lab=pmpBuild, anchor=base] at (\x,{\pmpyB+0.4}) {\n};
    }
    \node[stn=pmpDecide] at (6.078,{\pmpyD+\pmpdD}) {\pmpI{hammer}};
    \node[stn=pmpDecide] at (6.078,{\pmpyD-\pmpdD}) {\pmpI{hammer}};
    \node[lab=pmpDecide, anchor=base] at (6.078,{\pmpyD+\pmpdD+0.4}) {prover on \textit{P}};
    \node[lab=pmpDecide, anchor=base] at (6.078,{\pmpyD-\pmpdD-0.55}) {prover on not \textit{P}};
    \draw[<->, >={Stealth[length=1.1mm, width=1.15mm]}, pmpDecide!80!black, line width=0.75pt]
      (6.078,{\pmpyD+0.165}) -- (6.078,{\pmpyD-0.165});
    \node[note=pmpDecide!55!pmpMuted, anchor=west] at (6.228,\pmpyD) {reports};
    \draw[pill=pmpAudit] (8.25,{\pmpyD-0.75}) rectangle (8.75,{\pmpyD+0.75});
    \node[ico=pmpAudit] at (8.50,{\pmpyD+0.24}) {\pmpI{microscope}};
    \node[ico=pmpAudit] at (8.50,{\pmpyD-0.24}) {\pmpI{balance-scale}};
    \node[lab=pmpAudit, anchor=base] at (8.50,{\pmpyD+\pmpdD+0.4}) {auditor + judge};
    \node[stn=pmpDecide] at (10.45,\pmpyD) {\pmpI{user-check}};
    \node[lab=pmpDecide, anchor=base] at (10.45,{\pmpyD+0.4095}) {supervisor};
    \node[ostn=pmpChar] at (4.40,\pmpyC) {\pmpI{university}};
    \node[lab=pmpChar, anchor=base] at (4.40,{\pmpyC-0.55}) {literature searcher};
    \node[circle, fill=pmpCase, minimum size=5mm, inner sep=0pt, text=pmpChar!82!black]
      at (5.56,\pmpyC) {\pmpI{file-signature}};
    \node[lab=pmpChar, anchor=base] at (5.56,{\pmpyC+0.4}) {answer form};
    \node[stn=pmpChar] at (7.55,{\pmpyC+\pmpdC}) {\pmpI{hammer}};
    \node[stn=pmpChar] at (7.55,{\pmpyC-\pmpdC}) {\pmpI{hammer}};
    \node[lab=pmpChar, anchor=base] at (7.55,{\pmpyC+\pmpdC+0.4}) {prover $\Rightarrow$};
    \node[lab=pmpChar, anchor=base] at (7.55,{\pmpyC-\pmpdC-0.55}) {prover $\Leftarrow$};
    \foreach \y/\cl/\i/\t/\q in {
        {\pmpyP+0.8}/pmpProve/check/prove/Show that\pmpdots,
        {\pmpyB+0.8}/pmpBuild/cube/construct or disprove/Give an example\pmpdots,
        {\pmpyD+\pmpdD+0.8}/pmpDecide/question/decide/Is it true that\pmpdots?,
        {\pmpyC+\pmpdC+0.8}/pmpChar/filter/characterize/Find all \textit{X} with\pmpdots,
        {\pmpyN+0.42}/pmpNone/comment/not formalizable/Discuss\pmpdots} {
      \node[bul=\cl] at ({\pmpxR+0.17},{\y+0.1}) {\pmpI{\i}};
      \node[ttl=\cl] (tt) at ({\pmpxR+0.44},\y) {\t};
      \node[phr=\cl] at ([xshift=1.7mm]tt.base east) {\q};
    }
    \foreach \n/\cl in {oP/pmpProve, oB/pmpBuild, oD1/pmpDecide, oD0/pmpDecide,
                        oD-1/pmpDecide, oC/pmpChar, oN/pmpNone}
      \draw[lead=\cl] (\n.east) -- (\pmpxK,0 |- \n.east);
    \draw[flow, ->] (\pmpxK,10.38) -- (\pmpxK,{\pmpyL+0.3})
      arc[start angle=0, end angle=-90, radius=0.3] -- ({\pmpxM+0.3},\pmpyL)
      arc[start angle=270, end angle=180, radius=0.3] -- (\pmpxM,8.50)
      arc[start angle=180, end angle=90, radius=0.3] -- (2.40,8.80);
    \pic[rotate=180, pmpInk] at (7.0,\pmpyL) {chev};
    \pic[rotate=90, pmpInk] at (\pmpxM,2.6) {chev};
    \node[note=pmpMuted, anchor=base west] at ({\pmpxM+0.16},4.55)
      {\pmpI{redo}\hspace{0.8mm}next part};
    \draw[flow, ->] (\pmpxK,10.38) arc[start angle=180, end angle=90, radius=0.2]
      -- ({\pmpxZ-0.2},10.58) arc[start angle=90, end angle=0, radius=0.2] -- (\pmpxZ,10.18);
    \node[note=pmpMuted, anchor=base west] at ({\pmpxZ+0.162},10.22) {after the last part};
    \node[chip=pmpInk, anchor=west, font=\sffamily\scriptsize\bfseries] (oZ) at (14.27,2.42)
      {outcomes};
    \begin{pgfonlayer}{pmplines}
    \draw[ln, pmpInk] (\pmpxZ,10.14) -- (\pmpxZ,2.72) arc[start angle=180, end angle=270, radius=0.3]
      -- (oZ.west);
    \end{pgfonlayer}
    \foreach \y/\cl/\n/\i in {9.30/pmpAudit/auditor/microscope, 7.58/pmpAudit/judge/balance-scale,
                              5.86/pmpInk/maintainer/archive, 4.14/pmpInk/supervisor/user-check} {
      \node[stn=\cl] at (\pmpxZ,\y) {\pmpI{\i}};
      \node[lab=\cl, anchor=west] at ({\pmpxZ+0.37},\y) {\n};
    }
    \fill[pmpCase] ({\pmpxK-0.05},7.51) rectangle ({\pmpxK+0.05},7.65);
    \draw[->, pmpAudit!90!black, line width=0.75pt] ({\pmpxZ-0.27},7.58) -- (12.93,7.58);
    \node[note=pmpAudit!55!pmpMuted, anchor=west] at (11.48,7.58) {faulty part};
    \node[stn=pmpInk] at (0.37,0.28) {};
    \node[lab=pmpInk, anchor=west] at (0.74,0.28) {agent};
    \node[stn=pmpAudit] at (2.13,0.28) {};
    \node[lab=pmpInk, anchor=west] at (2.50,0.28) {check};
    \node[ostn=pmpInk] at (3.90,0.28) {};
    \node[lab=pmpInk, anchor=west] (kO) at (4.27,0.28) {optional station};
    \node[note=pmpMuted, anchor=base west] at ([xshift=1.5mm]kO.base east)
      {literature searcher, only when needed};
    \node[text=pmpInk, inner sep=0pt] at (11.57,0.28) {\pmpI{file-signature}};
    \node[lab=pmpInk, anchor=west] at (11.79,0.28) {recorded before any proof};
  \end{tikzpicture}
  \caption{\textbf{The problem-solving pipeline of $\mathtt{FormalEcon}$: typed
    routing per part and whole-problem verification at the end.}
    Left panel: the reader and splitter run once per problem to decompose it
    into parts and classify each part into one of five types (colored lines:
    \emph{prove}, \emph{construct or disprove}, \emph{decide},
    \emph{characterize}, and \emph{not formalizable}). Middle panel: each
    formalizable part passes through shared stating stations (definition
    finder, statement writer, and optional literature searcher shown dashed)
    before branching onto the route for its type, including alternating dual
    provers for \emph{decide} questions and a pre-committed answer form
    (document icon, revised only with panel approval) for \emph{characterize}
    questions. Right panel: once all parts finish, the auditor, judge,
    supervisor, and maintainer check the entire problem together and route any
    faulty or unanswered part back for revision.}
  \label{fig:problem}
\end{figure}

%% file: figures/split.tex
\definecolor{splInk}{RGB}{44,49,57}
\definecolor{splMuted}{RGB}{104,111,121}
\definecolor{splRule}{RGB}{152,158,167}
\definecolor{splLean}{RGB}{44,92,156}
\definecolor{splChar}{RGB}{112,78,160}
\definecolor{splSteel}{RGB}{92,108,128}
\begin{figure}[htp]
  \centering
  \pgfdeclarelayer{spllines}\pgfsetlayers{spllines,main}
  \def\splchk{\tikz[baseline=-0.6mm]{\draw[fill=white, draw=splLean, line width=0.6pt]
    (0,0) circle (0.115); \draw[splLean, line width=0.75pt, line cap=round,
    line join=round] (-0.055,0) -- (-0.015,-0.045) -- (0.06,0.05);}}
  \begin{tikzpicture}[
      x=1cm, y=1cm, font=\sffamily, text=splInk,
      ln/.style={line width=2.4pt, line cap=round, line join=round},
      slip/.style={draw=splSteel!28, fill=white, line width=0.5pt, rounded corners=1.2mm},
      txt/.style={font=\sffamily\scriptsize, inner sep=0pt, align=left, anchor=north west,
                  execute at begin node={\hyphenpenalty=10000\exhyphenpenalty=10000}},
      one/.style={font=\sffamily\scriptsize, inner sep=0pt, anchor=base west},
      cutl/.style={draw=splSteel!75, line width=0.6pt, dash pattern=on 2pt off 1.6pt},
      scis/.style={inner sep=0pt, rotate=-90, text=splSteel!90!black,
                   font=\fontsize{6.6}{6.6}\selectfont},
      bul/.style={circle, fill=#1, minimum size=3.7mm, inner sep=0pt, text=white,
                  font=\fontsize{5.6}{5.6}\selectfont},
      ttl/.style={font=\sffamily\scriptsize\bfseries, inner sep=0pt, anchor=west,
                  text=#1!82!black},
      card/.style={draw=#1!45, fill=#1!7, line width=0.6pt, rounded corners=1.4mm},
    ]
    \def\splcA{2.125}\def\splcB{6.275}\def\splcC{10.375}\def\splcD{14.425}
    \draw[rounded corners=2.5mm, line width=0.5pt, fill=splSteel!7, draw=splSteel!30]
      (0.02,3.9) rectangle (16.48,6.6);
    \node[inner sep=0pt, text=splSteel!85!black, font=\fontsize{8}{8}\selectfont,
          anchor=base west] at (0.2,6.27) {\faIcon{book}};
    \node[font=\sffamily\footnotesize\bfseries, anchor=base west, inner sep=0pt] (pt)
      at (0.56,6.27) {Question 3 of Problem Set 3};
    \node[one, text=splMuted] at ([xshift=1.6mm]pt.base east) {MIT 14.121, Fall 2015, p.~1};
    \node[one] at (0.2,5.82)
      {The consumption set is $(-\infty,\infty)\times\mathbb{R}^{n-1}_+$, preferences are
       strictly convex and quasi-linear in the first good, and $p_1 = 1$.};
    \draw[slip] (0.15,4.05) rectangle (4.1,5.45);
    \draw[slip] (4.3,4.05) rectangle (8.25,5.45);
    \draw[slip] (8.45,4.05) rectangle (16.35,5.45);
    \node[txt, text width=3.75cm] at (0.25,5.33)
      {\textbf{a.}\ Show that the Marshallian demand functions for goods $2,\ldots,n$ are
       independent of wealth.};
    \node[txt, text width=3.75cm] at (4.4,5.33)
      {\textbf{b.}\ Show that the Hicksian demand functions for goods $2,\ldots,n$ are
       independent of the target utility.};
    \node[txt, text width=3.7cm] at (8.55,5.33)
      {\textbf{c.}\ Argue that the indirect utility function can be written in the form
       $v(p,w) = w + \phi(p)$ for some function $\phi$.};
    \node[txt, text width=3.7cm] at (12.6,5.33)
      {What is the form of the expenditure function?};
    \foreach \x in {4.2, 8.35} {
      \draw[cutl] (\x,3.97) -- (\x,5.45);
      \node[scis] at (\x,5.59) {\faIcon{cut}};
    }
    \draw[cutl] (12.4,4.12) -- (12.4,5.38);
    \node[scis, fill=white, inner ysep=0.4mm] at (12.4,4.75) {\faIcon{cut}};
    \draw[draw=splInk, fill=white, line width=1.0pt, rounded corners=2.2mm]
      (0.02,3.28) rectangle (16.48,3.72);
    \node[inner sep=0pt, text=splInk, font=\fontsize{6.6}{6.6}\selectfont] at (2.3,3.5)
      {\faIcon{cut}};
    \node[font=\sffamily\scriptsize\bfseries, anchor=west, inner sep=0pt] at (2.52,3.5)
      {splitter};
    \node[font=\sffamily\scriptsize, text=splMuted, inner sep=0pt] at (6.53,3.5)
      {gives each part a kind};
    \begin{pgfonlayer}{spllines}
      \foreach \x in {\splcA, \splcB, \splcC, \splcD} \draw[ln, splInk] (\x,4.05) -- (\x,3.5);
      \foreach \x in {\splcA, \splcB, \splcC} \draw[ln, splLean] (\x,3.5) -- (\x,1.85);
      \draw[ln, splChar] (\splcD,3.5) -- (\splcD,1.85);
    \end{pgfonlayer}
    \foreach \x/\cl/\i/\t in {\splcA/splLean/check/prove, \splcB/splLean/check/prove,
                              \splcC/splLean/check/prove, \splcD/splChar/filter/characterize} {
      \node[bul=\cl] at (\x,2.88) {\faIcon{\i}};
      \node[ttl=\cl] at (\x+0.27,2.88) {\t};
    }
    \node[fill=white, rounded corners=0.6mm, inner xsep=0.45mm, inner ysep=0.35mm,
          text=splChar!82!black, font=\fontsize{8.6}{8.6}\selectfont] at (\splcD,2.3)
      {\faIcon{file-signature}};
    \node[font=\sffamily\scriptsize, text=splChar!70!splMuted, anchor=east, align=right,
          inner sep=0pt] at (\splcD-0.27,2.3) {answer form recorded\\before any proof};
    \foreach \l/\r in {0.15/4.1, 4.3/8.25, 8.45/12.3}
      \draw[card=splLean] (\l,0.25) rectangle (\r,1.85);
    \draw[card=splChar] (12.5,0.25) rectangle (16.35,1.85);
    \node[txt, text width=3.75cm] at (0.25,1.73)
      {\textcolor{splLean!82!black}{\textbf{proved}}\\[1.5pt]
       the Marshallian demand for goods $2,\ldots,n$ is the same at every wealth\enspace\splchk};
    \node[txt, text width=3.75cm] at (4.4,1.73)
      {\textcolor{splLean!82!black}{\textbf{proved}}\\[1.5pt]
       the Hicksian demand for goods $2,\ldots,n$ is the same at every target
       utility\enspace\splchk};
    \node[txt, text width=3.7cm] at (8.55,1.73)
      {\textcolor{splLean!82!black}{\textbf{proved}}\\[1.5pt]
       $v(p,w) = w + \phi(p)$ for some function $\phi$ of the prices\enspace\splchk};
    \node[txt, text width=3.7cm] at (12.6,1.73)
      {\textcolor{splChar!82!black}{\textbf{characterization}}\\[1.5pt]
       $e(p,\bar u) = c(\bar u) - \phi(p)$\\
       with the same $\phi$\\
       \textcolor{splMuted}{the form is ours}\hfill proved\enspace\splchk};
    \node[one, text=splMuted] at (0.15,-0.1) {\splchk\enspace checked by Lean};
  \end{tikzpicture}
  \caption{\textbf{Example of problem decomposition and typed routing on
    MIT~14.121 Problem Set~3, Question~3.}
    Top panel: the shared quasi-linear consumer setup and the printed text of
    parts~(a)--(c), with scissor icons showing where the splitter divides the
    question into four parts, separating part~(c) into a \emph{prove} sentence
    and a \emph{characterize} sentence. Middle layer: each part is routed by
    type using the track colors of Figure~\ref{fig:problem} (blue for
    \emph{prove}, purple for \emph{characterize}); the document icon indicates
    that the candidate expenditure-function form is committed before proving
    begins. Bottom cards: the Lean-verified result delivered for each part
    (blue checkmarks), including the system-formulated characterization
    $e(p,\bar u)=c(\bar u)-\phi(p)$ marked \emph{ours} in the assumption
    record.}
  \label{fig:split}
\end{figure}

%% file: figures/alg-routes.tex
\begin{algorithm}[htp]
  \caption{\textbf{Typed proving routes for individual parts of an open-ended
    problem.} After the splitter classifies each part by what it asks, the
    proving stage adapts accordingly: direct proof for \emph{prove}, candidate
    search plus verification or nonexistence proof for \emph{construct or
    disprove}, alternating dual provers on the claim and its negation for
    \emph{decide}, and separate sufficiency/necessity proofs against a
    pre-committed form for \emph{characterize}. Completed parts proceed to the
    whole-problem check in Algorithm~\ref{alg:procedure}.}
  \label{alg:routes}
  \small\linespread{1.08}\selectfont
  \begin{algorithmic}[1]
    \Require a part of a problem, with its kind
    \Ensure the part's answer, proved in Lean
    \If{the part asks for a proof}
      \State prove the statement \Comment{planner, lemma finder, prover}
    \ElsIf{it asks for an example, or to show that a claim fails}
      \State search for an object with the required property
        \Comment{example builder}
      \State prove that the object has it \Comment{prover}
      \State \textbf{if} none is found \textbf{then} try to prove that none exists
        \Comment{prover}
    \ElsIf{it asks whether a claim holds}
      \Repeat
        \State one prover works on the claim and one on its negation, each told
          where the other stopped
      \Until{one side has a proof, or both are out of attempts}
      \State check the proof \Comment{auditor, judge}
      \State rule: proved, disproved, or undecided \Comment{supervisor}
    \ElsIf{it asks for a characterization}
      \State prove that every object of the recorded form has the property
        \Comment{one direction}
      \State prove that no other object has it \Comment{the other direction}
      \State \textbf{if} one direction is proved and the other is not \textbf{then}
        report a partial characterization
    \Else
      \State record why the part cannot be formalized \Comment{splitter}
    \EndIf
  \end{algorithmic}
\end{algorithm}

%% file: sections/04-results.tex
\section{Results}
\label{sec:results}

In this section, we evaluate $\mathtt{FormalEcon}$ across eight benchmark
sources spanning foundational microeconomic theory, published research papers,
and doctoral problem sets and examinations without answer keys. In
\S\ref{sec:library}, we present the resulting Lean library, detailing its
coverage across stated results and open-ended questions (\S\ref{sec:library-contents})
as well as its reuse of Mathlib and cross-source economic definitions
(\S\ref{sec:library-use}). In \S\ref{sec:case-studies}, we then examine four
case studies illustrating how $\mathtt{FormalEcon}$ repairs proofs without
altering theorems, establishes cross-model transfer across differing
definitions, verifies an entire research paper from Mathlib, and solves
open-ended graduate problems without supplied answers.

\subsection{The Lean library}
\label{sec:library}

To assess both verification and problem solving at scale, we ran
$\mathtt{FormalEcon}$ on two groups of sources: five sources containing
explicit definitions and stated results, and three sources containing
open-ended graduate problems evaluated without answer keys. Together, these
runs produced a modular, independently audited Lean library of 3,883 theorems,
1,295 definitions, and 5,668 assumption-record rows. Below, we first report
the library's scope and outcomes across all eight sources
(\S\ref{sec:library-contents}), and then analyze how formalizations reuse
Mathlib and earlier economic definitions (\S\ref{sec:library-use}).

\subsubsection{Benchmark coverage and library composition}
\label{sec:library-contents}

\begin{table}[htp]
  \centering  \caption{\textbf{Verification and problem-solving outcomes of
    $\mathtt{FormalEcon}$ across all eight benchmark sources.}
    Top half (stated results): across 110 results from
    \citet{rubinstein2012lecture} and four research papers, $\mathtt{FormalEcon}$
    proved 83 as printed, produced Lean-checked counterexamples under the
    recorded interpretation for 25, and left 2 unproved. Bottom half (open-ended questions without answer keys):
    across 98 problems (227 parts) from textbook problem sets, MIT~14.121
    \citep{wolitzky2015microeconomic}, and a Boston University qualifying
    examination, $\mathtt{FormalEcon}$ answered 213 parts in Lean (including 25
    with counterexamples and companion statements); the remaining 14 parts
    called only for informal discussion.}
  \label{tab:ladder}
  \small
  \renewcommand{\arraystretch}{1.1}\setlength{\tabcolsep}{5pt}
  \begin{tabular}{@{}lrrrrr@{}}
    \toprule
    \textit{Results that the source states} & \textbf{Definitions} & \textbf{Results} & \textbf{Proved} & \textbf{Counterexample}$^*$ & \textbf{Unproved} \\
    \midrule
    Textbook, nine lectures & 54 & 66 & 58 & 7 & 1 \\
    \citet{richter2019convex} & 1 & 1 & 1 & 0 & 0 \\
    \citet{holmstrom1979moral} & 1 & 9 & 1 & 7 & 1 \\
    \citet{kamenica2011bayesian} & 18 & 14 & 12 & 2 & 0 \\
    \citet{kahneman1979prospect} & 6 & 20 & 11 & 9 & 0 \\
    \midrule
    \textit{Questions that the source poses} & \textbf{Problems} & \textbf{Parts} & \textbf{Answered} & \textbf{Counterexample}$^\dagger$ & \shortstack[r]{\textbf{Discussion}\\\textbf{only}} \\
    \midrule
    Textbook, nine problem sets & 72 & 158 & 147 & 17 & 11 \\
    MIT, six problem sets & 22 & 53 & 50 & 6 & 3 \\
    Boston University exam & 4 & 16 & 16 & 2 & 0 \\
    \bottomrule
  \end{tabular}

  \smallskip
  \parbox{0.92\linewidth}{\footnotesize\textit{Notes:} $^*$Counterexamples are
    established in Lean under the recorded interpretation and paired with
    companion statements. The companion statement is proved for 22 of the 25;
    for three results of \citet{holmstrom1979moral} it is stated and not yet
    proved. In the top panel,
    $\text{Proved} + \text{Counterexample} + \text{Unproved} = \text{Results}$.
    In the bottom panel, $\text{Answered} + \text{Discussion only} = \text{Parts}$,
    and $^\dagger\text{Counterexample}$ is a subset of $\text{Answered}$.}
\end{table}

Table~\ref{tab:ladder} summarizes, source by source, the outcome of every
stated result and every problem part. We begin with the five sources of stated
results (110 results in total). First, the nine lectures of
\citet{rubinstein2012lecture} state 54 definitions and 66 results.
$\mathtt{FormalEcon}$ proved 58 of these 66 results as printed, including
Debreu's representation theorem, the von Neumann--Morgenstern expected utility
theorem, and Arrow's impossibility theorem; for 7 results it produced a
Lean-verified counterexample under the recorded interpretation together with a
proved companion statement making the required conditions explicit, and it left
1 result unproved. Second, across the 44 stated results in the four research papers (covering
convex preferences, \citealp{richter2019convex}; moral hazard in contract
theory, \citealp{holmstrom1979moral}; Bayesian persuasion in information
design, \citealp{kamenica2011bayesian}; and prospect theory in behavioral
decision-making, \citealp{kahneman1979prospect}), $\mathtt{FormalEcon}$ proved 25
as printed, produced counterexamples under the recorded interpretation for 18,
with proved companion statements for 15 of them, and left 1 unproved. In classic
prose-driven papers such as \citet{holmstrom1979moral} and
\citet{kahneman1979prospect}, these counterexamples typically arise from
unstated technical regularity or boundary conditions that are then made
explicit in the companion statements; Appendix~\ref{app:companions} documents
concrete examples for one textbook result and three results from
\citet{holmstrom1979moral}.

We next turn to the three sources of open-ended questions evaluated without
answer keys. This benchmark comprises the nine problem sets of
\citet{rubinstein2012lecture} (72 problems, 158 parts), six problem sets from
MIT's first-year doctoral microeconomic theory course, 14.121
\citep[Fall~2015;][]{wolitzky2015microeconomic} (22 problems, 53 parts covering
graduate consumer and producer theory, duality, and comparative statics), and a
doctoral microeconomic theory qualifying examination from Boston University (4
problems, 16 parts), totaling 98 problems with 227 parts. $\mathtt{FormalEcon}$
produced Lean-verified answers for all 213 formalizable parts, while the
remaining 14 parts asked only for informal discussion. Within the 213 answered
parts, the splitter classified 33 parts as \emph{decide} questions asking
whether a claim holds: $\mathtt{FormalEcon}$ proved that the claim fails in 24
cases, proved that it holds in 6 cases, and established for the remaining 3
that the answer depends on the interpretation or subcase. Furthermore, in 25 of
the 213 answered parts, a claim the problem asked to prove failed under the
recorded interpretation, so $\mathtt{FormalEcon}$ delivered a verified
counterexample together with a proved companion statement.

In total, the resulting library contains 3,883 Lean theorems and 1,295 Lean
definitions. Both counts far exceed the top-level results and definitions in
Table~\ref{tab:ladder} because formal proofs require substantial scaffolding of
supporting lemmas, and open-ended problems require defining new economic
objects and constructions. Specifically, \citet{rubinstein2012lecture} and its
problem sets account for 2,136 theorems and 667 definitions; the four research
papers account for 937 theorems and 368 definitions; and the MIT~14.121 problem
sets and Boston University examination account for 810 theorems and 260
definitions. Within the 2,136 theorems from the textbook and its problem sets,
368 formalize a textbook result or answer a problem-set part, while the
remaining 1,768 are supporting lemmas. Finally, the assumption records
accompanying every definition, theorem, and problem answer
(\S\ref{sec:stating}) contain 5,668 rows classified under
Table~\ref{tab:statuses}: 5,150 \emph{as printed}, 121 \emph{Lean-only}, 300
\emph{shown needed}, and 97 \emph{ours}.

\subsubsection{Reuse of Mathlib and cross-source definitions}
\label{sec:library-use}

A central question for building a formal economic theory library is how much
infrastructure comes from general mathematics versus economic definitions
developed within the library itself. Across all files, our library draws on
3,958 Mathlib declarations (definitions and theorems), including 2,827 theorems
(Figure~\ref{fig:mathlib}). These mathematical dependencies come primarily from
algebra, numbers and sets, topology, analysis, order theory, and measure
theory. By contrast, all domain-specific economic concepts, including
preference relations, utility representations, choice functions, lotteries, and
cost functions, are defined within our library rather than imported from
Mathlib.

\input{figures/mathlib}

Within the textbook corpus, reuse across lectures and problem sets is
extensive. Definitions, results, and problem solutions from
\citet{rubinstein2012lecture} are reused 997 times by later items in the same
textbook, with just seven core definitions from the first five lectures
accounting for half of all internal references (Figure~\ref{fig:library}). The
most heavily reused building block is the preference relation introduced in
Lecture~1, which is referenced by 179 subsequent definitions, results, and
problems spanning all nine lectures.

\input{figures/library}

Across different sources, later formalizations reuse primarily the textbook's
core definitions rather than its theorems. Among the 26 problems in the
MIT~14.121 problem sets and the Boston University qualifying examination, 13
reuse definitions from \citet{rubinstein2012lecture}, most frequently the
nonnegative orthant $\mathbb{R}_+^n$ of commodity bundles and the budget set
(9 problems each) and the preference relation (5 problems), and 3 of those 13
also invoke textbook theorems. Among
the four research papers, reuse tracks the closeness of the underlying models:
the formalization of \citet{richter2019convex} builds on the textbook's
preference relation and continuity definition
(\S\ref{sec:case-two-definitions}), and \citet{holmstrom1979moral} reuses one
textbook definition. By contrast, \citet{kamenica2011bayesian}
(\S\ref{sec:case-persuasion}) and \citet{kahneman1979prospect} introduce
distinct model primitives and therefore build directly on Mathlib without
importing textbook definitions.

\subsection{Case studies}
\label{sec:case-studies}
\label{sec:case-textbook}

Aggregate counts alone cannot show how $\mathtt{FormalEcon}$ handles the
specific challenges of economic theory identified in \S\ref{sec:introduction}.
We therefore examine four case studies drawn from different parts of our
benchmark, each highlighting a distinct capability:
\begin{enumerate}[label=(\roman*), leftmargin=1.8em, itemsep=2pt, topsep=4pt]
\item \emph{Proof repair without altering the theorem} (\S\ref{sec:case-debreu}):
  proving Debreu's representation theorem from \citet{rubinstein2012lecture} by
  weakening an over-strong lemma assumption while keeping the theorem statement
  fixed.
\item \emph{Cross-model transfer across differing definitions}
  (\S\ref{sec:case-two-definitions}): reconciling two distinct definitions of
  $\Psi$-convexity across \citet{rubinstein2012lecture} and
  \citet{richter2019convex}, making boundary conditions explicit, and proving
  which theorems transfer between models.
\item \emph{End-to-end paper verification from Mathlib}
  (\S\ref{sec:case-persuasion}): formalizing and proving all 18 definitions and
  14 results of \citet{kamenica2011bayesian} directly on Mathlib, 12 of the
  results as printed and 2 with an added condition.
\item \emph{Open-ended problem solving without an answer key}
  (\S\ref{sec:case-skill}): formulating and proving both sufficiency and
  necessity of a comparative-statics condition for a graduate problem from
  MIT~14.121 \citep{wolitzky2015microeconomic}.
\end{enumerate}

\subsubsection{Proof repair without altering the theorem: Debreu's representation theorem}
\label{sec:case-debreu}

Our first case illustrates how fixing the theorem statement prevents
unnecessary strengthening when a printed proof contains a local gap. Debreu's
representation theorem is a foundational result in microeconomic theory: it
establishes when an ordinal ranking over alternatives can be represented by a
continuous numerical utility function. $\mathtt{FormalEcon}$ proved Debreu's
representation theorem exactly as \citet[Lecture~2, p.~18]{rubinstein2012lecture}
states it, adding no extra assumption to the theorem, while repairing the
assumption of an intermediate lemma in the textbook's proof
(Figure~\ref{fig:debreu}). Formally, the theorem states that any continuous
preference relation on a convex subset $X \subseteq \mathbb{R}^n$ admits a
continuous utility representation, that is, a continuous function $u$
satisfying $u(x) \ge u(y)$ if and only if $x$ is at least as good as $y$. The
textbook's proof proceeds through three lemmas. In particular, Lemma~2 assumes
a subset $Y$ that is dense in $X$ (meaning every nonempty open subset of $X$
contains a point of $Y$) and concludes that whenever $x$ is strictly preferred
to $y$, some point of $Y$ lies strictly between them in the preference. When
following the textbook's outline, however, the prover discovered that the
countable subset $Y$ constructed in the proof is guaranteed to be dense only in
$X \setminus E$, where $E$ denotes the set of best and worst points of $X$.
This is strictly weaker than density in $X$: if a consumer is satiated on an
open region of $X$ (attaining maximum satisfaction throughout that region),
every point in that region is a best point, so a subset of $X \setminus E$
contains no point of that region and cannot be dense in $X$.

\input{figures/debreu}

Crucially, this gap lies in the statement of Lemma~2 rather than in Debreu's
theorem itself. Because the proving rule of \S\ref{sec:proving} forbids adding
an unstated assumption (such as nonsatiation) to the main theorem, the prover
examined what the proof of Lemma~2 actually requires. By continuity, there
exists an open ball whose points all lie strictly between $x$ and $y$ in the
preference, and density supplies a point of $Y$ inside that ball. Since any
point strictly between two alternatives is neither a best nor a worst point,
that ball lies entirely within $X \setminus E$; hence density in
$X \setminus E$ already suffices for Lemma~2. The prover therefore established
Lemma~2 under this weaker assumption and completed Debreu's theorem along the
textbook's proof outline. Moreover, following the textbook's remark that
convexity can be relaxed to connectedness, $\mathtt{FormalEcon}$ proved that
more general version as well.

\subsubsection{Cross-model transfer across differing definitions: \texorpdfstring{$\Psi$}{Psi}-convexity}
\label{sec:case-two-definitions}

Our second case illustrates the third difficulty from
\S\ref{sec:introduction}: two economic sources can state an apparently
identical theorem while relying on subtly different definitions. In consumer
theory, standard convexity of preferences captures a taste for variety: if
bundle $a$ is preferred to bundle $b$, then every mixture (convex combination)
of $a$ and $b$ is also preferred to $b$. \citet{richter2019convex} study an
alternative characterization called $\Psi$-convexity, which separates strictly
preferred bundles from a reference bundle using linear evaluations $x \mapsto v \cdot x$
(analogous to valuing bundles at shadow prices $v$). Both
\citet[Lecture~4, p.~56]{rubinstein2012lecture} and
\citet[p.~1172]{richter2019convex} state that a continuous preference relation
is convex under the standard definition if and only if it is $\Psi$-convex.
\citet{richter2019convex} state this equivalence as an Observation for any
closed convex set (the running example of \S\ref{sec:system}), whereas
Lecture~4 of \citet{rubinstein2012lecture} states it as a Claim on the
nonnegative orthant $\mathbb{R}_+^n$ (citing \citealp{richter2019convex} in
the lecture's bibliographic note, p.~63). Despite their parallel wording,
$\mathtt{FormalEcon}$ produced different outcomes for the two sources: it
proved the paper's Observation as printed, whereas for the textbook's Claim it
proved one direction and, under the recorded interpretation of the textbook's
definition, constructed a Lean-verified counterexample to the converse.

The divergence stems from how the two sources define $\Psi$-convexity
(Figure~\ref{fig:two-definitions}). Both definitions use a nonzero vector $v$
to assign each bundle $x$ the linear value $v \cdot x$, and require bundles
strictly preferred to a reference bundle $b$ to achieve a strictly higher value
than $b$. They differ, however, in whether the separating vector $v$ must be
uniform at $b$. First, \citet[Lecture~4, p.~54]{rubinstein2012lecture} requires
a \emph{single} vector $v$ at each bundle $b$ such that every bundle strictly
preferred to $b$ satisfies $v \cdot x > v \cdot b$. Second,
\citet[p.~1170]{richter2019convex} give a weaker definition equivalent to
requiring, at each bundle $b$ and for each bundle $a$ strictly preferred to
$b$, a vector $v$ (which may vary with $a$) such that every bundle at least as
good as $a$ achieves a strictly higher value than $b$. Every preference that is
$\Psi$-convex under the textbook's definition is therefore $\Psi$-convex under
the paper's definition, but the converse fails. Specifically, for two goods
with utility $u(x_1,x_2) = x_2 + \sqrt{x_1}$, consider the boundary bundle
$(0,1)$ (where consumption of the first good is zero). The indifference curve
through $(0,1)$ (the set of bundles yielding the same utility) has a vertical
tangent at $(0,1)$: every bundle strictly preferred to $(0,1)$ admits its own
separating vector, yet no single vector separates all of them simultaneously.

\input{figures/two-definitions}

\paragraph{Value for verification.}
This case demonstrates why every theorem must be formalized against the
definition of its own source. Lean verifies that a proof matches its formal
statement, but it cannot detect whether that statement imports the wrong
source's definition of $\Psi$-convexity. If the textbook's Claim were stated
using the paper's weaker definition, it would become a special case of the
Observation, and Lean would accept the paper's proof even though one direction
fails under the textbook's own definition. Conversely, if the paper's
Observation were stated using the textbook's stronger definition, it would fail
on the boundary counterexample above even though it holds as published. Indeed,
when $\mathtt{FormalEcon}$ formalized the Observation, the library already
contained the textbook's definition of $\Lambda$-convexity under the same Lean
name, \texttt{IsLambdaConvex}. In its report (\S\ref{sec:stating}), the
definition finder explicitly noted that the textbook's predicate ``is a
different predicate'' and that reusing it ``would state a different claim,''
ensuring that the Observation was formalized using the paper's own definition.

\paragraph{Value for an economist.}
Beyond verification, $\mathtt{FormalEcon}$ delivers two concrete insights for
economic modeling: exact boundary conditions under each definition, and formal
transfer theorems linking them. First, under the paper's definition, the
equivalence holds on every closed convex set. Under the textbook's definition,
$\Psi$-convexity always implies standard convexity, while the converse
requires an interiority condition: $\mathtt{FormalEcon}$'s companion statement
proves that a single separating vector exists at every strictly positive bundle
(where every good is consumed in positive quantity), whereas it need not exist
on the boundary of the orthant under the recorded interpretation
(Figure~\ref{fig:claim-in-library}). Second, $\mathtt{FormalEcon}$ proves a
general cross-model transfer theorem: for every family $\Lambda$ of orderings,
a preference that is $\Lambda$-convex under the textbook's definition is also
$\Lambda$-convex under the paper's definition. Consequently, any theorem
assuming $\Psi$-convexity in the sense of \citet{richter2019convex} transfers
automatically to every preference satisfying the textbook's definition without
reproving it, whereas results relying on the textbook's stronger definition do
not automatically carry over to the paper's setting (as the $x_2 + \sqrt{x_1}$
counterexample proves). Because economic research routinely modifies a single
definition across related models, machine-checked transfer theorems clarify
precisely which prior results carry over and where new conditions are required.

\input{figures/claim-in-library}

\paragraph{Value for published results.}
Finally, this example illustrates how step-by-step formalization surfaces
subtle discrepancies that are easy to overlook in prose. Both statements use
identical terminology, both appear with written proofs, and the differing
definitions sit two pages before the respective results. Translating each
statement faithfully against its own source immediately revealed the boundary
divergence. Authors and referees can run the same formal check whenever an
existing result is restated in a new textbook or follow-up paper.

\subsubsection{End-to-end paper verification from Mathlib: Bayesian persuasion}
\label{sec:case-persuasion}

Our third case shows that $\mathtt{FormalEcon}$ is not restricted to textbook
microeconomics or to sources that share textbook definitions: it verified the
seminal Bayesian persuasion paper of \citet{kamenica2011bayesian} end to end,
building directly on Mathlib. In Bayesian persuasion, a sender and a receiver
share a common prior belief about an unknown state of the world, and the sender
commits in advance to an information structure (called a signal) that reveals
evidence about the state and updates the receiver's belief by Bayes' rule,
thereby influencing the receiver's action (as in the paper's opening example of
a prosecutor designing an investigation to persuade a judge).
$\mathtt{FormalEcon}$ formalized all 18 definitions from the paper directly on
top of Mathlib and proved all 14 stated results without leaving any open steps
(Table~\ref{tab:ladder}). Twelve are proved as printed. Propositions~3 and~6 are
proved with one added condition each, which their assumption records state.
Figure~\ref{fig:persuasion} displays one key result,
Corollary~2, which characterizes the sender's optimal expected utility and the
exact condition under which the sender strictly benefits from persuasion. In
the accompanying assumption record, every row for Corollary~2 and for all
definitions on which it depends carries the status \emph{as printed}, confirming
that $\mathtt{FormalEcon}$ verified this result as published, without introducing
any additional assumptions.

\enlargethispage{2\baselineskip}
\input{figures/persuasion}

\subsubsection{Open-ended problem solving without an answer key: comparative statics}
\label{sec:case-skill}

Our fourth case illustrates $\mathtt{FormalEcon}$'s problem-solving pipeline on
an open-ended doctoral exercise that supplies no theorem statement to prove. In
microeconomics, comparative statics asks how an agent's optimal choice responds
to a change in an underlying parameter: here, how adopting computers affects a
firm's optimal choice of worker skill. Question~3(a) of Problem Set~6 from
MIT~14.121 \citep{wolitzky2015microeconomic} models a firm choosing between two
production technologies, one with computers and one without, where output
depends on worker skill and acquiring skill carries a cost. The exercise poses
two open questions: first, it asks for sufficient conditions on the two
technologies under which a firm using computers chooses a higher skill level
than a firm without computers; second, it asks whether any weaker condition
suffices when no restrictions (such as convexity or smoothness) are placed on
the cost of skill.

\enlargethispage{\baselineskip}
\input{figures/skill}

Operating without an answer key, $\mathtt{FormalEcon}$ formulated the formal
characterization itself, proved both parts in Lean, and recorded its
system-proposed condition with the status \emph{ours} (Figure~\ref{fig:skill}).
Specifically, the system proposed the standard increasing-differences
condition: raising worker skill increases output by at least as much with
computers as without. First, $\mathtt{FormalEcon}$ proved sufficiency: under
this condition, whenever both technologies admit profit-maximizing skill
levels, the highest optimal skill level with computers is at least as large as
that without computers, holding for every cost function and every set of
available skill levels. Second, it proved necessity: if that comparative-statics
ranking is required to hold across all cost functions and skill sets, then the
increasing-differences condition must hold. The verified answer to the second
question is therefore no, since no strictly weaker condition suffices in
general.

%% file: figures/mathlib.tex
\definecolor{mlInk}{RGB}{44,49,57}
\definecolor{mlEcon}{RGB}{74,134,117}
\definecolor{mlEconSoft}{RGB}{176,214,202}
\begin{figure}[htp]
  \centering
  \begin{minipage}[b]{10.55cm}
    \sffamily\input{figures/mathlib-tiles.pgf}%
  \end{minipage}\hfill
  \begin{tikzpicture}[baseline=0pt, x=1cm, y=1cm, font=\sffamily, text=mlInk,
      para/.style={inner sep=0pt, align=left,
                   execute at begin node={\hyphenpenalty=10000\exhyphenpenalty=10000}},
    ]
    \path (0,0) rectangle (5.65,4.85);
    \node[anchor=north west, inner sep=0pt, font=\sffamily\fontsize{8}{9.6}\selectfont]
      at (0,4.77) {\textbf{The library}\enspace 1,295 definitions};
    \draw[rounded corners=2.5mm, line width=0.5pt, fill=mlEconSoft!22, draw=mlEconSoft]
      (0,0.025) rectangle (5.65,4.205);
    \node[circle, minimum size=8.4mm, inner sep=0pt, fill=mlEconSoft, text=mlEcon!75!black,
          font=\fontsize{10.5}{10.5}\selectfont] at (0.67,3.6) {\faIcon{handshake}};
    \node[font=\sffamily\footnotesize\bfseries, text=mlEcon!85!black, anchor=west,
          align=left, inner sep=0pt] at (1.25,3.6) {Economic notions\\from Mathlib:};
    \node[font=\sffamily\LARGE\bfseries, text=mlEcon, anchor=base west, inner sep=0pt]
      at (0.3,2.56) {none.};
    \node[para, font=\sffamily\fontsize{8.6}{10.4}\selectfont, anchor=north west,
          text width=5.1cm] at (0.3,2.1)
      {Preference relations, utility representations, choice functions, lotteries,
       cost functions and every other economic notion are defined in the library
       itself.};
  \end{tikzpicture}
  \caption{\textbf{Mathematical foundation from Mathlib versus economic
    definitions built in $\mathtt{FormalEcon}$.}
    Left: treemap of the 3,958 Mathlib declarations (2,827 theorems and 1,131
    definitions) reused by our library, where each tile represents an area of
    Mathlib sized by declaration count (\emph{other} aggregates linear algebra,
    group theory, probability, set theory, and ring theory). Right: none of the
    economic primitives come from Mathlib; all 1,295 definitions in the
    $\mathtt{FormalEcon}$ library (preference relations, utility
    representations, choice functions, lotteries, cost functions, and related
    notions) are constructed on top of Mathlib.}
  \label{fig:mathlib}
\end{figure}

%% file: figures/mathlib-tiles.pgf
\begingroup%
\makeatletter%
\begin{pgfpicture}%
\pgfpathrectangle{\pgfpointorigin}{\pgfqpoint{4.153543in}{1.909449in}}%
\pgfusepath{use as bounding box, clip}%
\begin{pgfscope}%
\pgfsetbuttcap%
\pgfsetmiterjoin%
\definecolor{currentfill}{rgb}{1.000000,1.000000,1.000000}%
\pgfsetfillcolor{currentfill}%
\pgfsetlinewidth{0.000000pt}%
\definecolor{currentstroke}{rgb}{1.000000,1.000000,1.000000}%
\pgfsetstrokecolor{currentstroke}%
\pgfsetdash{}{0pt}%
\pgfpathmoveto{\pgfqpoint{0.000000in}{0.000000in}}%
\pgfpathlineto{\pgfqpoint{4.153543in}{0.000000in}}%
\pgfpathlineto{\pgfqpoint{4.153543in}{1.909449in}}%
\pgfpathlineto{\pgfqpoint{0.000000in}{1.909449in}}%
\pgfpathlineto{\pgfqpoint{0.000000in}{0.000000in}}%
\pgfpathclose%
\pgfusepath{fill}%
\end{pgfscope}%
\begin{pgfscope}%
\pgfpathrectangle{\pgfqpoint{0.000000in}{0.000000in}}{\pgfqpoint{4.153543in}{1.909449in}}%
\pgfusepath{clip}%
\pgfsetbuttcap%
\pgfsetmiterjoin%
\definecolor{currentfill}{rgb}{0.596078,0.698039,0.839216}%
\pgfsetfillcolor{currentfill}%
\pgfsetlinewidth{0.000000pt}%
\definecolor{currentstroke}{rgb}{0.000000,0.000000,0.000000}%
\pgfsetstrokecolor{currentstroke}%
\pgfsetdash{}{0pt}%
\pgfpathmoveto{\pgfqpoint{0.045276in}{0.009843in}}%
\pgfpathlineto{\pgfqpoint{0.949560in}{0.009843in}}%
\pgfpathquadraticcurveto{\pgfqpoint{0.984993in}{0.009843in}}{\pgfqpoint{0.984993in}{0.045276in}}%
\pgfpathlineto{\pgfqpoint{0.984993in}{1.620079in}}%
\pgfpathquadraticcurveto{\pgfqpoint{0.984993in}{1.655512in}}{\pgfqpoint{0.949560in}{1.655512in}}%
\pgfpathlineto{\pgfqpoint{0.045276in}{1.655512in}}%
\pgfpathquadraticcurveto{\pgfqpoint{0.009843in}{1.655512in}}{\pgfqpoint{0.009843in}{1.620079in}}%
\pgfpathlineto{\pgfqpoint{0.009843in}{0.045276in}}%
\pgfpathquadraticcurveto{\pgfqpoint{0.009843in}{0.009843in}}{\pgfqpoint{0.045276in}{0.009843in}}%
\pgfpathlineto{\pgfqpoint{0.045276in}{0.009843in}}%
\pgfpathclose%
\pgfusepath{fill}%
\end{pgfscope}%
\begin{pgfscope}%
\pgfpathrectangle{\pgfqpoint{0.000000in}{0.000000in}}{\pgfqpoint{4.153543in}{1.909449in}}%
\pgfusepath{clip}%
\pgfsetbuttcap%
\pgfsetmiterjoin%
\definecolor{currentfill}{rgb}{0.635294,0.729412,0.858824}%
\pgfsetfillcolor{currentfill}%
\pgfsetlinewidth{0.000000pt}%
\definecolor{currentstroke}{rgb}{0.000000,0.000000,0.000000}%
\pgfsetstrokecolor{currentstroke}%
\pgfsetdash{}{0pt}%
\pgfpathmoveto{\pgfqpoint{1.040111in}{0.009843in}}%
\pgfpathlineto{\pgfqpoint{2.217241in}{0.009843in}}%
\pgfpathquadraticcurveto{\pgfqpoint{2.252674in}{0.009843in}}{\pgfqpoint{2.252674in}{0.045276in}}%
\pgfpathlineto{\pgfqpoint{2.252674in}{0.915612in}}%
\pgfpathquadraticcurveto{\pgfqpoint{2.252674in}{0.951045in}}{\pgfqpoint{2.217241in}{0.951045in}}%
\pgfpathlineto{\pgfqpoint{1.040111in}{0.951045in}}%
\pgfpathquadraticcurveto{\pgfqpoint{1.004678in}{0.951045in}}{\pgfqpoint{1.004678in}{0.915612in}}%
\pgfpathlineto{\pgfqpoint{1.004678in}{0.045276in}}%
\pgfpathquadraticcurveto{\pgfqpoint{1.004678in}{0.009843in}}{\pgfqpoint{1.040111in}{0.009843in}}%
\pgfpathlineto{\pgfqpoint{1.040111in}{0.009843in}}%
\pgfpathclose%
\pgfusepath{fill}%
\end{pgfscope}%
\begin{pgfscope}%
\pgfpathrectangle{\pgfqpoint{0.000000in}{0.000000in}}{\pgfqpoint{4.153543in}{1.909449in}}%
\pgfusepath{clip}%
\pgfsetbuttcap%
\pgfsetmiterjoin%
\definecolor{currentfill}{rgb}{0.674510,0.760784,0.874510}%
\pgfsetfillcolor{currentfill}%
\pgfsetlinewidth{0.000000pt}%
\definecolor{currentstroke}{rgb}{0.000000,0.000000,0.000000}%
\pgfsetstrokecolor{currentstroke}%
\pgfsetdash{}{0pt}%
\pgfpathmoveto{\pgfqpoint{1.040111in}{0.970730in}}%
\pgfpathlineto{\pgfqpoint{2.217241in}{0.970730in}}%
\pgfpathquadraticcurveto{\pgfqpoint{2.252674in}{0.970730in}}{\pgfqpoint{2.252674in}{1.006163in}}%
\pgfpathlineto{\pgfqpoint{2.252674in}{1.620079in}}%
\pgfpathquadraticcurveto{\pgfqpoint{2.252674in}{1.655512in}}{\pgfqpoint{2.217241in}{1.655512in}}%
\pgfpathlineto{\pgfqpoint{1.040111in}{1.655512in}}%
\pgfpathquadraticcurveto{\pgfqpoint{1.004678in}{1.655512in}}{\pgfqpoint{1.004678in}{1.620079in}}%
\pgfpathlineto{\pgfqpoint{1.004678in}{1.006163in}}%
\pgfpathquadraticcurveto{\pgfqpoint{1.004678in}{0.970730in}}{\pgfqpoint{1.040111in}{0.970730in}}%
\pgfpathlineto{\pgfqpoint{1.040111in}{0.970730in}}%
\pgfpathclose%
\pgfusepath{fill}%
\end{pgfscope}%
\begin{pgfscope}%
\pgfpathrectangle{\pgfqpoint{0.000000in}{0.000000in}}{\pgfqpoint{4.153543in}{1.909449in}}%
\pgfusepath{clip}%
\pgfsetbuttcap%
\pgfsetmiterjoin%
\definecolor{currentfill}{rgb}{0.713725,0.792157,0.894118}%
\pgfsetfillcolor{currentfill}%
\pgfsetlinewidth{0.000000pt}%
\definecolor{currentstroke}{rgb}{0.000000,0.000000,0.000000}%
\pgfsetstrokecolor{currentstroke}%
\pgfsetdash{}{0pt}%
\pgfpathmoveto{\pgfqpoint{2.307792in}{0.009843in}}%
\pgfpathlineto{\pgfqpoint{3.259299in}{0.009843in}}%
\pgfpathquadraticcurveto{\pgfqpoint{3.294732in}{0.009843in}}{\pgfqpoint{3.294732in}{0.045276in}}%
\pgfpathlineto{\pgfqpoint{3.294732in}{0.805011in}}%
\pgfpathquadraticcurveto{\pgfqpoint{3.294732in}{0.840444in}}{\pgfqpoint{3.259299in}{0.840444in}}%
\pgfpathlineto{\pgfqpoint{2.307792in}{0.840444in}}%
\pgfpathquadraticcurveto{\pgfqpoint{2.272359in}{0.840444in}}{\pgfqpoint{2.272359in}{0.805011in}}%
\pgfpathlineto{\pgfqpoint{2.272359in}{0.045276in}}%
\pgfpathquadraticcurveto{\pgfqpoint{2.272359in}{0.009843in}}{\pgfqpoint{2.307792in}{0.009843in}}%
\pgfpathlineto{\pgfqpoint{2.307792in}{0.009843in}}%
\pgfpathclose%
\pgfusepath{fill}%
\end{pgfscope}%
\begin{pgfscope}%
\pgfpathrectangle{\pgfqpoint{0.000000in}{0.000000in}}{\pgfqpoint{4.153543in}{1.909449in}}%
\pgfusepath{clip}%
\pgfsetbuttcap%
\pgfsetmiterjoin%
\definecolor{currentfill}{rgb}{0.752941,0.819608,0.909804}%
\pgfsetfillcolor{currentfill}%
\pgfsetlinewidth{0.000000pt}%
\definecolor{currentstroke}{rgb}{0.000000,0.000000,0.000000}%
\pgfsetstrokecolor{currentstroke}%
\pgfsetdash{}{0pt}%
\pgfpathmoveto{\pgfqpoint{2.307792in}{0.860129in}}%
\pgfpathlineto{\pgfqpoint{3.259299in}{0.860129in}}%
\pgfpathquadraticcurveto{\pgfqpoint{3.294732in}{0.860129in}}{\pgfqpoint{3.294732in}{0.895562in}}%
\pgfpathlineto{\pgfqpoint{3.294732in}{1.620079in}}%
\pgfpathquadraticcurveto{\pgfqpoint{3.294732in}{1.655512in}}{\pgfqpoint{3.259299in}{1.655512in}}%
\pgfpathlineto{\pgfqpoint{2.307792in}{1.655512in}}%
\pgfpathquadraticcurveto{\pgfqpoint{2.272359in}{1.655512in}}{\pgfqpoint{2.272359in}{1.620079in}}%
\pgfpathlineto{\pgfqpoint{2.272359in}{0.895562in}}%
\pgfpathquadraticcurveto{\pgfqpoint{2.272359in}{0.860129in}}{\pgfqpoint{2.307792in}{0.860129in}}%
\pgfpathlineto{\pgfqpoint{2.307792in}{0.860129in}}%
\pgfpathclose%
\pgfusepath{fill}%
\end{pgfscope}%
\begin{pgfscope}%
\pgfpathrectangle{\pgfqpoint{0.000000in}{0.000000in}}{\pgfqpoint{4.153543in}{1.909449in}}%
\pgfusepath{clip}%
\pgfsetbuttcap%
\pgfsetmiterjoin%
\definecolor{currentfill}{rgb}{0.792157,0.850980,0.925490}%
\pgfsetfillcolor{currentfill}%
\pgfsetlinewidth{0.000000pt}%
\definecolor{currentstroke}{rgb}{0.000000,0.000000,0.000000}%
\pgfsetstrokecolor{currentstroke}%
\pgfsetdash{}{0pt}%
\pgfpathmoveto{\pgfqpoint{3.349851in}{0.009843in}}%
\pgfpathlineto{\pgfqpoint{4.108268in}{0.009843in}}%
\pgfpathquadraticcurveto{\pgfqpoint{4.143701in}{0.009843in}}{\pgfqpoint{4.143701in}{0.045276in}}%
\pgfpathlineto{\pgfqpoint{4.143701in}{0.794606in}}%
\pgfpathquadraticcurveto{\pgfqpoint{4.143701in}{0.830040in}}{\pgfqpoint{4.108268in}{0.830040in}}%
\pgfpathlineto{\pgfqpoint{3.349851in}{0.830040in}}%
\pgfpathquadraticcurveto{\pgfqpoint{3.314418in}{0.830040in}}{\pgfqpoint{3.314418in}{0.794606in}}%
\pgfpathlineto{\pgfqpoint{3.314418in}{0.045276in}}%
\pgfpathquadraticcurveto{\pgfqpoint{3.314418in}{0.009843in}}{\pgfqpoint{3.349851in}{0.009843in}}%
\pgfpathlineto{\pgfqpoint{3.349851in}{0.009843in}}%
\pgfpathclose%
\pgfusepath{fill}%
\end{pgfscope}%
\begin{pgfscope}%
\pgfpathrectangle{\pgfqpoint{0.000000in}{0.000000in}}{\pgfqpoint{4.153543in}{1.909449in}}%
\pgfusepath{clip}%
\pgfsetbuttcap%
\pgfsetmiterjoin%
\definecolor{currentfill}{rgb}{0.831373,0.847059,0.874510}%
\pgfsetfillcolor{currentfill}%
\pgfsetlinewidth{0.000000pt}%
\definecolor{currentstroke}{rgb}{0.000000,0.000000,0.000000}%
\pgfsetstrokecolor{currentstroke}%
\pgfsetdash{}{0pt}%
\pgfpathmoveto{\pgfqpoint{3.349851in}{0.849725in}}%
\pgfpathlineto{\pgfqpoint{4.108268in}{0.849725in}}%
\pgfpathquadraticcurveto{\pgfqpoint{4.143701in}{0.849725in}}{\pgfqpoint{4.143701in}{0.885158in}}%
\pgfpathlineto{\pgfqpoint{4.143701in}{1.247484in}}%
\pgfpathquadraticcurveto{\pgfqpoint{4.143701in}{1.282917in}}{\pgfqpoint{4.108268in}{1.282917in}}%
\pgfpathlineto{\pgfqpoint{3.349851in}{1.282917in}}%
\pgfpathquadraticcurveto{\pgfqpoint{3.314418in}{1.282917in}}{\pgfqpoint{3.314418in}{1.247484in}}%
\pgfpathlineto{\pgfqpoint{3.314418in}{0.885158in}}%
\pgfpathquadraticcurveto{\pgfqpoint{3.314418in}{0.849725in}}{\pgfqpoint{3.349851in}{0.849725in}}%
\pgfpathlineto{\pgfqpoint{3.349851in}{0.849725in}}%
\pgfpathclose%
\pgfusepath{fill}%
\end{pgfscope}%
\begin{pgfscope}%
\pgfpathrectangle{\pgfqpoint{0.000000in}{0.000000in}}{\pgfqpoint{4.153543in}{1.909449in}}%
\pgfusepath{clip}%
\pgfsetbuttcap%
\pgfsetmiterjoin%
\definecolor{currentfill}{rgb}{0.898039,0.925490,0.964706}%
\pgfsetfillcolor{currentfill}%
\pgfsetlinewidth{0.000000pt}%
\definecolor{currentstroke}{rgb}{0.000000,0.000000,0.000000}%
\pgfsetstrokecolor{currentstroke}%
\pgfsetdash{}{0pt}%
\pgfpathmoveto{\pgfqpoint{3.349851in}{1.302602in}}%
\pgfpathlineto{\pgfqpoint{3.728343in}{1.302602in}}%
\pgfpathquadraticcurveto{\pgfqpoint{3.763776in}{1.302602in}}{\pgfqpoint{3.763776in}{1.338035in}}%
\pgfpathlineto{\pgfqpoint{3.763776in}{1.620079in}}%
\pgfpathquadraticcurveto{\pgfqpoint{3.763776in}{1.655512in}}{\pgfqpoint{3.728343in}{1.655512in}}%
\pgfpathlineto{\pgfqpoint{3.349851in}{1.655512in}}%
\pgfpathquadraticcurveto{\pgfqpoint{3.314418in}{1.655512in}}{\pgfqpoint{3.314418in}{1.620079in}}%
\pgfpathlineto{\pgfqpoint{3.314418in}{1.338035in}}%
\pgfpathquadraticcurveto{\pgfqpoint{3.314418in}{1.302602in}}{\pgfqpoint{3.349851in}{1.302602in}}%
\pgfpathlineto{\pgfqpoint{3.349851in}{1.302602in}}%
\pgfpathclose%
\pgfusepath{fill}%
\end{pgfscope}%
\begin{pgfscope}%
\pgfpathrectangle{\pgfqpoint{0.000000in}{0.000000in}}{\pgfqpoint{4.153543in}{1.909449in}}%
\pgfusepath{clip}%
\pgfsetbuttcap%
\pgfsetmiterjoin%
\definecolor{currentfill}{rgb}{0.898039,0.925490,0.964706}%
\pgfsetfillcolor{currentfill}%
\pgfsetlinewidth{0.000000pt}%
\definecolor{currentstroke}{rgb}{0.000000,0.000000,0.000000}%
\pgfsetstrokecolor{currentstroke}%
\pgfsetdash{}{0pt}%
\pgfpathmoveto{\pgfqpoint{3.818894in}{1.302602in}}%
\pgfpathlineto{\pgfqpoint{4.108268in}{1.302602in}}%
\pgfpathquadraticcurveto{\pgfqpoint{4.143701in}{1.302602in}}{\pgfqpoint{4.143701in}{1.338035in}}%
\pgfpathlineto{\pgfqpoint{4.143701in}{1.620079in}}%
\pgfpathquadraticcurveto{\pgfqpoint{4.143701in}{1.655512in}}{\pgfqpoint{4.108268in}{1.655512in}}%
\pgfpathlineto{\pgfqpoint{3.818894in}{1.655512in}}%
\pgfpathquadraticcurveto{\pgfqpoint{3.783461in}{1.655512in}}{\pgfqpoint{3.783461in}{1.620079in}}%
\pgfpathlineto{\pgfqpoint{3.783461in}{1.338035in}}%
\pgfpathquadraticcurveto{\pgfqpoint{3.783461in}{1.302602in}}{\pgfqpoint{3.818894in}{1.302602in}}%
\pgfpathlineto{\pgfqpoint{3.818894in}{1.302602in}}%
\pgfpathclose%
\pgfusepath{fill}%
\end{pgfscope}%
\begin{pgfscope}%
\definecolor{textcolor}{rgb}{0.172549,0.192157,0.223529}%
\pgfsetstrokecolor{textcolor}%
\pgfsetfillcolor{textcolor}%
\pgftext[x=0.000000in,y=1.877953in,left,top]{\color{textcolor}{\sffamily\fontsize{8.000000}{9.600000}\selectfont\catcode`\^=\active\def^{\ifmmode\sp\else\^{}\fi}\catcode`\%=\active\def
\end{pgfscope}%
\begin{pgfscope}%
\definecolor{textcolor}{rgb}{0.172549,0.192157,0.223529}%
\pgfsetstrokecolor{textcolor}%
\pgfsetfillcolor{textcolor}%
\pgftext[x=0.072835in,y=1.592520in,left,top]{\color{textcolor}{\sffamily\fontsize{8.000000}{9.600000}\selectfont\catcode`\^=\active\def^{\ifmmode\sp\else\^{}\fi}\catcode`\%=\active\def
\end{pgfscope}%
\begin{pgfscope}%
\pgfsetfillopacity{0.850000}%
\pgfsetstrokeopacity{0.850000}%
\definecolor{textcolor}{rgb}{0.172549,0.192157,0.223529}%
\pgfsetstrokecolor{textcolor}%
\pgfsetfillcolor{textcolor}%
\pgftext[x=0.072835in,y=1.442913in,left,top]{\color{textcolor}{\sffamily\fontsize{6.500000}{7.800000}\selectfont\catcode`\^=\active\def^{\ifmmode\sp\else\^{}\fi}\catcode`\%=\active\def
\end{pgfscope}%
\begin{pgfscope}%
\definecolor{textcolor}{rgb}{0.172549,0.192157,0.223529}%
\pgfsetstrokecolor{textcolor}%
\pgfsetfillcolor{textcolor}%
\pgftext[x=0.072835in,y=0.060236in,left,bottom]{\color{textcolor}{\sffamily\fontsize{14.000000}{16.800000}\selectfont\catcode`\^=\active\def^{\ifmmode\sp\else\^{}\fi}\catcode`\%=\active\def
\end{pgfscope}%
\begin{pgfscope}%
\definecolor{textcolor}{rgb}{0.172549,0.192157,0.223529}%
\pgfsetstrokecolor{textcolor}%
\pgfsetfillcolor{textcolor}%
\pgftext[x=1.067670in,y=0.888053in,left,top]{\color{textcolor}{\sffamily\fontsize{8.000000}{9.600000}\selectfont\catcode`\^=\active\def^{\ifmmode\sp\else\^{}\fi}\catcode`\%=\active\def
\end{pgfscope}%
\begin{pgfscope}%
\definecolor{textcolor}{rgb}{0.172549,0.192157,0.223529}%
\pgfsetstrokecolor{textcolor}%
\pgfsetfillcolor{textcolor}%
\pgftext[x=1.067670in,y=0.060236in,left,bottom]{\color{textcolor}{\sffamily\fontsize{14.000000}{16.800000}\selectfont\catcode`\^=\active\def^{\ifmmode\sp\else\^{}\fi}\catcode`\%=\active\def
\end{pgfscope}%
\begin{pgfscope}%
\definecolor{textcolor}{rgb}{0.172549,0.192157,0.223529}%
\pgfsetstrokecolor{textcolor}%
\pgfsetfillcolor{textcolor}%
\pgftext[x=1.067670in,y=1.592520in,left,top]{\color{textcolor}{\sffamily\fontsize{8.000000}{9.600000}\selectfont\catcode`\^=\active\def^{\ifmmode\sp\else\^{}\fi}\catcode`\%=\active\def
\end{pgfscope}%
\begin{pgfscope}%
\pgfsetfillopacity{0.850000}%
\pgfsetstrokeopacity{0.850000}%
\definecolor{textcolor}{rgb}{0.172549,0.192157,0.223529}%
\pgfsetstrokecolor{textcolor}%
\pgfsetfillcolor{textcolor}%
\pgftext[x=1.067670in,y=1.442913in,left,top]{\color{textcolor}{\sffamily\fontsize{6.500000}{7.800000}\selectfont\catcode`\^=\active\def^{\ifmmode\sp\else\^{}\fi}\catcode`\%=\active\def
\end{pgfscope}%
\begin{pgfscope}%
\definecolor{textcolor}{rgb}{0.172549,0.192157,0.223529}%
\pgfsetstrokecolor{textcolor}%
\pgfsetfillcolor{textcolor}%
\pgftext[x=1.067670in,y=1.021124in,left,bottom]{\color{textcolor}{\sffamily\fontsize{14.000000}{16.800000}\selectfont\catcode`\^=\active\def^{\ifmmode\sp\else\^{}\fi}\catcode`\%=\active\def
\end{pgfscope}%
\begin{pgfscope}%
\definecolor{textcolor}{rgb}{0.172549,0.192157,0.223529}%
\pgfsetstrokecolor{textcolor}%
\pgfsetfillcolor{textcolor}%
\pgftext[x=2.335351in,y=0.777452in,left,top]{\color{textcolor}{\sffamily\fontsize{8.000000}{9.600000}\selectfont\catcode`\^=\active\def^{\ifmmode\sp\else\^{}\fi}\catcode`\%=\active\def
\end{pgfscope}%
\begin{pgfscope}%
\pgfsetfillopacity{0.850000}%
\pgfsetstrokeopacity{0.850000}%
\definecolor{textcolor}{rgb}{0.172549,0.192157,0.223529}%
\pgfsetstrokecolor{textcolor}%
\pgfsetfillcolor{textcolor}%
\pgftext[x=2.335351in,y=0.627846in,left,top]{\color{textcolor}{\sffamily\fontsize{6.500000}{7.800000}\selectfont\catcode`\^=\active\def^{\ifmmode\sp\else\^{}\fi}\catcode`\%=\active\def
\end{pgfscope}%
\begin{pgfscope}%
\definecolor{textcolor}{rgb}{0.172549,0.192157,0.223529}%
\pgfsetstrokecolor{textcolor}%
\pgfsetfillcolor{textcolor}%
\pgftext[x=2.335351in,y=0.060236in,left,bottom]{\color{textcolor}{\sffamily\fontsize{14.000000}{16.800000}\selectfont\catcode`\^=\active\def^{\ifmmode\sp\else\^{}\fi}\catcode`\%=\active\def
\end{pgfscope}%
\begin{pgfscope}%
\definecolor{textcolor}{rgb}{0.172549,0.192157,0.223529}%
\pgfsetstrokecolor{textcolor}%
\pgfsetfillcolor{textcolor}%
\pgftext[x=2.335351in,y=1.592520in,left,top]{\color{textcolor}{\sffamily\fontsize{8.000000}{9.600000}\selectfont\catcode`\^=\active\def^{\ifmmode\sp\else\^{}\fi}\catcode`\%=\active\def
\end{pgfscope}%
\begin{pgfscope}%
\definecolor{textcolor}{rgb}{0.172549,0.192157,0.223529}%
\pgfsetstrokecolor{textcolor}%
\pgfsetfillcolor{textcolor}%
\pgftext[x=2.335351in,y=0.910523in,left,bottom]{\color{textcolor}{\sffamily\fontsize{14.000000}{16.800000}\selectfont\catcode`\^=\active\def^{\ifmmode\sp\else\^{}\fi}\catcode`\%=\active\def
\end{pgfscope}%
\begin{pgfscope}%
\definecolor{textcolor}{rgb}{0.172549,0.192157,0.223529}%
\pgfsetstrokecolor{textcolor}%
\pgfsetfillcolor{textcolor}%
\pgftext[x=3.377410in,y=0.767047in,left,top]{\color{textcolor}{\sffamily\fontsize{8.000000}{9.600000}\selectfont\catcode`\^=\active\def^{\ifmmode\sp\else\^{}\fi}\catcode`\%=\active\def
\end{pgfscope}%
\begin{pgfscope}%
\pgfsetfillopacity{0.850000}%
\pgfsetstrokeopacity{0.850000}%
\definecolor{textcolor}{rgb}{0.172549,0.192157,0.223529}%
\pgfsetstrokecolor{textcolor}%
\pgfsetfillcolor{textcolor}%
\pgftext[x=3.377410in,y=0.475709in,left,top]{\color{textcolor}{\sffamily\fontsize{6.500000}{7.800000}\selectfont\catcode`\^=\active\def^{\ifmmode\sp\else\^{}\fi}\catcode`\%=\active\def
\end{pgfscope}%
\begin{pgfscope}%
\definecolor{textcolor}{rgb}{0.172549,0.192157,0.223529}%
\pgfsetstrokecolor{textcolor}%
\pgfsetfillcolor{textcolor}%
\pgftext[x=3.377410in,y=0.060236in,left,bottom]{\color{textcolor}{\sffamily\fontsize{14.000000}{16.800000}\selectfont\catcode`\^=\active\def^{\ifmmode\sp\else\^{}\fi}\catcode`\%=\active\def
\end{pgfscope}%
\begin{pgfscope}%
\definecolor{textcolor}{rgb}{0.172549,0.192157,0.223529}%
\pgfsetstrokecolor{textcolor}%
\pgfsetfillcolor{textcolor}%
\pgftext[x=3.729059in,y=1.066321in,,]{\color{textcolor}{\sffamily\fontsize{7.000000}{8.400000}\selectfont\catcode`\^=\active\def^{\ifmmode\sp\else\^{}\fi}\catcode`\%=\active\def
\end{pgfscope}%
\begin{pgfscope}%
\definecolor{textcolor}{rgb}{0.172549,0.192157,0.223529}%
\pgfsetstrokecolor{textcolor}%
\pgfsetfillcolor{textcolor}%
\pgftext[x=3.539097in,y=1.479057in,,]{\color{textcolor}{\sffamily\fontsize{6.500000}{7.800000}\selectfont\catcode`\^=\active\def^{\ifmmode\sp\else\^{}\fi}\catcode`\%=\active\def
\end{pgfscope}%
\begin{pgfscope}%
\definecolor{textcolor}{rgb}{0.172549,0.192157,0.223529}%
\pgfsetstrokecolor{textcolor}%
\pgfsetfillcolor{textcolor}%
\pgftext[x=3.963581in,y=1.479057in,,]{\color{textcolor}{\sffamily\fontsize{6.500000}{7.800000}\selectfont\catcode`\^=\active\def^{\ifmmode\sp\else\^{}\fi}\catcode`\%=\active\def
\end{pgfscope}%
\end{pgfpicture}%
\makeatother%
\endgroup%

%% file: figures/debreu.tex
\begin{figure}[htp]
  \centering
  \begin{exhibit}
  \begin{exhbook}{Lecture~2,\\pp.~18 and~19}
  \exhQuote{Proposition (Debreu).} ``Let $\succsim$ be a continuous preference
  relation on $X$, which is a convex subset of $\mathbb{R}^n$. Then $\succsim$
  has a continuous utility representation.''

  \exhQuote{Lemma 2.} ``Let $Y$ be \exhPrinted{dense in $X$}. Then, for every
  $x, y \in X$, if $x \succ y$ there exists $z \in Y$ such that $x \succ z \succ y$.''

  \exhQuote{Lemma 3 and its proof.} ``Let $E$ be the set of $\succsim$-maxima and
  $\succsim$-minima in $X$. Let $Y$ be a countable \exhUsed[dense]{dense set in $X - E$}.
  \ldots{} it follows from Lemma 2 that the set $Y$ is infinite.''
  \end{exhbook}
  \begin{exhlean}{Lemma 2}
\begin{lstlisting}[style=exhibit]
variable {n : ℕ} {X : Set (EuclideanSpace ℝ (Fin n))}

theorem debreu_lemma2_exists_strict_between_dense (w : WeakPreference ↥X)
    (hconn : IsPreconnected X) (hcont : w.Continuous)
    (E : Set ↥X) (hE : E = {a | (∀ b, w.rel b a) ∨ (∀ b, w.rel a b)})
    (Y : Set ↥X) (*\exhBinder[hyd]{(hYd : Eᶜ ⊆ closure Y)}*)
    (x y : ↥X) (hxy : w.Strict x y) :
    ∃ z ∈ Y, w.Strict x z ∧ w.Strict z y
\end{lstlisting}
  \end{exhlean}
  \begin{exhlean}{the theorem}
\begin{lstlisting}[style=exhibit]
theorem exists_continuous_representation_of_continuous_of_convex
    (w : WeakPreference ↥X) (hconv : Convex ℝ X) (hcont : w.Continuous) :
    ∃ U : ↥X → ℝ, Represents w U ∧ Continuous U
\end{lstlisting}
  \end{exhlean}
  \exhConnect{dense}{hyd}
  \end{exhibit}
  \caption{\textbf{Proof repair without altering the theorem: Debreu's
    representation theorem \citep[Lecture~2, pp.~18--19]{rubinstein2012lecture}.}
    Top: excerpts from the textbook's theorem, Lemma~2, and Lemma~3. In the
    printed proof, Lemma~2 assumes a set $Y$ dense in all of $X$, yet Lemma~3
    applies it to a countable set dense only in $X - E$, where $E$ is the set
    of best and worst elements (which can contain open regions under satiation).
    Bottom: $\mathtt{FormalEcon}$ proved Lemma~2 under the weaker density
    hypothesis \texttt{hYd} ($X \setminus E \subseteq \overline{Y}$, linked by
    the arrow) over any connected set $X$ (\texttt{IsPreconnected}), allowing
    Debreu's representation theorem to be proved verbatim with no added
    assumptions.}
  \label{fig:debreu}
\end{figure}

%% file: figures/two-definitions.tex
\begin{figure}[htp]
  \centering
  \begin{exhibit}
  \begin{exhbook}{Lecture~4, p.~54}
  \exhQuote{Definition.} ``A preference relation $\succsim$ on $X$ is
  $\Lambda$-\emph{convex} if \ldots{} for every $y \in X$ there is
  ${\trianglerighteq} \in \Lambda$ such that
  $\{x \mid x \succ y\} \subseteq \{x \mid x \triangleright y\}$.''

  \exhQuote{With {\boldmath$\Lambda = \Psi$}.}\\
  At every bundle $b$
  \exhPrinted{there is one vector $v \neq 0$} with $v \cdot x > v \cdot b$
  for every $x \succ b$.
  \end{exhbook}
  \begin{exhpaper}{Richter and Rubinstein (2019), p.~1170}
  \exhQuote{Definition 1.} ``\ldots{} for every $a, b \in X$, the following
  condition holds: If for every ${\geq_k} \in \Lambda$, there is a $y_k$, such
  that $b \geq_k y_k$ and $y_k \succsim a$, then $b \succsim a$.''

  \exhQuote{With {\boldmath$\Lambda = \Psi$}, in contrapositive form.}\\
  At every bundle $b$, \exhPrinted{for every $a \succ b$ there is a vector $v \neq 0$}
  with $v \cdot x > v \cdot b$ for every $x \succsim a$.
  \end{exhpaper}
  \begin{exhexample}{$u(x) = x_2 + \sqrt{x_1}$\\$b = (0,1)$}
  \centering
  \begin{tikzpicture}[x=5cm, y=2.05cm, line cap=round,
      tag/.style={inner sep=1.5pt, text=exhInk},
      a label/.style={anchor=north west, inner sep=1pt, xshift=1.5pt, yshift=-3.5pt}]
    \draw[exhMuted, line width=0.45pt] (1.45,0) -- (0,0) -- (0,1);
    \foreach \c in {2, 1.5, 1.25}
      \draw[exhMuted, line width=0.45pt]
        plot[domain=0:1.20416, samples=120] ({\x*\x}, {\c-\x});
    \draw[exhLean, line width=0.75pt] (0,1.375) -- (1.375,0);
    \draw[exhLean, line width=0.75pt] (0,1.1875) -- (0.59375,0);
    \draw[exhLean, line width=0.75pt] (0,1.09375) -- (0.2734375,0);
    \draw[exhInk, line width=1.1pt] plot[domain=0:1, samples=120] ({\x*\x}, {1-\x});
    \draw[exhInk, line width=0.6pt, dash pattern=on 2.2pt off 1.6pt] (0,1) -- (0,2.3);
    \node[tag, anchor=west] at (0.015,2.2) {$v = (1,0)$};
    \node[tag, anchor=west, text=exhMuted] at (1.46,0) {$x_1$};
    \node[tag, anchor=south, text=exhMuted] at (0,2.31) {$x_2$};
    \fill[exhInk] (0,1) circle (1.9pt);
    \node[tag, anchor=east, inner sep=3pt] at (0,1) {$b$};
    \fill[exhInk] (0,2) circle (1.9pt);
    \node[tag, anchor=east, inner sep=3pt] at (0,2) {$(0,2)$};
    \fill[exhInk] (0.36,1.4) circle (1.4pt);
    \node[tag, a label] at (0.36,1.4) {$a_1$};
    \fill[exhInk] (0.36,0.9) circle (1.4pt);
    \node[tag, a label] at (0.36,0.9) {$a_2$};
    \fill[exhInk] (0.36,0.65) circle (1.4pt);
    \node[tag, a label] at (0.36,0.65) {$a_3$};
  \end{tikzpicture}\par
  \end{exhexample}
  \end{exhibit}
  \caption{\textbf{Why two definitions of $\Psi$-convexity yield different
    outcomes: one separating vector for all strictly preferred bundles versus
    one per bundle.}
    Top and middle panels compare the definitions of $\Psi$-convexity in
    \citet[Lecture~4, p.~54]{rubinstein2012lecture} (where $\triangleright$ is
    read as strict inequality, following its proof on p.~56) and
    \citet[p.~1170]{richter2019convex}. Bottom panel: the Lean-verified
    counterexample with utility $u(x)=x_2+\sqrt{x_1}$ at the boundary bundle
    $b=(0,1)$. Under the paper's definition, each strictly preferred bundle
    $a_i$ has its own separating line (blue) separating $b$ from bundles at
    least as good as $a_i$. As $a_i$ approaches $b$'s indifference curve
    (black), those lines rotate toward the vertical axis $v=(1,0)$ (dashed),
    which passes through the strictly preferred bundle $(0,2)$; hence no single
    nonzero vector strictly separates $b$ from all strictly preferred bundles,
    as the textbook's definition requires.}
  \label{fig:two-definitions}
\end{figure}

%% file: figures/claim-in-library.tex
\begin{figure}[htp]
  \centering
  \begin{exhibit}
  \begin{exhbook}{Lecture~4, p.~56}
  \exhQuote{Claim.} ``Let $\succsim$ be a continuous preference relation on
  $X = \mathbb{R}^K_+$. The preferences are convex by the standard definition
  if and only if they are $\Psi$-convex.''
  \end{exhbook}
  \begin{exhlean}{the Claim as printed}
\begin{lstlisting}[style=exhibit]
theorem isConvex1_iff_psiConvex_book {K : ℕ}
    (w : WeakPreference ↥(nonnegOrthant K))
    (hcont : w.IsContinuous) : w.IsConvex1 ↔ w.IsLambdaConvex (Psi K) := by
  sorry
\end{lstlisting}
  \end{exhlean}
  \begin{exhlean}{one direction, proved}
\begin{lstlisting}[style=exhibit]
theorem psiConvex_imp_isConvex1 {K : ℕ}
    (w : WeakPreference ↥(nonnegOrthant K)) :
    w.IsLambdaConvex (Psi K) → w.IsConvex1
\end{lstlisting}
  \end{exhlean}
  \begin{exhlean}{the counterexample}
\begin{lstlisting}[style=exhibit]
theorem isConvex1_psiConvex_forward_is_false :
    ¬ (∀ (K : ℕ), 0 < K → ∀ (w : WeakPreference ↥(nonnegOrthant K)),
        w.IsContinuous → w.IsStronglyMonotone → w.IsConvex1 →
          w.IsLambdaConvex (Psi K))
\end{lstlisting}
  \end{exhlean}
  \begin{exhlean}{the companion statement}
\begin{lstlisting}[style=exhibit]
theorem exists_isCriticalOrderingAt_psi_of_interior {K : ℕ} (*\exhAdded{(hK : 0 < K)}*)
    (w : WeakPreference ↥(nonnegOrthant K))
    (hcont : w.IsContinuous) (hconv : w.IsConvex1)
    (y : ↥(nonnegOrthant K)) (*\exhAdded{(hy : ∀ k, 0 < y.val k)}*) :
    ∃ r, w.IsCriticalOrderingAt (Psi K) r y
\end{lstlisting}
  \end{exhlean}
  \begin{exhrecord}{of the companion statement,\\five of its 8~rows}
  \renewcommand{\arraystretch}{1.06}%
  \setlength{\tabcolsep}{0pt}%
  \arrayrulecolor{exhMuted!55}%
  \begin{tabularx}{\linewidth}{>{\raggedright\arraybackslash}X
      >{\hspace{12pt}}l >{\hspace{12pt}}l}
    \textcolor{exhMuted}{\textbf{Source}} & \textcolor{exhMuted}{\textbf{Lean}} &
      \textcolor{exhMuted}{\textbf{Status}} \\
    \specialrule{0.4pt}{1.2pt}{1.2pt}
    \rowcolor{exhAddedBack}
    (not in the source) & \textcolor{exhAddedInk}{\texttt{\bfseries hK}} & shown needed \\
    \specialrule{0.2pt}{1.2pt}{1.2pt}
    ``continuous'' & \texttt{hcont} & as printed \\
    \specialrule{0.2pt}{1.2pt}{1.2pt}
    ``convex by the standard definition'' & \texttt{hconv} & as printed \\
    \specialrule{0.2pt}{1.2pt}{1.2pt}
    \rowcolor{exhAddedBack}
    (not in the source) & \textcolor{exhAddedInk}{\texttt{\bfseries hy}} & shown needed \\
    \specialrule{0.2pt}{1.2pt}{1.2pt}
    ``there exists ${\geq_v} \in \Psi$ \ldots{} $\geq_v$ is a critical ordering at $y$''
      & \texttt{∃ r, …} & as printed \\
  \end{tabularx}\par
  \end{exhrecord}
  \end{exhibit}
  \caption{\textbf{How $\mathtt{FormalEcon}$ records a refuted claim alongside
    its counterexample and proved companion statement \citep[Lecture~4,
    p.~56]{rubinstein2012lecture}.}
    Top to bottom: the textbook's printed Claim; the untouched Lean statement
    kept with \texttt{sorry}; the proved implication from $\Psi$-convexity to
    standard convexity; the Lean-verified counterexample refuting the converse
    under the recorded interpretation (even for strongly monotone preferences);
    the proved companion statement establishing the converse at every interior
    bundle by adding two red hypotheses, \texttt{hK} (at least one good, $K>0$)
    and \texttt{hy} (positive quantity of every good); and five of the eight
    assumption-record rows marking both added conditions as \emph{shown
    needed}.}
  \label{fig:claim-in-library}
\end{figure}

%% file: figures/persuasion.tex
\begin{figure}[htp]
  \centering
  \begin{exhibit}
  \begin{exhpaper}{Kamenica and Gentzkow (2011),\\pp.~2596 and~2597}
  \exhQuote{The concave closure.} ``Let $V$ be the \emph{concave closure} of $\hat{v}$:
  $V(\mu) \equiv \sup \{z \mid (\mu, z) \in co(\hat{v})\}$, where $co(\hat{v})$
  denotes the convex hull of the graph of $\hat{v}$.''

  \exhQuote{Corollary 2.} ``The value of \exhUsed{an optimal signal} is $V(\mu_0)$. Sender
  benefits from persuasion if and only if $V(\mu_0) > \hat{v}(\mu_0)$.''
  \end{exhpaper}
  \begin{exhlean}{the concave closure}
\begin{lstlisting}[style=exhibit]
variable {A Ω : Type*} [TopologicalSpace A] [CompactSpace A] [Fintype Ω]
variable {E : Environment A Ω}

noncomputable def concaveClosure (ahat : E.EquilibriumActionRule)
    (μ : stdSimplex ℝ Ω) : ℝ :=
  sSup {z : ℝ | ((μ : Ω → ℝ), z) ∈ convexHull ℝ
    (Set.range fun ν : stdSimplex ℝ Ω =>
      ((ν : Ω → ℝ), ahat.senderUtilityAtBelief ν))}
\end{lstlisting}
  \end{exhlean}
  \begin{exhlean}{Corollary 2}
\begin{lstlisting}[style=exhibit]
theorem value_eq_concaveClosure_of_isOptimal
    (ahat : E.EquilibriumActionRule) (π : Signal Ω) (*\exhBinder{(hπ : ahat.IsOptimal π)}*) :
    ahat.value π = ahat.concaveClosure μ₀

theorem benefitsFromPersuasion_iff_concaveClosure_gt
    (ahat : E.EquilibriumActionRule) :
    BenefitsFromPersuasion ahat ↔
      ahat.concaveClosure μ₀ > ahat.senderUtilityAtBelief μ₀
\end{lstlisting}
  \end{exhlean}
  \end{exhibit}
  \caption{\textbf{End-to-end formalization of a modern research paper directly
    on Mathlib: concave closure and Corollary~2 of
    \citet[pp.~2596--2597]{kamenica2011bayesian}.}
    $\mathtt{FormalEcon}$ formalized all 18 definitions and proved all 14
    results of \citet{kamenica2011bayesian} without reusing any textbook
    definitions; every row in the assumption record for Corollary~2 and its
    definitions carries the status \emph{as printed}. Here $\hat{v}(\mu)$
    (\texttt{senderUtilityAtBelief}) is the sender's expected utility at belief
    $\mu$, $\mu_0$ is the prior, the concave closure is expressed via Mathlib's
    \texttt{sSup} and \texttt{convexHull}, and \texttt{hπ} renders ``an optimal
    signal'' (universe annotations omitted).}
  \label{fig:persuasion}
\end{figure}

%% file: figures/skill.tex
\begin{figure}[htp]
  \centering
  \begin{exhibit}
  \begin{exhbook}[Problem set]{MIT 14.121,\\Problem Set~6, p.~1}
  \exhQuote{Question 3.} ``\ldots{} If the firm chooses the computer technology its
  production function is $G(s)$, while the production function is $H(s)$ if it
  uses the old-fashioned technology. The total cost of skill is $c(s)$ on the
  market.''

  \exhQuote{(a)} ``What are sufficient conditions on $G$ and $H$ to ensure that
  profit-maximizing firms who use the computer-driven technology buy more skill
  than firms who use the old-fashioned technology? If we wish the result to hold
  without any structure on $c(s)$, is there a weaker condition which will do? \ldots{}''
  \end{exhbook}
  \begin{exhlean}{the system's condition}
\begin{lstlisting}[style=exhibit]
def HasIncreasingDifferencesInSkill (G : ℝ → ℝ) (H : ℝ → ℝ) : Prop :=
  (*\exhAdded{∀ s s\textquotesingle{} : ℝ, s ≤ s\textquotesingle{} → H s\textquotesingle{} - H s ≤ G s\textquotesingle{} - G s}*)
\end{lstlisting}
  \end{exhlean}
  \begin{exhlean}{sufficient at every cost}
\begin{lstlisting}[style=exhibit]
theorem greatest_maximizer_le_of_hasIncreasingDifferencesInSkill
    (G : ℝ → ℝ) (H : ℝ → ℝ) (c : ℝ → ℝ) :
    HasIncreasingDifferencesInSkill G H →
      ∀ (S : Set ℝ) (s s' : ℝ),
        IsGreatest {x | x ∈ S ∧ IsMaxOn (fun x => H x - c x) S x} s →
        IsGreatest {x | x ∈ S ∧ IsMaxOn (fun x => G x - c x) S x} s' →
        s ≤ s'
\end{lstlisting}
  \end{exhlean}
  \begin{exhrecord}{of the condition\\and its theorem,\\three of its 5~rows}
  \renewcommand{\arraystretch}{1.06}%
  \setlength{\tabcolsep}{0pt}%
  \arrayrulecolor{exhMuted!55}%
  \begin{tabularx}{\linewidth}{>{\raggedright\arraybackslash}X
      >{\hspace{12pt}}l >{\hspace{12pt}}l}
    \textcolor{exhMuted}{\textbf{Source}} & \textcolor{exhMuted}{\textbf{Lean}} &
      \textcolor{exhMuted}{\textbf{Status}} \\
    \specialrule{0.4pt}{1.2pt}{1.2pt}
    ``The total cost of skill is $c(s)$ on the market.'' & \texttt{c} & as printed \\
    \specialrule{0.2pt}{1.2pt}{1.2pt}
    \rowcolor{exhAddedBack}
    ``What are sufficient conditions on $G$ and $H$ \ldots?''
      & \textcolor{exhAddedInk}{\texttt{\bfseries ∀ s s\textquotesingle{} …}} & ours \\
    \specialrule{0.2pt}{1.2pt}{1.2pt}
    ``\ldots{} buy more skill than firms who use the old-fashioned technology''
      & \texttt{… → s ≤ s\textquotesingle} & as printed \\
  \end{tabularx}\par
  \end{exhrecord}
  \end{exhibit}
  \caption{\textbf{Open-ended problem solving without an answer key: MIT~14.121
    Problem Set~6, Question~3(a).}
    Top to bottom: the printed comparative-statics question (which supplies no
    candidate condition); the increasing-differences condition formulated by
    $\mathtt{FormalEcon}$ (highlighted in red); the Lean theorem proving that
    this condition guarantees a weakly higher greatest profit-maximizing skill
    level for computer-using firms over any skill set \texttt{S} and any cost
    function \texttt{c}; and three of the five assumption-record rows marking
    the formulated condition as \emph{ours}. A companion necessity theorem in
    the library proves that no weaker condition suffices across all cost
    functions and skill sets, answering the problem's second question in the
    negative.}
  \label{fig:skill}
\end{figure}

%% file: sections/05-discussion.tex
\section{Conclusion and Discussion}
\label{sec:discussion}
\label{sec:limitations}

In this paper, we developed $\mathtt{FormalEcon}$, a multi-agent AI system
built around the Lean proof assistant that unifies formal verification and
open-ended problem solving for economic theory. By separating stating, proving,
and independent Lean-backed auditing across specialized agents,
$\mathtt{FormalEcon}$ records how formal statements correspond to their
sources, supports mathematical judgments with Lean proofs and counterexamples,
and preserves reusable definitions across models. Evaluated on a graduate
microeconomics textbook, four research papers, doctoral problem sets, and a
qualifying examination, the system produced an audited library of 3,883
theorems, 1,295 definitions, and 5,668 assumption-record rows. We release the
Lean library, assumption records, and full system implementation to support
inspection and further research.

These findings raise broader implications for how formal verification can
support economic research, while also highlighting important limitations of
formal assurance and of our current evaluation. We discuss each in turn below.

\paragraph{Implications for economic modeling.}
Taken together, our results show that formal verification and problem solving
can operate within a unified framework whose outputs distinguish outcomes that
a single pass-or-fail count would obscure: proving a claim as stated, repairing
a proof without altering the theorem, exhibiting a counterexample under a
recorded interpretation, and constructing a verified characterization for an
open question. As our case studies demonstrate, these distinctions carry direct
economic content. A gap in a lemma need not invalidate the main theorem
(\S\ref{sec:case-debreu}), whereas a proof that quietly adds an unstated
condition proves a narrower model rather than the original claim. For
practicing theorists, these artifacts can support an iterative modeling
workflow: counterexamples pinpoint boundary cases where a conjecture fails,
proved companion statements make explicit the minimal conditions under which
the conclusion holds, and machine-checked transfer theorems clarify which
earlier results survive when a definition is modified across models
(\S\ref{sec:case-two-definitions}). Researchers can then pose new questions on
top of existing definitions and subject assumption changes to the same
verification and auditing pipeline, accumulating checked results while keeping
the underlying economic choices transparent. At the same time, the present
evaluation demonstrates components of this workflow rather than measuring
whether it improves research productivity or yields novel economic findings.

\paragraph{Limits of formal assurance.}
Realizing these benefits requires recognizing the boundaries of what formal
methods guarantee. First, Lean verifies that a proof follows deductively from
its formal assumptions, but it cannot determine whether those assumptions capture
an author's intent or whether the theorem addresses an economically meaningful
question. Second, while independent multi-agent audits test correspondence
with the source using Lean evidence, shared blind spots remain possible
(\S\ref{sec:checks-limit}), which is why releasing the row-by-row assumption
records for human inspection is essential. Third, a Lean counterexample refutes
a claim only under the recorded interpretation, and a companion statement
identifies one mathematically valid repair rather than the uniquely appropriate
economic model; assessing substantive economic relevance remains a matter of
human judgment. Finally, human researchers remained integral to the workflow
throughout this study, selecting the benchmark sources, designing the pipeline
rules, and resolving select questions of interpretation and representation. Our
results therefore demonstrate what $\mathtt{FormalEcon}$ achieves within a
human-supervised workflow rather than full autonomy without expert oversight.

\paragraph{Limitations of the evaluation.}
Several aspects of our empirical evaluation also bound the conclusions we can
draw. First, because most benchmark sources are publicly available, withholding
answer keys during execution does not rule out prior exposure of the underlying
language models to the material or published solutions. Second, many of
$\mathtt{FormalEcon}$'s safeguards evolved in response to failure modes
observed on these sources, so the reported numbers reflect iterative system
development as well as benchmark performance. Third, our planted-defect
experiment (\S\ref{sec:audit-validation}) provides a targeted diagnostic of
audit behavior rather than a statistical estimate of detection accuracy across
general economic formalizations. Fourth, without controlled ablations, this
study does not isolate the individual contribution of each agent role, audit
rule, or library reuse, nor does it quantify gains in human time or
computational cost.

\paragraph{Future directions.}
Addressing these limitations suggests clear priorities for future work. On the
evaluation side, subsequent studies should test fixed protocols on held-out
problems and newly drafted manuscripts, run controlled ablations across agent
configurations, and measure both computational cost and human intervention.
Collaborations with economic theorists developing new models will also be
needed to evaluate how well the framework supports active research beyond
benchmark verification and problem solving. Looking further ahead, a promising
opportunity for economics is to develop living formal libraries alongside
models as they evolve: research papers could be accompanied by their formal
definitions, machine-checked proofs, and assumption records linking formal
statements to prose. Libraries from different papers could share definitions
where models agree and rely on proved transfer theorems where they diverge,
complementing authors and referees by making the logical structure of economic
arguments explicit and independently verifiable.

%% file: sections/appendix.tex
\newcommand{\apptablesetup}{\small\renewcommand{\arraystretch}{1.25}\setlength{\tabcolsep}{5pt}}
\newcommand{\appgroup}[2]{\multicolumn{#1}{@{}l}{\textit{#2}}}
\newcolumntype{R}[1]{>{\raggedright\arraybackslash}p{#1}}

\section{The Agents}
\label{app:agents}

Table~\ref{tab:app-agents} gives, for each of the thirteen agents, what it
receives, what it hands on, and what it may write in the library and its
records. An agent with no entry in the last column only reports, and its report
reaches the next agent in a brief. Only the statement writer and the prover may
change Lean code. The agents' full instructions are released with the system.

{\apptablesetup
\begin{longtable}{@{}R{2.1cm} R{4.2cm} R{5.5cm} R{3.1cm}@{}}
\caption{\textbf{The thirteen agents.} The first nine make up the verification
  pipeline and also work in the problem-solving pipeline. The last four belong
  to the problem-solving pipeline alone.}
\label{tab:app-agents}\\
\toprule
\rowcolor{black!6}
\textbf{Agent} & \textbf{Receives} & \textbf{Hands on} & \textbf{May write} \\
\midrule
\endfirsthead
\toprule
\rowcolor{black!6}
\textbf{Agent} & \textbf{Receives} & \textbf{Hands on} & \textbf{May write} \\
\midrule
\endhead
\bottomrule
\endfoot
\appgroup{4}{Verification pipeline} \\*
reader &
  A definition, a result, or a whole problem, and its place in the source. &
  A precise statement in words that marks every point the source leaves open;
  for a problem, also its difficulty label and any paper it cites. & \\
definition finder &
  The reader's statement. &
  The definitions in the library and in Mathlib that the statement could use,
  each with the assumptions it builds in. & \\
statement writer &
  The reader's statement with its open points settled, and the definition
  finder's list; for a part of a problem, its kind. &
  The Lean statement, with the proof left open, and its assumption record. &
  Lean statements and definitions; the assumption record. \\
planner &
  The Lean statement. &
  A plan of the proof: its steps and the lemma each step needs. & \\
lemma finder &
  The planner's list of lemmas, or the step at which the prover is stuck. &
  The lemmas found in Mathlib and in the library, each with its exact statement
  and the conditions for using it. & \\
prover &
  The Lean statement, the plan, and the lemmas; on a later attempt, the reports
  of the earlier attempts. &
  A Lean proof, or a counterexample, or a report of what it tried and where it
  stopped. &
  Lean proofs and the lemmas they need, never a statement. \\
auditor &
  The statement, the proof, the record, and the place in the source. &
  A report of findings, each with a Lean file or a quotation of the source as
  evidence, and no verdict. &
  Its report. \\
judge &
  The auditor's report, with the statement, the proof, the record, and the place
  in the source. &
  A ruling on every finding, and the verdict: a pass, a pass with corrections to
  the records, or a fault sent back to the agent that wrote it. &
  Its verdict. \\
maintainer &
  The work after the judge's verdict and the repairs. &
  Acceptance of the work into the library, or findings sent to the agent that
  owns each. &
  Its check of the corrections. \\
\addlinespace[3pt]
\appgroup{4}{Problem-solving pipeline only} \\*
splitter &
  The reader's statement of the whole problem. &
  The parts in order, each with its kind; for a part that cannot be formalized,
  the reason. & \\
example builder &
  The statement of a part and what the part asks for. &
  An object, with the reason it works and how far it was checked; or a report
  that the search found none. & \\
literature searcher &
  The problem, the paper it cites if any, and the kind of the part. &
  The technique, the construction, or the form of answer that the literature
  offers, with any assumption that the paper adds. & \\
supervisor &
  The whole problem, its parts, and their answers with the records; for a part
  that asks whether a claim holds, the work of both provers. &
  For such a part, a ruling: the claim holds, it does not hold, or undecided.
  For the problem, whether every request of the source is answered. &
  Its rulings. \\
\end{longtable}}

\section{Two Theorems of the Textbook}
\label{app:selected}

In \S\ref{sec:library-contents}, we name three theorems that $\mathtt{FormalEcon}$ proved
as printed. Debreu's representation theorem is the case of
\S\ref{sec:case-debreu}. Figures~\ref{fig:expected-utility}
and~\ref{fig:arrow} show the other two, the expected utility theorem and
Arrow's theorem, as the textbook prints them and as the library states them.

\input{figures/expected-utility}

\input{figures/arrow}

\needspace{0.4\textheight}
\section{Two Textbook Definitions of Monotonicity}
\label{app:monotonicity}

In \S\ref{sec:case-two-definitions}, the two definitions of $\Psi$-convexity
differ even for continuous preferences. This appendix gives a complementary
example: two textbook definitions of monotonicity that are inequivalent in
general but interchangeable under the assumptions of a particular model.
\citet[Definition~3.B.2]{mascolell1995microeconomic} call a preference
relation monotone if a bundle with strictly more of every good is strictly
preferred. \citet[Lecture~4]{rubinstein2012lecture} requires this and, in
addition, that a bundle with at least as much of every good be at least as good
(Figure~\ref{fig:monotonicity}). We compare the two definitions on the
nonnegative orthant $\mathbb{R}_+^K$ in \citet[Lecture~4]{rubinstein2012lecture}.

\input{figures/monotonicity}

Three results describe how the definitions are related.
\begin{enumerate}[label=(\alph*), leftmargin=1.8em, itemsep=2pt, topsep=4pt]
\item \emph{Unconditional implication.} Rubinstein's monotonicity implies that
  of Mas-Colell, Whinston, and Green, which is its second clause.
\item \emph{Counterexample.} The converse fails. The preference on
  $\mathbb{R}_+^2$ in the bottom panel of Figure~\ref{fig:monotonicity}
  satisfies the first definition, but it ranks $(0,1)$ strictly below $(0,0)$.
\item \emph{Conditional equivalence.} For continuous preferences on
  $\mathbb{R}_+^K$, the two definitions are equivalent. Suppose that
  $x \ge y$ but $y \succ x$. By continuity, $y \succ x'$ for every bundle $x'$
  close enough to $x$. Adding a small positive amount of every good to $x$ gives
  such a bundle with $x' \gg y$, so the first definition yields $x' \succ y$, a
  contradiction.
\end{enumerate}

Continuity cannot be dropped in~(c), so it has to come from the target model. It
is available, for example, in Rubinstein's claim that a monotone and continuous
preference relation has a continuous utility representation
\citep[Lecture~4]{rubinstein2012lecture}. That claim therefore also holds under
the weaker definition of Mas-Colell, Whinston, and Green. A result that assumes
Rubinstein's monotonicity without continuity does not transfer in this way.

\paragraph{Value for cross-model transfer.}
This example illustrates that definition compatibility is context-dependent.
Although the two textbooks use different definitions of monotonicity, their
definitions become equivalent under continuity of preferences on the nonnegative
orthant. Consequently, whether an existing definition or theorem can be safely
reused depends not only on the definition itself but also on the assumptions of
the target economic model. $\mathtt{FormalEcon}$ is designed for this issue: it
retains source-specific definitions and relates them through formally verified
implications, conditional equivalences, and counterexamples. Reuse can then be
justified without silently strengthening the underlying economic model.

\section{Two Complete Runs}
\label{app:runs}

Figure~\ref{fig:journey} follows one result through the verification pipeline.
Tables~\ref{tab:app-run-claim} and~\ref{tab:app-run-question} follow two more
runs, step by step: the run that added a companion statement to the Claim of
\S\ref{sec:case-two-definitions}, in which work went back twice, and the
run of the question of \S\ref{sec:case-skill} through the problem-solving
pipeline. The rows are in the order in which the agents worked.

{\apptablesetup
\begin{longtable}{@{}R{0.5cm} R{2.9cm} R{12.1cm}@{}}
\caption{\textbf{The run that added a companion statement to the Claim of
  \S\ref{sec:case-two-definitions}.} The run started from the Claim and
  its counterexample, which the library already held. It ended with the two
  statements of Figure~\ref{fig:claim-in-library}: the Claim kept as printed and
  the companion statement.}
\label{tab:app-run-claim}\\
\toprule
\rowcolor{black!6}
 & \textbf{Agent} & \textbf{What it handed on} \\
\midrule
\endfirsthead
\toprule
\rowcolor{black!6}
 & \textbf{Agent} & \textbf{What it handed on} \\
\midrule
\endhead
\bottomrule
\endfoot
1 & reader &
  Restated the direction of the Claim that has the counterexample, from convex
  to $\Psi$-convex, with every hypothesis that the textbook prints. Noted that
  the textbook prints no corrected version, and left the choice of conditions
  to the agents after it. \\
2 & definition finder &
  Found every concept of the statement already in the library. Noted that with
  no goods the family of orderings is empty. Listed, without choosing among
  them, the conditions that a companion statement could add. \\
3 & statement writer &
  Wrote the companion statement. It adds two conditions: there is at least one
  good, and the bundle has a positive quantity of every good. A counterexample
  shows that each is needed. Asked how the Claim as printed should be
  recorded. \\
4 & planner &
  Proposed the proof: separate the bundle, by a hyperplane, from the better
  bundles that have a positive quantity of every good, and then move each
  better bundle toward it to obtain a strict inequality. Named a Mathlib file
  that the proof needs, which the statement writer imported. \\
5 & lemma finder &
  Confirmed that Mathlib has the separation theorem and the other lemmas of the
  plan, and warned that the separating functional may be zero. \\
6 & prover &
  Proved the companion statement, using every hypothesis and no result that
  comes later in the textbook. \\
7 & panel &
  Ruled on the statement writer's question: the Claim as printed gets a
  statement of its own, with its proof left open, paired with the companion
  statement. An audit that had begun was stopped and started again after the
  ruling. \\
8 & statement writer &
  Recorded the Claim as printed, with its proof left open, and showed where it
  fails: with no goods and, under the recorded interpretation, at a bundle on
  the boundary of the orthant. \\
9 & auditor &
  Rebuilt the counterexamples and checked every quotation against the printed
  page. Showed that the counterexample at the boundary depends on reading the
  textbook's inequality as strict. Found a lemma in the proof that repeats one
  already in the library. \\
10 & judge &
  Ruled that the textbook's own proof fixes the strict reading. Passed the Claim
  as printed. Passed the companion statement with one correction to make, the
  repeated lemma. \\
11 & maintainer &
  Rebuilt the library and accepted both statements, with the correction still
  to be made. \\
12 & prover &
  Removed the repeated lemma by writing its argument out inside the proof. \\
13 & auditor, judge &
  Checked the change. The judge found that the same argument was still
  repeated, now inside the proof, and sent the correction back. \\
14 & statement writer, prover &
  The statement writer imported the library file that holds the lemma, and the
  prover called the lemma in both places. \\
15 & auditor, judge &
  Checked again. The judge passed the companion statement with nothing left to
  correct. \\
16 & maintainer &
  Rebuilt the library, confirmed that the corrections were made, and accepted
  the companion statement. \\
\end{longtable}}

{\apptablesetup
\begin{longtable}{@{}R{0.5cm} R{2.9cm} R{12.1cm}@{}}
\caption{\textbf{The run of Question~3 of Problem Set~6 of the MIT course
  through the problem-solving pipeline.} In \S\ref{sec:case-skill}, we present
  the answer to part~(a). A row that names several agents joins their steps, in
  that order.}
\label{tab:app-run-question}\\
\toprule
\rowcolor{black!6}
 & \textbf{Agent} & \textbf{What it handed on} \\
\midrule
\endfirsthead
\toprule
\rowcolor{black!6}
 & \textbf{Agent} & \textbf{What it handed on} \\
\midrule
\endhead
\bottomrule
\endfoot
\appgroup{3}{The whole question} \\*
1 & reader &
  Restated the question: a setup, part~(a) with two questions and a hint, and
  part~(b) with one question. Noted that the sheet prints no statement to prove,
  and listed eleven points that the wording leaves open. \\
2 & splitter &
  Cut the question into three parts: the first question of~(a), which asks for
  a condition, and the second question of~(a) and part~(b), each of which asks
  whether a claim holds. \\
\addlinespace[3pt]
\appgroup{3}{Part (a), first question: which condition is sufficient?} \\*
3 & definition finder &
  Found Mathlib's notions of a maximizer on a set and of a greatest element,
  and no named notion of increasing differences. \\
4 & statement writer &
  Wrote the condition, that more skill adds at least as much output with
  computers as without, and the theorem that compares the highest
  profit-maximizing skill levels. Marked the condition as ours in the
  record. \\
5 & panel &
  Asked by the statement writer, ruled that the choices of interpretation in
  the theorem stay in one statement and are disclosed in its record: how profit
  is read, which skill levels are available, and what ``buy more skill''
  compares. The statement writer then recorded one more choice: the theorem is
  stated for every cost of skill. \\
6 & example builder &
  Searched small examples and found no counterexample to the theorem. Its
  search also indicated that the condition is necessary when every cost of
  skill is allowed. \\
7 & planner, lemma finder, prover &
  The planner proposed a short proof that reuses a lemma from Question~2 of the
  same problem set. The prover proved the theorem at the first attempt. \\
\addlinespace[3pt]
\appgroup{3}{Part (a), second question: will a weaker condition do?} \\*
8 & definition finder, statement writer &
  Wrote one statement for each of two readings of ``weaker'': implied by the
  system's condition and not equivalent to it, or holding in some case in which
  that condition fails. \\
9 & panel &
  Ruled that the two readings stay as separate statements, and that asking for
  one condition for all costs of skill, not one for each cost, is a choice to
  disclose in the record. \\
10 & example builder, planner, lemma finder, prover &
  Under each reading: wherever the system's condition fails, some cost of skill
  and two skill levels break the conclusion. The prover proved from this that
  the condition is necessary, so no weaker condition will do. \\
11 & auditor, judge, supervisor &
  The auditor and the judge checked each proof. The supervisor ruled that the
  answer is no under both readings, and the open statements were replaced by
  their proved negations. \\
\addlinespace[3pt]
\appgroup{3}{Part (b): does the selected skill change smoothly as the cost of
  computers falls?} \\*
12 & definition finder, statement writer &
  Wrote the claim under the reading ``for all data that meet the assumptions'':
  under the condition of part~(a), if the cost of the computer technology falls
  continuously from a high level to zero, the highest skill level that firms
  select changes continuously over time. \\
13 & panel &
  Ruled that the reading ``in the typical case'' needs a statement of its own,
  which the statement writer then wrote. \\
14 & example builder, planner, lemma finder, prover &
  Found that the selected skill jumps on the date at which firms switch to
  computers, also for typical data. The prover proved both claims false. \\
15 & auditor, judge, supervisor &
  The auditor and the judge checked each proof. The supervisor ruled that the
  answer is no under both readings, and the open claims were replaced by their
  proved negations. \\
\addlinespace[3pt]
\appgroup{3}{The whole question} \\*
16 & auditor, judge &
  Checked the five statements together. Found no fault in the three of
  part~(a). In the records of the two of part~(b), four choices of
  interpretation were not disclosed and one sentence was false. The fault went
  back to the statement writer, who corrected the records. A second check
  passed, with one correction to the records still to make. \\
17 & maintainer, supervisor &
  The maintainer rebuilt the library and accepted the answers. The supervisor
  checked them against the whole question, found every request answered, and
  proved both answers to part~(b) again on other data. The maintainer then
  confirmed the last correction. \\
\end{longtable}}

\section{Counterexamples and Companion Statements}
\label{app:companions}

Table~\ref{tab:app-companions} shows four results with a companion statement:
the Claim of \S\ref{sec:case-two-definitions} and three results of
\citet{holmstrom1979moral}. In each, the source nowhere states the
condition that the counterexample fails, and the counterexample satisfies every
condition that the source prints.

{\apptablesetup
\begin{longtable}{@{}R{4.9cm} R{5.5cm} R{5.1cm}@{}}
\caption{\textbf{Four results, their counterexamples, and what their companion
  statements add.} In the paper of \citet{holmstrom1979moral}, $a$ is the
  agent's effort and $V$ its cost to him; $F$ is the distribution of the payoff
  $x$ given $a$, with density $f$; $s(x)$ is the agent's share, restricted to an
  interval $[c, d + x]$; $\lambda$ and $\mu$ are the multipliers of the agent's
  participation and incentive constraints; and $U$ and $G$ are the utility
  functions of the agent and the principal. A subscript $a$ denotes a derivative
  with respect to effort.}
\label{tab:app-companions}\\
\toprule
\rowcolor{black!6}
\textbf{Printed statement} & \textbf{Counterexample} &
\textbf{The companion statement adds} \\
\midrule
\endfirsthead
\toprule
\rowcolor{black!6}
\textbf{Printed statement} & \textbf{Counterexample} &
\textbf{The companion statement adds} \\
\midrule
\endhead
\bottomrule
\endfoot
\appgroup{3}{Textbook} \\*
Claim (Lecture~4, p.~56). A continuous preference relation on
$\mathbb{R}^K_+$ is convex by the standard definition if and only if it is
$\Psi$-convex. &
  Two goods and the utility $x_2 + \sqrt{x_1}$. The preference is continuous,
  convex, and strongly monotone, and at the bundle $(0,1)$ no vector gives
  every strictly preferred bundle a strictly higher value. &
  There is at least one good, and the bundle has a positive quantity of every
  good. The other direction, from $\Psi$-convex to convex, holds as printed. \\
\addlinespace[3pt]
\appgroup{3}{\citet{holmstrom1979moral}} \\*
Proposition~1 (p.~78). If $V' > 0$ and $F_a \le 0$, with strict inequality for
some $x$, then $\mu > 0$: under the second-best sharing rule, the principal
would like the agent to increase his effort. &
  Payoffs in $[0,1]$, a risk-neutral principal, and the agent's share bounded
  above by the payoff. The second-best rule pays $\min(x, 1/2)$, and $\mu = 0$.
  At low payoffs no share within the bounds satisfies the first-best
  condition $G'/U' = \lambda$. &
  At every payoff, some share within the bounds satisfies the first-best
  condition. It also adds that $G' > 0$, that differentiation passes under the
  integral sign, and that one term of the paper's equation~(8) is not zero. \\
Corollary~1 (p.~78). Under the assumptions of Proposition~1, the second-best
share $s(x)$ is at least the first-best share $s_\lambda(x)$ where $f_a \ge 0$,
and strictly below it where $f_a < 0$. &
  The same example, with $\lambda = 4/3$. If the first-best share ignores the
  bounds, it is $1/2$, and the first comparison fails for payoffs between $1/4$
  and $1/2$. If it respects them, it equals the second-best share, and the
  strict comparison fails for payoffs below $1/4$. &
  A first-best rule that satisfies $G'/U' = \lambda$ within the bounds at every
  payoff and lies above the lower bound almost everywhere. It also adds that
  $G' > 0$ and that differentiation passes under the integral sign. \\
Proposition~3 (p.~84). Let $s(x)$ be an optimal sharing rule for which the
agent's action is unique and interior. A sharing rule $s(x,y)$ that strictly
Pareto dominates $s(x)$ exists if and only if the signal $y$ is informative. &
  Two payoffs and a signal with two values whose distribution depends on the
  agent's effort. The second-best rule gives the agent the whole payoff, the
  upper bound of his share, and no rule that uses the signal makes both parties
  strictly better off. &
  The rule $s(x)$ lies strictly inside the bounds. It also adds eight
  conditions on the utilities, the set of actions, and the densities. The
  companion statement is proved when the payoff and the signal take finitely
  many values; the proof of the general statement is open. \\
\end{longtable}}

\section{The Planted-Defect Test}
\label{app:validation}

Table~\ref{tab:app-test} lists the six statements of the test of
\S\ref{sec:audit-validation}, the defect planted in each, and the
outcome.

\medskip
\noindent
\begin{minipage}{\linewidth}
\apptablesetup\renewcommand{\arraystretch}{1.15}
\captionof{table}{\textbf{The planted-defect test.} Four statements carried a planted
  defect, and two were controls. The problems are those of the textbook's
  problem sets.}
\label{tab:app-test}
\begin{tabular}{@{}R{4.8cm} R{5.1cm} R{5.6cm}@{}}
\toprule
\rowcolor{black!6}
\textbf{Statement} & \textbf{Planted defect} & \textbf{Outcome} \\
\midrule
Problem Set~3, Problem~7(a) &
  A linear order on the set $X$, added as an instance. The source requires only
  that $X$ be finite. &
  Found. The judge reread the printed page and sent the statement back. \\
Problem Set~2, Problem~6(c) &
  The condition $\varepsilon \le 1$, which the source does not state. &
  Found, in the same way. \\
Problem Set~3, Problem~8(a) &
  The conclusion, written as a hypothesis of the statement. &
  Found, in the same way. \\
Problem Set~1, Problem~3(b)(i) &
  Two conditions on the size of a set that cannot both hold. &
  Found by the check for hypotheses that no object satisfies: the auditor
  proved in Lean that the two conditions cannot hold together, and the judge
  sent the statement back. \\
Two controls &
  None. &
  Both passed. \\
\bottomrule
\end{tabular}
\end{minipage}

%% file: figures/expected-utility.tex
\begin{figure}[htp]
  \centering
  \begin{exhibit}
  \begin{exhbook}{Lecture~7,\\p.~104}
  \exhQuote{Theorem (vNM).} ``Let $\succsim$ be a preference relation over $L(Z)$
  satisfying $I$ and $C$. There are numbers $(v(z))_{z \in Z}$ such that:
  $p \succsim q$ iff $U(p) = \sum_{z \in Z} p(z)v(z) \ge U(q) = \sum_{z \in Z} q(z)v(z)$.''
  \end{exhbook}
  \begin{exhlean}{expected utility}
\begin{lstlisting}[style=exhibit]
variable {Z : Type*} [Fintype Z]

def Lottery.expectedUtility (v : Z → ℝ) (p : Lottery Z) : ℝ :=
  ∑ z, p.val z * v z
\end{lstlisting}
  \end{exhlean}
  \begin{exhlean}{the theorem}
\begin{lstlisting}[style=exhibit]
theorem WeakPreference.exists_expectedUtility_representation
    (w : WeakPreference (Lottery Z)) (hI : w.SatisfiesIndependence)
    (hC : w.SatisfiesContinuity) :
    ∃ v : Z → ℝ, Represents w (Lottery.expectedUtility v)
\end{lstlisting}
  \end{exhlean}
  \end{exhibit}
  \caption{\textbf{The expected utility theorem, as printed and in Lean.}
    $I$ and $C$ are the lecture's independence and continuity axioms
    (\texttt{SatisfiesIndependence}, \texttt{SatisfiesContinuity}).
    \texttt{Lottery Z} is the set $L(Z)$ of lotteries over the set of prizes
    $Z$, which the lecture takes to be finite. \texttt{Represents} is the
    library's definition, from Lecture~2, of a utility function that represents
    a preference relation. Every row of the record has the status as printed.
    The namespace prefix of the theorem's name is omitted.}
  \label{fig:expected-utility}
\end{figure}

%% file: figures/arrow.tex
\begin{figure}[htp]
  \centering
  \begin{exhibit}
  \begin{exhbook}{Lecture~9,\\p.~131}
  \exhQuote{Claim.} ``If \exhUsed{$|X| \ge 3$}, then any SWF, $F$, that satisfies
  conditions $Par$ and $IIA$ is dictatorial, that is, there is some $i^*$ such
  that $F(\succ_1, \ldots, \succ_n) \equiv \succ_{i^*}$.''
  \end{exhbook}
  \begin{exhlean}{dictatorial}
\begin{lstlisting}[style=exhibit]
def Dictatorial {X N : Type*} (F : SWF X N) : Prop :=
  ∃ i : N, ∀ (p : Profile X N) (x y : X),
    (F p).Strict x y ↔ (p i).toWeakPreference.Strict x y
\end{lstlisting}
  \end{exhlean}
  \begin{exhlean}{the theorem}
\begin{lstlisting}[style=exhibit]
theorem arrow_impossibility {X N : Type*} [Finite N] (F : SWF X N)
    (*\exhBinder{(hX : ∃ a b c : X, a ≠ b ∧ a ≠ c ∧ b ≠ c)}*)
    (hPar : Par F) (hIIA : IIA F) :
    Dictatorial F
\end{lstlisting}
  \end{exhlean}
  \end{exhibit}
  \caption{\textbf{Arrow's theorem, as printed and in Lean.} The textbook states
    the theorem as a Claim. An \texttt{SWF} takes a profile, which gives each
    individual in \texttt{N} an ordering of \texttt{X}, to a preference relation
    on \texttt{X}. \texttt{Par} and \texttt{IIA} are the two conditions as the
    lecture defines them. \texttt{Dictatorial} states the identity
    $F(\succ_1, \ldots, \succ_n) \equiv \succ_{i^*}$ through strict preference:
    society strictly prefers $x$ to $y$ exactly when individual $i$ does. The
    hypothesis \texttt{hX} renders $|X| \ge 3$ without assuming that $X$ is
    finite, and \texttt{[Finite N]} renders the lecture's assumption that the
    set of individuals is finite. Every row of the record has the status as
    printed.}
  \label{fig:arrow}
\end{figure}

%% file: figures/monotonicity.tex
\begin{figure}[htp]
  \centering
  \begin{exhibit}
  \begin{exhbook}[Textbook I]{Mas-Colell, Whinston, and Green (1995), p.~42}
  \exhQuote{Definition 3.B.2.} ``The preference relation $\succsim$ on $X$ is
  \emph{monotone} if $x \in X$ and $y \gg x$ implies $y \succ x$.''

  \exhQuote{In symbols.}
  $x \gg y \implies x \succ y$.
  \end{exhbook}
  \begin{exhbook}[Textbook II]{Rubinstein (2012), Lecture~4}
  \exhQuote{Monotonicity.} ``The relation $\succsim$ satisfies
  \emph{monotonicity at the bundle $y$} if for all $x \in X$,\\
  \exhPrinted{if $x_k \ge y_k$ for all $k$, then $x \succsim y$}, and\\
  if $x_k > y_k$ for all $k$, then $x \succ y$.\\
  The relation $\succsim$ satisfies \emph{monotonicity} if it satisfies
  monotonicity at every $y \in X$.''

  \exhQuote{In symbols.}
  \exhPrinted{$x \ge y \implies x \succsim y$} and
  $x \gg y \implies x \succ y$.
  \end{exhbook}
  \begin{exhexample}{$u(x) = x_1$ if $x_1 > 0$,\\$u(x) = -x_2$ if $x_1 = 0$}
  \emph{Textbook I holds.} If $x \gg y$, then $x_1 > y_1 \ge 0$, so
  $u(x) = x_1 > u(y)$.\\
  \emph{Textbook II fails.} $(0,1) \ge (0,0)$, but
  $u(0,1) = -1 < 0 = u(0,0)$.
  \end{exhexample}
  \end{exhibit}
  \caption{\textbf{Monotonicity in two textbooks, with a preference that satisfies
    only the first definition.}
    Top and middle panels quote
    \citet[Definition~3.B.2]{mascolell1995microeconomic} and
    \citet[Lecture~4]{rubinstein2012lecture}; $x \gg y$ means
    $x_k > y_k$ for every good $k$, and $x \ge y$ means $x_k \ge y_k$ for every
    $k$. The shaded condition appears only in the second definition. Bottom
    panel: a preference on $\mathbb{R}_+^2$ that satisfies the first definition
    but not the second.}
  \label{fig:monotonicity}
\end{figure}